\documentclass[10pt]{article}
\usepackage[normalem]{ulem} %
\usepackage[table]{xcolor} %
\usepackage{paper}
\usepackage{graphicx}
\usepackage{amsmath,amssymb} \usepackage[nointegrals]{wasysym} %
\usepackage{booktabs}
\usepackage{multirow}
\usepackage{longtable}
\usepackage{pdflscape}
\usepackage{placeins}
\usepackage{hyperref}
\usepackage{tabularx}
\usepackage{array}
\usepackage{xurl}
\usepackage{pifont}
\usepackage{adjustbox}
\usepackage{tcolorbox}
\AtBeginEnvironment{thebibliography}{\raggedright}
\definecolor{QuestionBlue}{HTML}{527FA8}
\definecolor{QuestionBg}{HTML}{F3F7FB}
\definecolor{IndustryBand}{RGB}{229,238,251}

\renewcommand{\PaperTitle}{%
  Whole-Body Coordination in Mobile Manipulation:\\[2pt]
  When, How, and to What End?
}

\renewcommand{\PaperAuthors}{%
  \begin{tabular*}{0.96\linewidth}{@{\extracolsep{\fill}}cccc@{}}
  Douyu Wu$^{1,*}$ & Yinghua Hong$^{1,*}$ & Gengxiong Zhuang$^{2,*}$ & Zhixu Yue$^{1}$\\
  Zhiyuan Zhu$^{1}$ & Hong-Wei Ding$^{1}$ & Ji Wu$^{1}$ & Xirui Li$^{3}$\\
  Shu Han$^{4}$ & Fengyuan Yang$^{5}$ & Jinli Liao$^{7}$ & Luying Huang$^{6}$\\
  Qingqiu Huang$^{1}$ & Tong Wu$^{2}$ & Gui-Song Xia$^{1}$ & Xiaoqing Ye$^{1,\dagger}$
  \end{tabular*}%
}

\renewcommand{\PaperAffiliation}{%
  $^{1}$Wuhan University\quad
  $^{2}$Fudan University\quad
  $^{3}$The University of Hong Kong\quad
  $^{4}$University of Wisconsin--Madison \\[3pt]
  $^{5}$National University of Singapore\quad
  $^{6}$Tongji University\quad
  $^{7}$Tsinghua University
}

\renewcommand{\PaperContributions}{%
  $^{*}$Equal Contribution \qquad
  $^{\dagger}$Corresponding author and project lead.%
}

\renewcommand{\PaperDate}{}
\renewcommand{\MarginMark}{}

\renewcommand{\CoverTitleSize}{17.5pt}
\renewcommand{\CoverTitleLeading}{23pt}
\renewcommand{\CoverTitleSpacing}{1.1em}

\renewcommand{\CoverAuthorSpacing}{1.25em}

\renewcommand{\CoverAbstractSize}{10.5pt}
\renewcommand{\CoverAbstractLeading}{13.5pt}

\renewcommand{\PaperAbstract}{%
 
 We focus on whole-body coordination, a central problem in mobile manipulation. Body motion shapes what the hands can reach and exert, while physical interaction in turn constrains where and how the body can move. For example, a good position for reaching a door handle may leave little room to pull the door open, so the robot must either start farther to one side or move back as it pulls. Previous surveys have largely examined mobile manipulation by robot embodiment, planning method, or learning paradigm in isolation, rather than comparing how systems achieve coordination. That comparison has become pressing as traditional module boundaries blur, with robot-use agents issuing motion commands through tools or code, learned policies helping to plan tasks, and whole-body controllers handling more of the coordinated motion. In reviewing work on wheeled, legged, and hybrid robots, we therefore ask \textit{how coordination responsibilities should be distributed across a robotic system}, distinguishing the functions of \textbf{Planning, Acting, and Controlling (PAC)} from the modules that perform them. How a system divides these responsibilities also shapes what a policy needs to learn. Depending on what the controller handles, a policy may predict base and arm motions jointly, or simply output hand targets for a whole-body controller to follow. We also examine how robots learn coordination across different embodiments from real and simulated sources, ranging from human videos to robot data. Across these settings, we compare how different observation representations and action spaces capture the coupling between body and hand, and between mobility and manipulation. To assess the benefits of these choices, however, we need to know more than whether a task succeeded. Task success alone rarely tells us whether a robot relied on a good starting stance, active body adjustment, or low-level control, nor whether it can recover from an unexpected disturbance. Comparing existing benchmarks with real-world applications, we look at when whole-body coordination is actually needed, what gains it brings in practice, and the open challenges that still make it hard to rely on. We hope this survey will encourage researchers across different areas of robotics to recognize the coordination problems they share and explore new ways of solving them.
}
\renewcommand{\PaperMetadata}{%
  \begin{tabular}{@{}l@{}l@{}}
    \textbf{Project page}\enspace &
    \href{https://captain-robotics.github.io/mobile-manipulation-survey}%
         {captain-robotics.github.io/mobile-manipulation-survey}\\
    \textbf{Contact}\enspace &
    \href{mailto:yxq@whu.edu.cn}{yxq@whu.edu.cn},\enspace
    \href{mailto:guisong.xia@whu.edu.cn}{guisong.xia@whu.edu.cn}
  \end{tabular}%
}

\begin{document}
\papermaketitle

\clearpage
\setcounter{tocdepth}{2}
\papertoc
\clearpage

\section{Introduction}
\label{sec:intro}

\begin{flushright}
\begin{minipage}{0.62\linewidth}
\small\itshape
``The co-ordination of a movement is the process of mastering redundant
degrees of freedom of the moving organ, in other words its conversion
to a controllable system.''\par
\smallskip
\raggedleft\upshape
--- Nikolai A. Bernstein, 1967\\
\end{minipage}
\end{flushright}
\vspace{0.5em}

\begin{figure}[!tp]
\centering
\includegraphics[width=\linewidth]{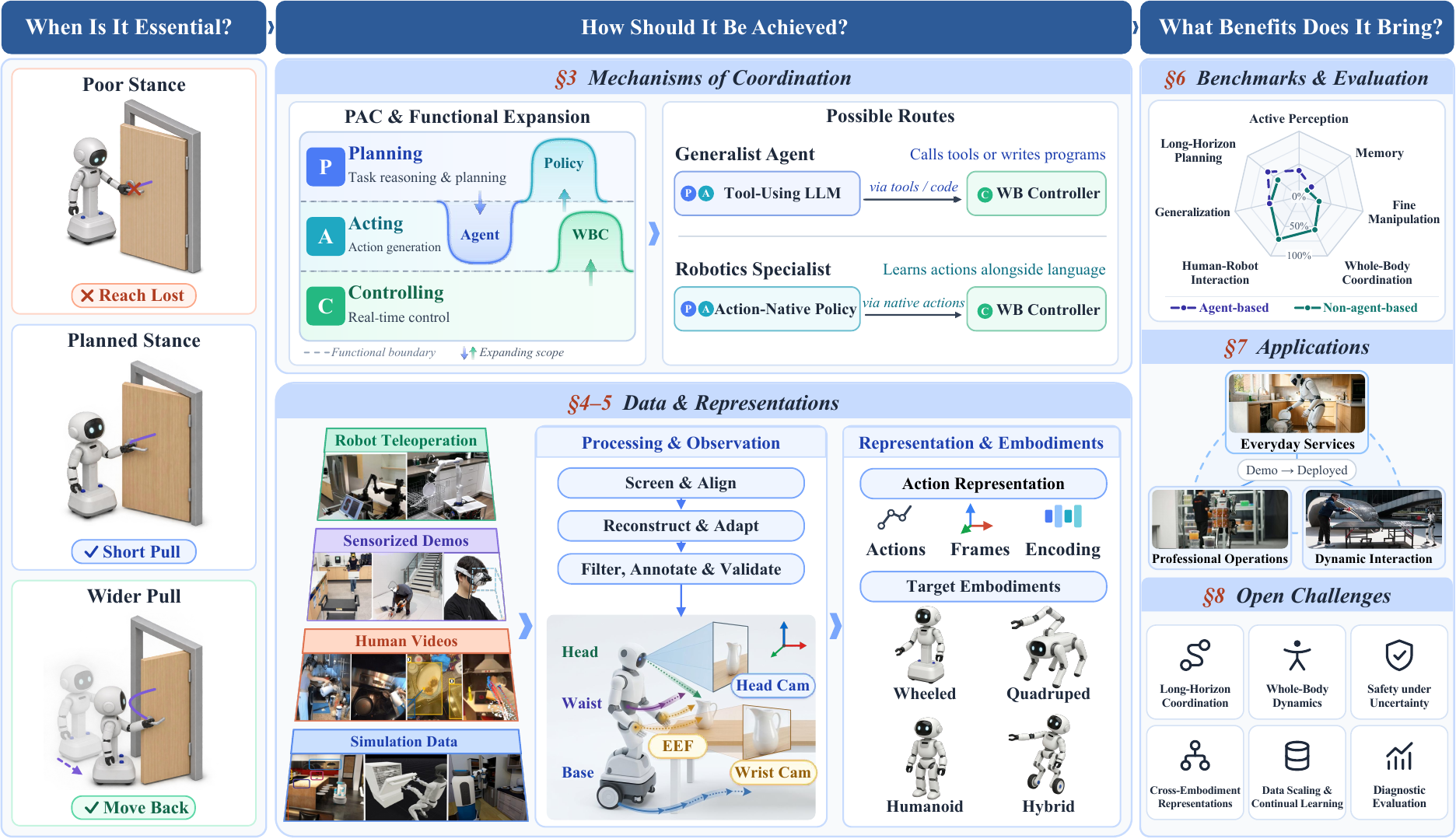}
\caption{Mobile manipulation from a coordination perspective.
\textbf{Left --- When Is It Essential?}\enspace
In door opening, a poor stance loses reach,
a planned stance enables a short pull, and coordinated
body repositioning enables a wider pull.
\textbf{Center --- How Should It Be Achieved?}\enspace
Sec.~\ref{sec:system} organizes coordination into
\textit{Planning}, \textit{Acting}, and \textit{Controlling}
(PAC), highlighting evolving functional boundaries and
contrasting generalist agent and robotics specialist perspectives.
Sec.~\ref{sec:data-acquisition} and~\ref{sec:Representations}
examine data sources, processing, and representations
across embodiments.
\textbf{Right --- What Benefits Does It Bring?}
Sec.~\ref{sec:benchmark} summarizes agent-based and
non-agent-based performance across seven capabilities,
with paired results available for only three and
line segments omitted where results are unavailable
(see Fig.~\ref{fig:benchmark-topn} for full results).
These comparisons reflect setting-specific performance
rather than isolated coordination gains.}
\label{fig:overview}
\end{figure}

\begingroup

\definecolor{MMIntroBlue}{HTML}{2F6099}
\definecolor{MMIntroTint}{HTML}{F5F9FE}

\newcommand{\MMIntroQuestion}[1]{%
  \begin{tcolorbox}[
    colback=MMIntroTint,
    colframe=MMIntroBlue!75,
    boxrule=0.6pt,
    arc=4pt,
    boxsep=0pt,
    left=12pt,
    right=12pt,
    top=10pt,
    bottom=10pt,
    before skip=10pt,
    after skip=10pt,
    halign=center
  ]
    \itshape #1
  \end{tcolorbox}%
}

Mobile manipulation extends robotic capabilities beyond
fixed workspaces by integrating mobility with physical
interaction across spatially distributed
environments~\cite{liu2024okrobot,fu2025mobilealoha,sec4gonzalez2024visualservoing}.
Consider the door-opening task in
Fig.~\ref{fig:overview} (left).
As a hinged door swings open, its handle traces an arc
that the robot can follow through different combinations
of mobility and manipulation.
From a poorly chosen stance, the robot can grasp the
handle but soon reaches the limit of its arm's workspace.
A better stance allows the robot to pull the door partway
open without moving its base.
To open the door wider, however, the robot may need to
move back while maintaining its grasp, adjusting its arm
motion as the door moves.

This example reveals a fundamental dependency in mobile
manipulation: where a robot should stop depends on what
it needs to do next, and how it should move depends on
the interaction it needs to maintain.
Even when navigation and manipulation are executed
sequentially, they may need to be planned
jointly~\cite{stulp2012arplace,yang2024harmonicmm}.
Across wheeled, legged, and hybrid
embodiments~\cite{thakar2023survey,gong2023legged,
gu2026humanoid,rahman2026quadruped},
mobility shapes reachability, perception, and
manipulability~\cite{bayle2003manipulability,
sec4jauhri2024actpermoma}, while manipulation requirements,
such as object geometry and contact forces, constrain
where and how the robot can
move~\cite{jiao2025smmp,zou2026forpc}.
We use \textbf{whole-body coordination} to describe how
a mobile manipulator resolves these spatial, temporal,
and physical dependencies, from manipulation-aware
positioning to continuous coordination during physical
interaction~\cite{sec6burgess2023otm,song2026mobilerua}.

Advances in mobile manipulation have reshaped both the
mechanisms of whole-body coordination and the distribution
of coordination responsibilities within robotic systems.
Model-based approaches explicitly account for geometric
and physical constraints~\cite{bayle2003manipulability,
jiao2025smmp}, while learning-based approaches acquire
coordinated behaviors from demonstrations and
interaction~\cite{fu2025mobilealoha,ha2025umionlegs,schuck2026smpc2rl}.
More recently, the functional scope of individual
system components has expanded: robot-use agents
increasingly generate actions directly~\cite{chu2026openrua,
song2026mobilerua,chen2026agenticmanip}, learned policies incorporate task
reasoning~\cite{pi2025pi05,new25arxiv260811739,geminiroboticsteam2025gr15}, and
whole-body controllers assume greater responsibility
for motion generation~\cite{ha2025umionlegs,
sundaresan2026homer}.
These developments loosen the one-to-one mapping from task reasoning and planning, action generation, and real-time control to planner, policy, and controller, so the same coordination requirement can be met by different allocations of responsibility.

Despite these changes in system design, existing surveys
have primarily examined mobile manipulation through the
lenses of robotic embodiments~\cite{thakar2023survey,
gong2023legged,gu2026humanoid,rahman2026quadruped},
motion planning~\cite{sandakalum2022motion}, and
knowledge representations~\cite{chen2026mobile}.
Broader reviews of robot manipulation have emphasized
planning and learning paradigms~\cite{bai2026embodied},
foundation model architectures~\cite{kawaharazuka2025vla,
shao2025large}, and scalable learning from heterogeneous
data~\cite{feng2026humanvideos}.
What remains unclear is how different systems meet the
same coordination requirements and how their allocation
of responsibilities shapes what must be learned and
executed. This raises a fundamental question: how should
coordination responsibilities be distributed across a
robotic system?

To judge how coordination responsibilities should be
distributed across a robotic system, we must first
understand what coordination a task requires, then
examine how a system meets those requirements and
what benefits its approach brings in practice.
We therefore examine mobile manipulation from a
\textbf{coordination perspective}, organizing our
survey around three questions illustrated in
Fig.~\ref{fig:overview}:

\begin{tcolorbox}[
    colback=QuestionBg,
    colframe=QuestionBlue,
    boxrule=0.6pt,
    arc=2pt,
    left=6pt,
    right=6pt,
    top=5pt,
    bottom=5pt,
    before skip=6pt,
    after skip=6pt
]
\begin{enumerate}[label=\textbf{Q\arabic*.}, leftmargin=2.8em,
                  itemsep=4pt, topsep=0pt, parsep=0pt]
    \item \textit{When is whole-body coordination essential?}

    \item \textit{How should whole-body coordination be achieved?}

    \item \textit{What benefits does whole-body coordination
    bring to real-world robotic systems?}
\end{enumerate}
\end{tcolorbox}

The first question has already been illustrated by the
door-opening example above (Fig.~\ref{fig:overview}, left).
When the intended manipulation constrains where the
robot should move, coordination is already required
at the planning stage. When these constraints evolve
during physical interaction, coordination must extend
into action generation and real-time control.
The nature of these dependencies thus determines
not only when coordination is needed but also what
a robotic system must account for.
With this understanding, we address the remaining
two questions from three complementary perspectives.

\endgroup

\paragraph{Coordination Mechanisms and Architectures.}
The second question is first a question of system design
(Fig.~\ref{fig:overview}, center).
We organize coordination mechanisms around three complementary
functions: \textit{Planning}, \textit{Acting}, and
\textit{Controlling} (PAC).
Planning selects subtasks and spatial goals while accounting
for subsequent interaction feasibility.
Acting generates coordinated mobility and manipulation
actions under spatial, temporal, and physical constraints.
Controlling adapts motion and effort through real-time feedback.
Rather than assuming separate modules for these functions,
we examine how interfaces shape the allocation of coordination
responsibilities and contrast tool-using generalists with
action-native robotics specialists.

\paragraph{Data and Representations.}
How coordination is achieved also depends on how it is
learned, which is determined jointly by data acquisition,
processing, and representations.
We compare the coordination information available from
human videos, sensorized demonstrations, robot teleoperation,
and simulation~\cite{sec4lambda02026,
xu2026hommi,fu2025mobilealoha,guo2026wanda},
and examine how processing preserves the dependencies
they capture.
Observation representations determine which dependencies
are exposed to a policy, while action representations
determine which ones the policy resolves and which it
delegates to the controller~\cite{sec4jauhri2024actpermoma,
sec4wang2026mof,sundaresan2026homer,ha2025umionlegs}.
These choices shape learning and generalization across
embodiments.

\paragraph{Evaluation, Applications, and Challenges.}
The third question asks what whole-body coordination
contributes in practice (Fig.~\ref{fig:overview}, right).
Task success alone cannot isolate the benefits of a
particular coordination mechanism~\cite{sec6burgess2023otm},
since the same outcome can be reached through different
coordination strategies.
We review benchmarks and evaluation metrics, comparing
reported performance across seven representative mobile
manipulation capabilities (Sec.~\ref{sec:benchmark}).
We then relate demonstrated capabilities to emerging
demands for integrated workflows, context-dependent physical
interaction, and sustained operation, and identify six open
challenges in realizing, learning, and evaluating
coordination.
Comparing benchmarks with applications also brings us back
to the first question, by indicating where whole-body
coordination is needed in practice.

\medskip

In summary, the main contributions of this survey are threefold:

\begin{itemize}

    \item \textbf{A Functional Taxonomy of Coordination Mechanisms
    and Architectures.}
    We introduce a unified taxonomy that separates coordination
    functions from their implementing modules. It provides a common
    basis for comparing responsibility allocations across embodiments
    and architectures.

    \item \textbf{A Coordination-Centric Analysis of Data and
    Representations.}
    We connect the coordination information available in data with
    the dependencies expressed in representations. This analysis
    clarifies what must be learned and what can be delegated to
    embodiment-specific components.

    \item \textbf{A Task-Grounded Perspective on Evaluation,
    Applications, and Future Directions.}
    We distinguish the coordination a task requires, the mechanisms
    a system employs, and the benefits those mechanisms confer.
    This distinction grounds diagnostic evaluation and identifies
    research priorities for practical deployment.

\end{itemize}

\paragraph{Organization of the Survey.}
Sec.~\ref{sec:background} establishes the foundations
of mobile manipulation, clarifies when coordination
is required (Q1), traces its historical evolution,
and positions this survey relative to existing reviews.
Secs.~\ref{sec:system}--\ref{sec:Representations} address
how coordination is achieved (Q2):
Sec.~\ref{sec:system} examines coordination mechanisms,
evolving functional boundaries, and competing architectural
perspectives, while Sec.~\ref{sec:data-acquisition}
and~\ref{sec:Representations} investigate data acquisition
and processing, and observation and action representations,
respectively.
Secs.~\ref{sec:benchmark}--\ref{sec:challenges} address
the benefits coordination brings (Q3):
Sec.~\ref{sec:benchmark} examines benchmarks and evaluation
methodologies, Sec.~\ref{sec:Application} discusses
application progress and emerging requirements, and
Sec.~\ref{sec:challenges} identifies open challenges and
future research directions.
Sec.~\ref{sec:conclusion} concludes the survey.

\section{Background}
\label{sec:background}

This section explains what we mean by coordination in mobile manipulation (Sec.~\ref{subsec:foundations}), traces how the problem has been approached over the past three decades (Sec.~\ref{subsec:advancements}), and positions this survey relative to existing reviews (Sec.~\ref{subsec:related_surveys}).

\subsection{Foundations of Mobile Manipulation}
\label{subsec:foundations}

Mobility lets a robot choose the conditions under which it manipulates. Take the task of retrieving an object from a shelf. Several base positions may bring the object within reach, but only some of them leave enough clearance to pull it out after grasping, so where the robot stands depends on what it intends to do there \cite{jiao2025smmp,stulp2012arplace}. The same holds for perception. A short move can reveal a previously hidden grasp \cite{sec4jauhri2024actpermoma}.

How the robot uses this freedom depends on its embodiment.
A wheeled robot mainly adjusts its base pose, for example to keep its arm away from singular configurations while the end effector follows a path~\cite{bayle2003manipulability}.
A legged robot can also raise, lower, or tilt its torso and shift its support contacts \cite{gu2026humanoid,rahman2026quadruped}.
In some quadrupedal systems, a leg can serve as the manipulator, so that the same limb alternates between supporting the body and handling objects \cite{gong2023legged,zhu2025relic}.
Hybrid wheeled-legged platforms combine rolling locomotion with articulated legs, pairing efficient base motion with active height and posture adjustment as well as transitions between rolling and stepping~\cite{schwarke2023curiosity}.
What matters to whole-body coordination is therefore not
which parts of the robot move, but how mobility and
manipulation influence each other.

This definition also sets the scope of the survey.
A robot that drives to a predefined location and then runs a fixed-base grasping skill completes a mobile manipulation task, yet nothing in the system coordinates where it stops with how it grasps.
If the stopping point is instead chosen for the grasp that follows, coordination has already taken place before contact.
If the robot has to keep hold of an object while its base or support changes, as when pulling a door open (Fig.~\ref{fig:overview}, left), coordination must continue throughout execution~\cite{zhang2025leggeddoors}.
This survey is concerned with the last two cases.

\newpage
\subsection{Evolution of Mobile Manipulation}
\label{subsec:advancements}

Research on mobile manipulation has unfolded around three enduring
physical problems---redundancy, placement, and contact---whose cited
solutions span several decades. Early work treated the mobile base as
extra degrees of freedom of a redundant arm, moving the platform to
keep the arm in a preferred workspace or high-manipulability
region~\cite{yamamoto1994coordinating,bayle2003manipulability} and
controlling base and arm within a single
formulation~\cite{seraji1998unified,khatib1999mobile}. Good motion
control, however, cannot make up for a poor stance: later work learned
action-related base distributions weighted by grasp
success~\cite{stulp2012arplace} and embedded base placement and
obstacle clearing into task and motion
planning~\cite{kaelbling2013integrated,garrett2020pddlstream,ch3ref02}.
Geometry alone also fails once an object moves or pushes back.
Whole-body predictive control and reactive architectures adapt base
and arm motion continuously during articulated-object interaction and
grasping on the move~\cite{ch3ref29,sec6burgess2023otm,wang2025doorbot},
while legged and humanoid controllers regulate contact wrenches
together with posture and balance, as when pushing a heavy
cart~\cite{jeon2024quadrupedal,zhang2025falcon,zou2026forpc}.

Learning and foundation models expanded how these behaviors are
acquired and specified. Deep Whole-Body Control~\cite{fu2023deepwholebody}
trained a unified reinforcement learning policy for a quadruped's legs
and arm, and Mobile ALOHA~\cite{fu2025mobilealoha} learned bimanual
mobile skills from whole-body teleoperation. Coordination does not
need to be learned end to end, however: UMI-on-Legs~\cite{ha2025umionlegs}
trains an end-effector policy on hand-held gripper data and leaves leg
motion to a whole-body controller. More recently, foundation models
(pretrained on broad data and adapted across downstream tasks) and
robot-use agents (vision--language models operating robots through
software interfaces) have made it practical to give a robot a goal
instead of a script. OK-Robot~\cite{liu2024okrobot} combines
open-vocabulary detection with navigation and grasping in unseen homes;
MoManipVLA~\cite{wu2025momanipvla} optimizes base and arm motion to
follow waypoints from a pretrained vision--language--action model; and
MobileRUA~\cite{song2026mobilerua} uses an agent to choose working
positions and command the base directly. Knowing which drawer to open,
however, says little about where to stand and how to move while
pulling it, and each system answers that second question with a
different mechanism.

\begin{figure}[!tp]
    \centering
    \includegraphics[width=\linewidth]{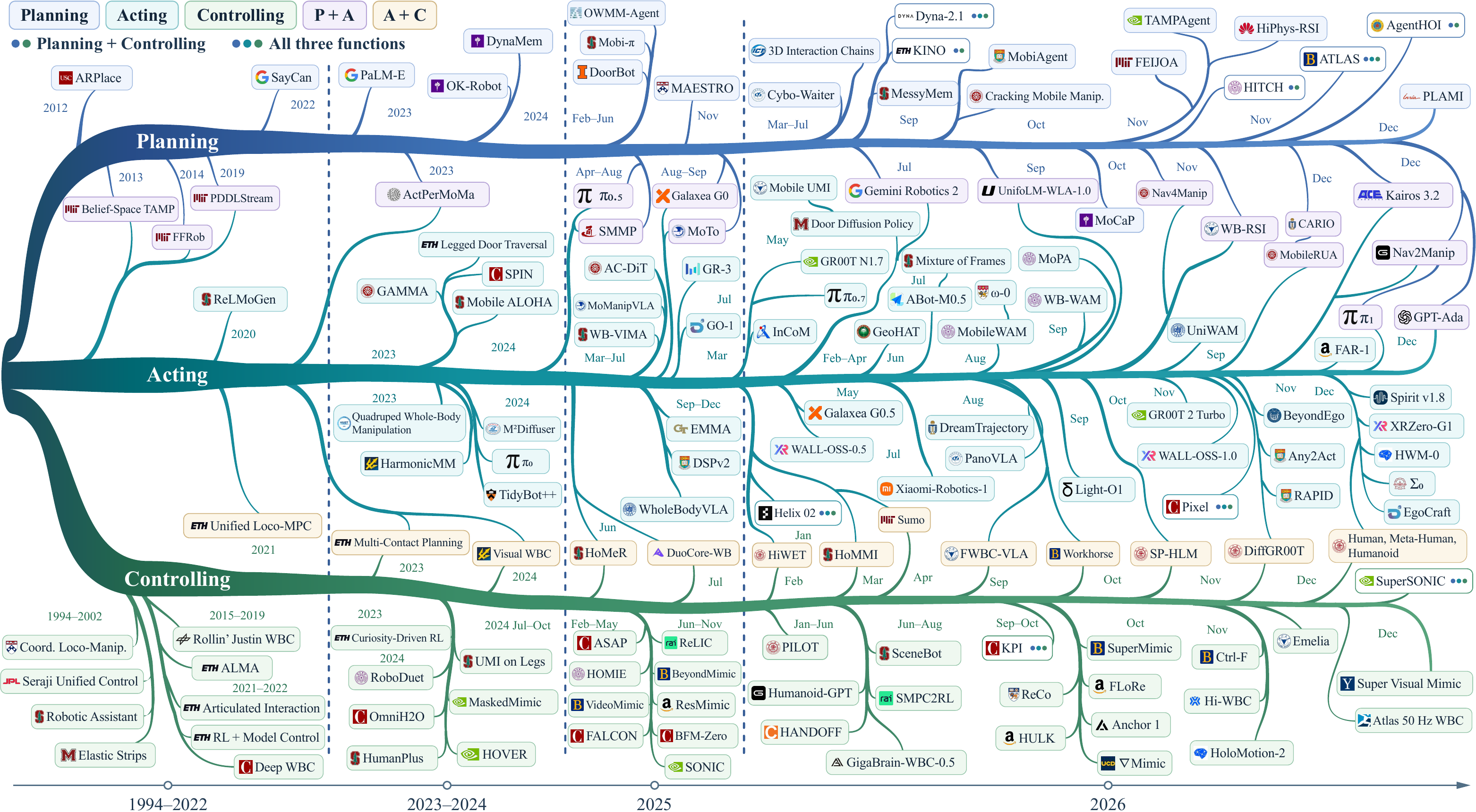}
\caption{\textbf{Temporal evolution of coordination in mobile manipulation.}
We include representative methods that address mobile manipulation
in simulation or on physical robots, along with general-purpose
whole-body controllers that support these tasks.
The three trunks represent the complementary PAC functions.
\textbf{Planning} (P) determines what to do and where to act through
task decomposition, skill selection, and base placement.
\textbf{Acting} (A) translates task goals and observations into
motion targets, trajectories, or action sequences.
\textbf{Controlling} (C) uses real-time feedback to track motion or
force references, redistribute motion and effort across the body,
maintain balance, and regulate contact forces.
We assign a method to multiple functions only when it explicitly
couples them during training or execution: shaded dual-function
nodes (P+A, A+C) connect to both corresponding trunks, whereas
dot-coded nodes (P+C, P+A+C) attach to the trunk of their primary
contribution (see legend, top left).
Time progresses from left to right; each branch covers the indicated
period, with methods ordered chronologically from trunk to tip.}
    \label{fig:coordination_timeline}
\end{figure}

Across these lines of work, successive paradigms address
mobility--manipulation coupling through the three complementary
functions introduced in Sec.~\ref{sec:intro}---\textit{Planning},
\textit{Acting}, and \textit{Controlling} (PAC): Planning selects
subtasks and stances for downstream feasibility, Acting generates
coordinated body and hand motion targets or action sequences, and
Controlling uses real-time feedback to allocate motion and effort
under balance and contact constraints.
Fig.~\ref{fig:coordination_timeline} maps representative developments
from 1994 to 2026 onto these three trunks: base placement and task and
motion planning fall mainly under Planning, visuomotor,
vision--language--action, and world--action policies under Acting, and
whole-body controllers under Controlling, with a growing share
spanning multiple functions. Over this span, the task given to the
robot has grown from following a prescribed end-effector path to
carrying out a natural-language goal in an unfamiliar home, pushing
the early problems of redundancy, placement, and contact into far less
controlled settings.

\subsection{Related Surveys}
\label{subsec:related_surveys}

Mobile manipulation has been studied by several research
communities, each approaching the problem from a different
direction.
Reviews of motion planning \cite{sandakalum2022motion} and of wheeled mobile manipulators \cite{thakar2023survey} focus on motion feasibility and decision-making.
Reviews of legged and humanoid robots \cite{gong2023legged,gu2026humanoid,rahman2026quadruped} concentrate on the physical constraints of each embodiment, and \citet{chen2026mobile} organize methods by the knowledge representations they use.
Broader surveys of robot manipulation and foundation models \cite{bai2026embodied,kawaharazuka2025vla,shao2025large,yu2026efficientvla,feng2026humanvideos} examine how robots acquire skills and generalize to new tasks, with mobile manipulation as one application among many.

These perspectives are complementary, but their boundaries 
do not always reflect how a robot solves a task.
Robots with different embodiments may adopt similar 
coordination mechanisms. For example, the wheeled HoMeR 
and the quadrupedal UMI-on-Legs both delegate whole-body 
motion generation to a controller through an end-effector 
interface~\cite{sundaresan2026homer,ha2025umionlegs}.
Conversely, systems using similar learning approaches may 
allocate coordination responsibilities differently.
Mobile ALOHA jointly predicts base and arm 
actions~\cite{fu2025mobilealoha}, whereas UMI-on-Legs 
leaves their coordination to a whole-body 
controller~\cite{ha2025umionlegs}.
A survey organized by
embodiment or by model architecture would group these systems for reasons unrelated to
coordination. The PAC framework in Sec.~\ref{sec:system} is our attempt to compare them on
that basis instead.

\newpage
\section{Mechanisms of Coordination between Mobility and Manipulation}
\label{sec:system}

The mutual constraints between mobility and manipulation shape skill selection and spatial planning at the task level, as well as the generation and regulation of whole-body motion during execution~\cite{ch3ref02,ch3ref06,ch3ref29}. We use the PAC framework to compare how different systems achieve whole-body coordination, starting with the decisions involved in \textit{Planning}, \textit{Acting}, and \textit{Controlling}. Systems vary in how they distribute these functions among components~\cite{rodriguez2026actionsagents,limx2026cosa}, and a single component may perform more than one function~\cite{pi2025pi05}. We first compare how each function addresses the constraints that mobility and manipulation impose on each other (Sec.~\ref{sec:system-routes}). We then examine how coordination responsibilities shift among agents, policies, and controllers (Sec.~\ref{sec:system-stacks}) and finally discuss competing perspectives on coordination architectures (Sec.~\ref{sec:coordination-perspectives}).

\subsection{Coordination Mechanisms at Each Functional Layer}
\label{sec:system-routes}

\begin{figure}[!tp]
  \centering
  \includegraphics[width=\linewidth]{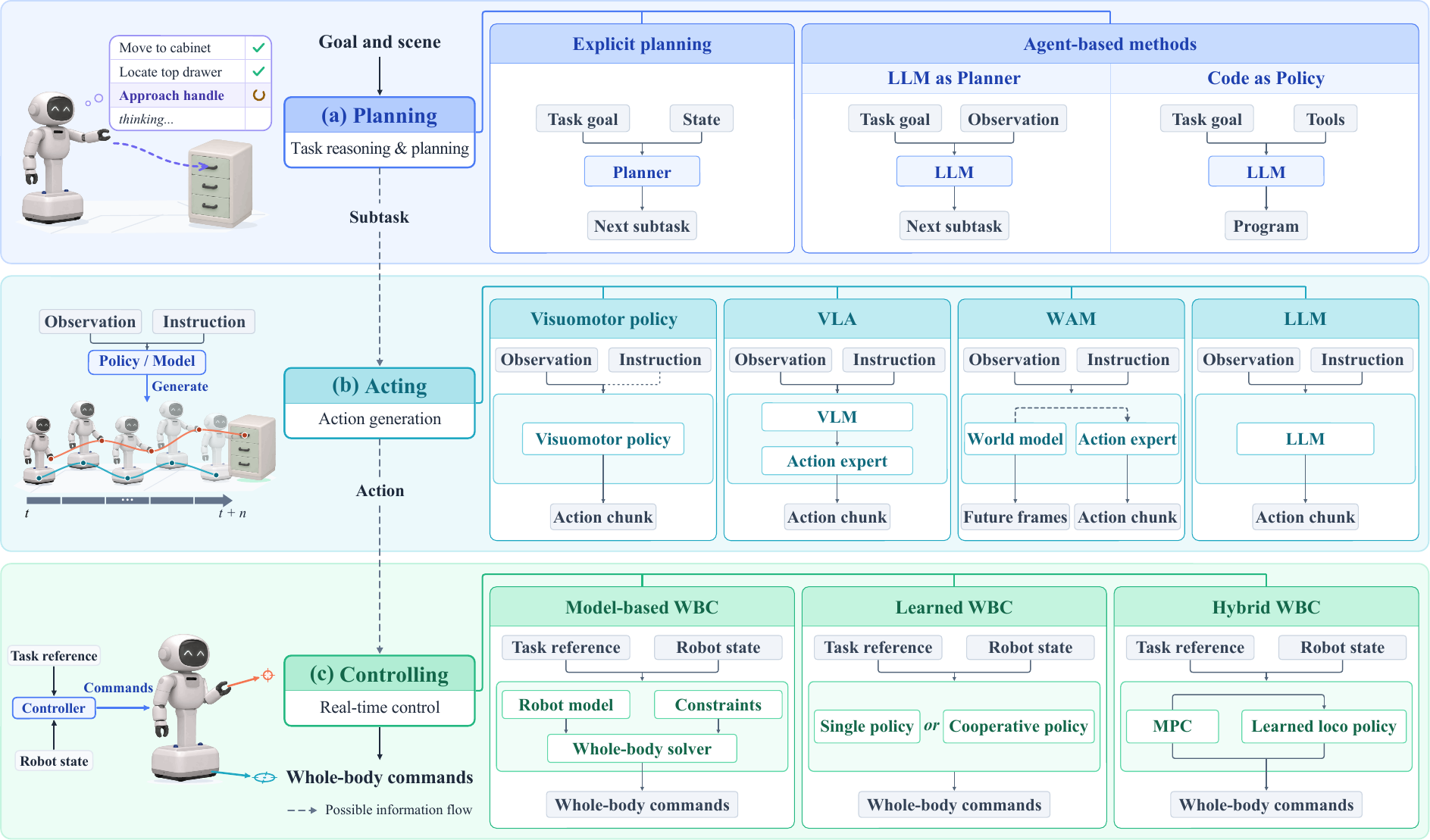}
  \captionsetup{justification=justified}
  \caption{\textbf{Coordination mechanisms in mobile manipulation.} Each row illustrates how mobility and manipulation are coordinated within a given function and compares typical architectures of representative methods. Dashed arrows between the three functions indicate possible information flow. \textbf{(a)}~In \textit{Planning}~(top), explicit planners select the next subtask through search or optimization. Agent-based methods use a large language model (LLM) to select the next subtask or generate an executable program. \textbf{(b)}~In the illustrated examples of \textit{Acting}~(middle), visuomotor policies map observations to action chunks, vision--language--action models (VLAs) use an action expert conditioned on vision and language, world--action models (WAMs) combine action generation with future frame prediction, and LLMs can generate action chunks directly from observations and instructions. \textbf{(c)}~In \textit{Controlling}~(bottom), model-based, learned, and hybrid whole-body control (WBC) methods generate whole-body commands from the robot state and task references. The hybrid example combines model-based allocation with learned locomotion.}
  \label{fig:coordination-mechanisms}
\end{figure}

Coordinating mobility and manipulation calls for different decisions in each of the three functions. In \textit{Planning}, the intended manipulation constrains where the robot moves, while obstacles along the way may require it to manipulate other objects first. In \textit{Acting}, the robot determines the relative timing and displacement of its body and hand during a skill. In \textit{Controlling}, the robot uses feedback to redistribute motion and effort across the body as its state or contact conditions change. For example, even after choosing a base pose that puts a drawer handle within reach, the robot still has to decide when to extend the arm relative to the motion of the base. If the base moves less than intended during the approach, the arm can extend farther to compensate and keep the hand on its desired trajectory. Fig.~\ref{fig:coordination-mechanisms} summarizes representative methods for coordinating mobility and manipulation across the three functional layers. These include explicit planning and agent-based methods for \textit{Planning}, visuomotor policies, VLAs, WAMs, and LLMs for \textit{Acting}, and model-based, learned, and hybrid approaches for \textit{Controlling}.

\subsubsection{Coordination in Planning}
\label{sec:system-s2}

\textit{Planning} is responsible for task-level reasoning. Given the goal, scene, and available skills, it determines the next subtask, the object involved, and where to act. These decisions depend on the mutual constraints between mobility and manipulation. A planned grasp or placement can limit the choice of approach direction, viewpoint, and body configuration at the start of a skill. Conversely, if the route is blocked, the robot may need to move an object before proceeding. Explicit planners use search or optimization to select the next subtask and its spatial parameters while accounting for the feasibility of later actions. Agent-based methods use language or vision--language models to choose the next subtask from current observations~\cite{deepmind2026geminirobotics2,shi2025hirobot} or to write executable code that specifies when to invoke navigation and manipulation skills.

\paragraph{Explicit planning and optimization.}
Explicit planners represent dependencies between mobility and manipulation through search variables, constraints, and optimization objectives. The position of a movable object can limit the routes available to the base. The base pose, in turn, helps determine which grasps and placements are feasible for the arm. A task and motion planner may therefore add a manipulation to clear a route or change how the robot approaches an object~\cite{ch3ref02,garrett2020pddlstream}. Keeping later actions feasible may also restrict the choice of approach direction or contact pose at an earlier step~\cite{jiao2025smmp,ch3ref07}.

Manipulation requirements can also guide the choice of navigation goals and approach paths~\cite{wu2025moto}. Possible criteria for comparing reachable base poses include grasp success probability, gripper clearance, and the similarity of the resulting camera view to those seen during policy training~\cite{stulp2012arplace,liu2024okrobot,ch3ref06}. When the target pose is uncertain, the level of confidence required for the grasp may determine whether the robot first moves to obtain another observation~\cite{kaelbling2013integrated}. Along the approach, a planner can weigh the information gained from candidate views against the reachability of the grasp~\cite{sec4jauhri2024actpermoma}.

\paragraph{Agent-based methods.}
The agent chooses where the robot should move based on the requirements of the intended manipulation. It then uses observations from the new pose to decide whether the manipulation can proceed~\cite{ch3ref08,ch3v2ref181,cybowaiter2026,jin2026cario}. The agent may make these decisions at successive planning steps or encode the corresponding conditions in an executable program~\cite{dong2026selfimproving,grid2026agentic}.

In the \emph{LLM as Planner} approach, the agent chooses the next subtask based on its relevance to the goal and the feasibility of the corresponding skill in the current state~\cite{ichter2023saycan,driess2023palme}. Scene observations help the agent decide whether to keep searching, change viewpoint, or initiate a grasp~\cite{owmmagent,ch3v2ref165}, while memory of object locations and prior interactions guides its choice of navigation goals and manipulation targets~\cite{sec4liu2025dynamem,ch3ref09,sec5chen2026robocasamem}. If the current base pose makes the intended manipulation infeasible, one option is to add a repositioning subtask before attempting it~\cite{ch3ref08,ch3v2ref181}. If no suitable base pose allows the robot to interact with a particular object, the agent can choose another object that meets the task requirements~\cite{ch3v2ref186}. Execution feedback may prompt the agent to retry or revise the subtask sequence, for example by adding a movement before the next attempt~\cite{ch3v2ref185,emmoe,ch3v2ref166}.

In the \emph{Code as Policy} approach, the agent encodes dependencies between mobility and manipulation in an executable program. Conditional statements and loops let the program invoke perception, navigation, and manipulation routines in response to observations and execution feedback, without a separate model decision for each call~\cite{grid2026agentic,liang2023codeaspolicies,shi2026maestro}. For instance, the program might call a routine that evaluates candidate base poses by grasp feasibility. Once the base has moved, the routine can use updated observations to reassess feasibility before allowing the grasp to proceed~\cite{ch3v2ref180}. If the required conditions remain unmet, execution feedback can guide further revisions to the program or the approach strategy~\cite{chu2026openrua,shi2026maestro,ch3v2ref180}.

\subsubsection{Coordination in Acting}
\label{sec:system-s1}

\textit{Acting} maps a task or skill goal and current sensory observations to an action or a short sequence of motion references. Coordination in \textit{Acting} involves determining the direction, extent, and relative timing of body and hand movements with respect to the object during a skill. The feasibility of the intended manipulation can guide the transition from navigation to manipulation~\cite{m4m,nav4manip}. During execution, body motion can extend the arm's reach or require the arm to compensate to keep the hand on its intended path. One approach is to use a policy to generate base and arm motions jointly~\cite{new25arxiv230504866,sec5jauhri2026wholemoma,yu2026doordiffusion}. Another is to plan the two motions as a single trajectory under scene and task constraints~\cite{ch3ref15,sleiman2021unifiedmpc}. When a policy specifies task-space targets for the hands, a whole-body controller can determine how the base and joints should move to track them~\cite{sec4wang2026mof,ch3ref04}.

Action policies differ in how they use observations, instructions, and predictions to generate motion. Visuomotor policies predict actions from visual observations and robot state. Some policies also condition these predictions on language instructions~\cite{sec42liu2025rdt,chen2025acdit,cousineau2025atlaslbm} or goal images~\cite{sec4octo2024,pi07_2026}. Vision--language--action models (VLAs) use a vision--language backbone to guide action generation from the instruction and the observed scene~\cite{cheang2025gr3,unitree2026unifolmwla}. World--action models (WAMs) use predictions of future observations or motion during training or action selection~\cite{nvidia2026cosmos3}. Large language models (LLMs) can generate motion targets or short action sequences directly from task instructions and observations~\cite{dong2026selfimproving}. A single policy may combine these approaches, which can also use similar mechanisms to coordinate base and arm motion.

\paragraph{Visuomotor policies.}
Visuomotor policies coordinate base and arm motion by mapping visual observations and robot states to actions that regulate the spatial and temporal relationships between the robot and the target object~\cite{gao2025duocorewb}. Body-mounted and wrist cameras can offer complementary views of the approach and the interaction at the hand~\cite{sec4huang2026mobileumi,jiang2025galaxeag0}. Some policies also combine image features from multiple views with three-dimensional scene geometry to guide whole-body motion~\cite{su2026dspv2}. Mobility, in turn, can improve the visual information available for manipulation. The robot might move to bring the target into view or to refine its estimate of feasible grasps from successive viewpoints~\cite{ch3ref17,zhang2024gamma}.

Demonstrations and task rewards offer two ways to learn the spatial and temporal relationships between base and arm motions. Action Chunking with Transformers (ACT)~\cite{sec4zhao2023act} and Diffusion Policy~\cite{sec4chi2023diffusionpolicy} predict short action sequences from visual observations. On Mobile ALOHA~\cite{fu2025mobilealoha}, both methods learn from teleoperation to predict base and dual-arm commands over the same time horizon. The coordination seen in a demonstration depends on the kinematics of the base. An omnidirectional base, for example, allows the robot to move sideways while the arm wipes a surface~\cite{ch3ref23}. Mapping human demonstrations to the robot provides another source of supervision~\cite{ch3ref18,wang2026xrzerog1}. Task rewards can likewise favor base movements that bring more of the surface within the arm's reach during wiping~\cite{yang2024harmonicmm}.

The action representation determines whether the policy selects one subsystem at a time or can command the base and arm concurrently. RT-1~\cite{sec4brohan2022rt1} uses a mode variable to select base or arm control. ReLMoGen~\cite{xia2021relmogen} chooses a subgoal for one subsystem and passes it to a motion planner. Among policies that issue both commands at once, some condition arm or torso motion on a predicted base trajectory or on features that encode the intended base motion~\cite{ch3ref13,chen2025acdit}. This conditioning lets the policy account for how the base displaces the hand when predicting arm motion. Other policies exchange information in both directions during decoding, allowing the intended arm motion to influence the base prediction as well~\cite{sec4liu2026incom,sec4zhu2026geohat}.

\paragraph{Vision--language--action models.}
Vision--language--action models use task instructions and visual observations to coordinate base and arm motion according to the demands of the intended manipulation. These models differ in how they determine the base motion needed for manipulation. In one approach, the policy specifies end-effector waypoints, leaving a trajectory optimizer to select base poses from which the arm can follow them~\cite{wu2025momanipvla}. In other VLAs, a single policy learns to coordinate the two motions by predicting both base and arm commands conditioned on the task instruction~\cite{black2025pi0,pi2025pi05,sec4baik2026simvla,sec4zhou2026dexroam,sec4xiaomi2026robotics1}. As the base moves, the robot's viewpoint changes. Retaining spatial information about the manipulation target helps the robot coordinate its movements throughout the approach. Panoramic observations widen the field of view, while spatial maps or memory of earlier interactions preserve target information across changes in viewpoint~\cite{sec4yang2026panovla,serf,ch3ref19}.

When a VLA generates both motions, coordination depends on how the model couples its predictions and how much of the motion its commands prescribe. One design allows the mobility and manipulation branches to exchange information during prediction~\cite{chen2026mopa}. Another uses a single model to generate separate action tokens for the arms and lower body in a shared sequence~\cite{new25arxiv260811739}. In humanoid VLAs, the command space also determines which aspects of coordination the controller handles. Some policies pair arm targets with locomotion or posture commands and leave gait execution to the controller~\cite{jiang2026wholebodyvla,wei2026psi0,nvidia2026gr00tn17g1}. Others specify the relation between body and hand motion in greater detail by outputting a whole-body motion representation together with separate hand or finger targets~\cite{sec42han2026champ,sec5chen2026humego,archon2026anchor1}.

\paragraph{World--action models.}
World--action models use predictions of future observations or motion to capture how mobility and manipulation jointly affect the robot's interaction with its environment. During training, predictive objectives range from estimating future visual features~\cite{yang2026beyondego} to predicting visual states and body motion jointly~\cite{sec4li2026omega0,ch3v2ref190,ch3v2ref169,wang2026hwm0}. Supervision can also link navigation to the subsequent manipulation by specifying the base position and heading from which the arm should act~\cite{ch3v2ref191}. Some models predict future states only during training. Once deployed, these policies generate actions directly from current observations~\cite{fan2026mobilewam}.

During execution, predictions of the combined effects of body and limb motion can guide either the generation of whole-body commands or the choice of a command sequence. In generative approaches, predicted visual transitions or intermediate features from a video model condition the next movement~\cite{chen2026abotm05,encsyncmotionwam,wei2026xpace,you2026kairos32,liao2026genieenvisioner}. This use of visual prediction extends to humanoids coordinating the feet, trunk, and hands~\cite{ch3v2ref171} and to quadrupeds using a foreleg for manipulation~\cite{sec5long2026qlmbench}. A model may favor sequences of base and arm commands whose predicted hand paths stay closest to the intended manipulation path~\cite{ch3ref21}.

\paragraph{Large language models.}
Large language models can coordinate base and arm motion by generating actions directly from task instructions and sensory feedback. For example, the model can specify base velocities to bring a target within reach and end-effector pose increments to adjust the hand's position and orientation relative to the target~\cite{song2026mobilerua}. Sec.~\ref{sec:system-stacks} examines in more detail how a single agent combines task reasoning and planning with action generation.

\subsubsection{Coordination in Controlling}
\label{sec:system-s0}

\textit{Controlling} tracks motion or force references in real time by updating whole-body commands based on the measured robot state. As the robot moves or its load changes, the controller adjusts how the base or legs, torso, and arms share the motion and effort required for the end-effector task, subject to reachability, support, and contact constraints~\cite{zhang2026fwbcvla,bellicoso2019alma}. Even if the hand reference stays fixed, the arm may need to compensate for deviations in base motion. Conversely, a change in the load at the hand may require the robot to adjust its posture or gait to sustain contact. How much freedom the controller retains to redistribute motion depends on which variables the reference specifies~\cite{liu2026holomotion2}. Model-based controllers use explicit robot models to allocate motion and effort, learned controllers acquire coordination strategies through training, and hybrid controllers combine model-based allocation with learned locomotion.

\paragraph{Model-based whole-body control.}
Model-based whole-body controllers distribute the motion required for an end-effector task across the available degrees of freedom in the base, torso, and arms. Kinematic formulations exploit redundancy to preserve arm manipulability~\cite{yamamoto1994coordinating,bayle2003manipulability} or to satisfy joint and obstacle constraints while tracking a hand target~\cite{seraji1998unified,sundaresan2026homer,xu2026hommi}. Operational-space control allows the controller to adjust posture while maintaining a primary motion or force objective~\cite{khatib1999mobile}. On legged platforms, moving the trunk can extend the gripper's reach subject to foot-contact and joint torque constraints~\cite{bellicoso2019alma}.

Feedback allows the controller to revise this allocation as the environment or contact conditions change. One option is to deform the whole-body path around an obstacle while preserving the end-effector task~\cite{brock2002elastic}. If the base deviates from its path, the arm can compensate so that the hand continues to track its reference~\cite{ch3ref29}. Under external forces, the controller may coordinate the compliant response of the upper body and base~\cite{dietrich2016justin}. When contact shifts between the hand and the base, the controller can coordinate the transition by adjusting the relative priorities of their tracking tasks~\cite{ch3ref28}.

\paragraph{Learned whole-body control.}
Learned whole-body controllers use trained policies to coordinate leg, trunk, and arm motion based on task references and the robot's current state. A single policy can engage the trunk or legs to reach beyond the arm's nominal workspace~\cite{fu2023deepwholebody} or use a forelimb for both support and object interaction on a wheeled-legged robot~\cite{schwarke2023curiosity}. With separate policies, the arm policy may request a change in body orientation from the locomotion policy~\cite{ch3ref31}. References that specify the motion of several body parts prescribe more of their coordination in advance. A learned tracker can maintain balance while following end-effector and base commands~\cite{ch3v2ref184,cao2026hiwet,liu2025visualwbc}, locomotion and upper-body posture commands over uneven terrain~\cite{cui2026pilot}, or motion references for multiple links or the whole body~\cite{ch3v2ref178,ch3v2ref170,ch3v15source2,ch3ref05,liao2026beyondmimic}.

During sustained contact, learned controllers may use the object's response or the load on the robot to adjust how it supports and moves the object~\cite{xhumanoid2026hiwbc}. Object-conditioned residual policies correct a motion tracker's output when the interaction deviates from its reference~\cite{ch3v2ref179}. Learned controllers can track a desired contact force alongside a motion reference~\cite{zhao2026ctrlf} or maintain gait and hand tracking under unknown wrist forces~\cite{zhang2025falcon}. During pushing or carrying, posture and gait may adapt to the estimated load at the hands~\cite{zou2026forpc} or to loads borne at the wrists or against the torso~\cite{ch3v2ref199}.

\paragraph{Model-based allocation with learned locomotion.}
Hybrid controllers coordinate arm motion with a learned gait by modeling the coupling between the two subsystems. Predicting the forces and torques that planned arm motion transmits to the base lets the locomotion policy anticipate the disturbance~\cite{ma2022combining}. Conversely, a predictive controller can use an identified model of the closed-loop gait response to select locomotion commands and arm velocities jointly~\cite{ch3ref34}. The same principle extends to learned whole-body controllers, for which a sampling-based planner selects trunk and limb commands based on their predicted effects on the object~\cite{zhang2026sumo}.

Coordination decisions in \textit{Planning}, \textit{Acting}, and \textit{Controlling} are closely interrelated. When opening a door, a robot chooses where to stand (\textit{Planning}), when to step back (\textit{Acting}), and how to compensate with its arm if the step falls short (\textit{Controlling}). A model predictive controller can schedule the step and correct tracking errors through feedback. In recent systems, individual modules increasingly take on coordination responsibilities that span multiple functional layers.

\subsection{One Module Can Span Multiple Functional Layers}
\label{sec:system-stacks}\label{sec:system-summary}

\begin{figure}[t]
    \centering
    \includegraphics[width=\linewidth]{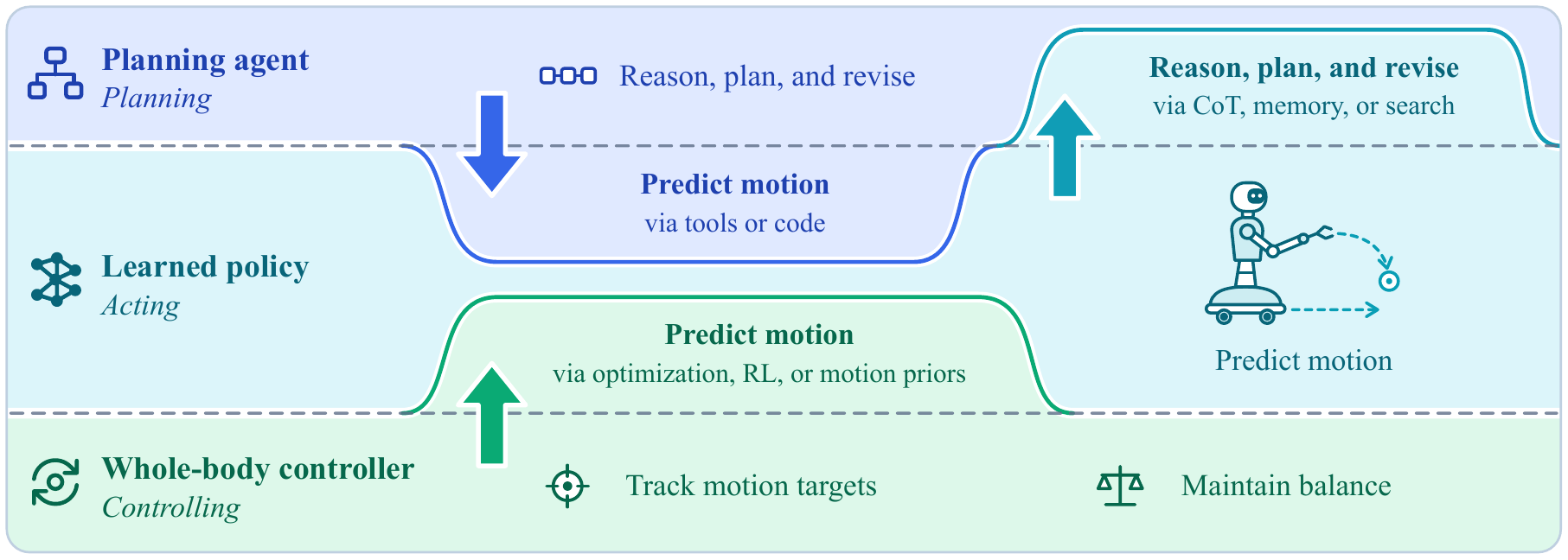}
    \caption[Functional expansion across layers in mobile manipulation.]{\textbf{Functional expansion across layers in mobile manipulation.} Dashed lines mark conventional layer boundaries. Each solid arrow marks a cross-layer role and its enabling mechanisms. \textbf{A~planning~agent~(\textcolor[HTML]{3566E9}{$\boldsymbol{\downarrow}$})} can predict motion via tools or code. \textbf{A~learned~policy~(\textcolor[HTML]{109DB6}{$\boldsymbol{\uparrow}$})} can reason, plan, and revise via chain-of-thought (CoT), memory, or search. \textbf{A~whole-body~controller~(\textcolor[HTML]{0AAA74}{$\boldsymbol{\uparrow}$})} can predict motion via optimization, reinforcement learning (RL) policies, or motion priors.}
    \label{fig:boundary-squeeze}
\end{figure}

Mobile manipulation requires \textit{Planning}, \textit{Acting}, and \textit{Controlling}, yet these functions need not map one-to-one onto separate modules~\cite{song2026mobilerua,pi2025pi05,ch3ref04} (Fig.~\ref{fig:boundary-squeeze}). Which module coordinates the base and arm depends on what each upstream interface specifies and leaves open: a planning agent can command motions directly, a learned policy can revise subtasks, and a whole-body controller can synthesize future body motion from hand targets alone.

\paragraph{Planning agents.} A planning agent expands downward into \textit{Acting} via tools and code. When fine-grained interfaces expose motion decisions previously hidden inside fixed skills, a multimodal large language model (LLM) can coordinate movement directly through callable primitives or executable programs. Agents intervene through two complementary mechanisms: invoking fine-grained pose or perception tools---such as simulation-trained pose prediction in PEAR~\cite{tang2026pear} and tool-assisted grasp selection in Fast-RUA~\cite{guo2026fastrua}---or synthesizing local control loops, as in OpenRUA's Python feedback code after a missed grasp~\cite{chu2026openrua}, to react faster than step-by-step model queries allow. Extending this control to base--arm coordination further requires exposing embodiment constraints to the agent: MobileRUA projects dual-arm reachability masks from the current base and torso state onto the camera view to guide arm choice and base repositioning, falling back from goal-level primitives to direct base, torso, and hand commands when blocked~\cite{song2026mobilerua}. Together, these systems show that finer tools and executable code move coordination out of fixed skills and into explicit reasoning, with interface design governing how deeply an agent can control base--arm coupling.

\paragraph{Learned policies.} A learned policy expands upward into \textit{Planning} via reasoning, memory, and search. These planning capabilities vary in depth. After a failed grasp, adjusting wrist angle is a motion-level correction, changing how an object is pulled is a strategy-level adaptation, and repositioning the base or clearing an obstacle is task-level replanning. $\pi_{0.5}$ uses one model to infer semantic subtasks at a lower frequency and generate continuous base and arm actions at a higher frequency~\cite{pi2025pi05}, showing that a hierarchy of decisions does not necessarily require a hierarchy of separate models. $\pi_{0.6}$-MEM adds short-term visual and long-term language memory. Fine-tuned on corrective demonstrations, the policy uses short-term memory to recall failures and adapt its strategy, such as reversing a refrigerator-door pull~\cite{torne2026mem}. In contrast, $\tau_{0}$-VLA uses a multi-model hierarchy, pairing a low-level policy with separate high-level reasoning models and a world model to allocate test-time compute to uncertain subtasks~\cite{cai2026tau0vla}. How much task reasoning belongs inside one policy versus explicit multi-model search remains open.

\paragraph{Whole-body controllers.} A whole-body controller expands upward into \textit{Acting} when it moves beyond instantaneous tracking to generate future body motion. Instantaneous task-space redundancy resolution---such as operational-space control, hierarchical QP, or HoMeR's constrained inverse kinematics~\cite{sundaresan2026homer}---remains within \textit{Controlling} (Sec.~\ref{sec:system-s0}), whereas anticipating future stepping or synthesizing full-body reference trajectories from sparse task-space targets constitutes \textit{Acting}. From future end-effector trajectories, UMI-on-Legs learns via reinforcement learning to anticipate leg stepping and posture~\cite{ha2025umionlegs}, and PolyMorphWBC plans base motion conditioned on the mounted arm's morphology~\cite{li2026polymorphwbc}. Other systems place a dedicated motion generator ahead of the tracker across varying levels of upstream specification, expanding hand-only trajectories in Whole-Body UMI~\cite{nai2026wholebodyumi} or sparse pelvis, wrist, and ankle targets in SP-HLM~\cite{ch3v2ref170} into full-body references. SuperSONIC instead bridges the two layers through compact motion and body-part intention tokens decoded by a 50~Hz perceptive whole-body controller (Sec.~5.4)~\cite{sec5luo2026supersonic}. Thus, the less an upstream policy prescribes about body motion, the more coordination decisions shift downstream.

\subsection{Generalist Agents or Robotics Specialists?}
\label{sec:coordination-perspectives}

\begin{figure}[t]
    \centering
    \includegraphics[width=0.75\linewidth]{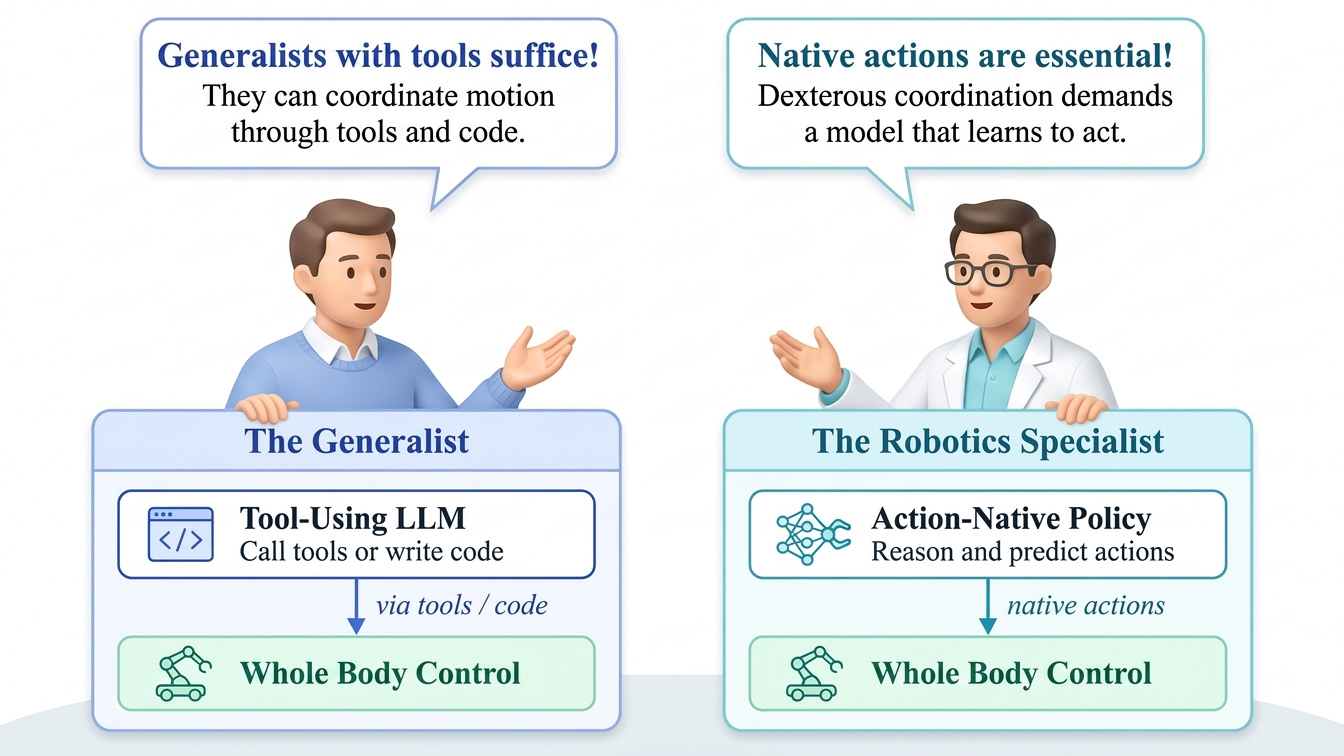}
    \caption{\textbf{Tool-Using Generalists vs. Action-Native Specialists.} A generalist coordinates motion through tools or programs (left). A robotics specialist learns to predict actions natively alongside language (right)~\cite{far2026far1}. Both designs allow cross-layer capabilities: a specialist can reason across tasks~\cite{xue2026ora,pi2026pi1}, and a generalist can predict motion directly~\cite{song2026mobilerua}.}
    \label{fig:s1-debate}
\end{figure}

A policy specifying only a hand trajectory leaves base timing to a controller (Sec.~\ref{sec:system-stacks}). When an upstream model must choose both motions, Fig.~\ref{fig:s1-debate} asks how it acquires that expertise: can a generalist rely on tools and code, or must a foundation model learn robot actions as a native modality? The debate centers on the foundation model itself: robot training and native action output are distinct---a robot-trained model can emit structured text commands~\cite{tang2026pear,ch3v2ref183}, and a generalist can invoke a learned policy as a tool~\cite{pieri2026plami}.

\paragraph{The case for the generalist.} Frontier multimodal LLMs already possess broad world knowledge, spatial reasoning, and in-context adaptability that transfer directly to embodied control without task-specific retraining. Through shared execution harnesses and fine-grained interfaces, frozen models adapt from in-context demonstrations and feedback in GPT-Policy~\cite{cheng2026context}, select motion-planned end-effector poses in RoboDojo~\cite{zhang2026astra}, coordinate base velocity and torso--arm motion in MobileRUA~\cite{song2026mobilerua}, drive humanoid whole-body loco-manipulation from human videos in ATLAS~\cite{ren2026atlas}, synthesize closed-loop feedback code in OpenRUA~\cite{chu2026openrua} and humanoid interaction programs over frozen behavior foundation models in AgentHOI~\cite{liu2026agenthoi}, and even invoke learned motor policies as callable tools in PLAMI~\cite{pieri2026plami} and the EBench harness evaluation~\cite{yao2026ebench} (Sec.~\ref{sec:comparative-results}). Scaling considerations reinforce this view: embodied robot datasets have not yet reached the scale or homogeneity needed to verify predictable scaling laws comparable to text and vision; because general-purpose foundation models already exhibit reliable scaling, channeling general intelligence through improving tool and control interfaces offers a more fundamental path forward. Frontier generalists such as GPT-Ada already illustrate this breadth, applying a single general-purpose model across diverse household and manufacturing robot tasks as well as unseen objects~\cite{openai2026gptada}. While inference latency has long been the main objection to LLM-driven control, systems acceleration and post-training are closing this gap: streaming multimodal interfaces such as Skydive~\cite{openai2026skydive} achieve sub-second reaction speeds via continuous video-in, action-out serving, and post-trained robot-use agents such as Fast-RUA~\cite{guo2026fastrua} bring robot command generation below one second.

\paragraph{The case for the robotics specialist.} Introducing robot actions as a native modality within a vision--language foundation model preserves open-world semantics and high-level reasoning while enabling high-frequency, coupled physical control. Ora interleaves language reasoning with five-token action chunks decoded at 30~Hz~\cite{xue2026ora}, and $\pi_{1}$ begins action prediction during multimodal pretraining, retaining broad vision--language understanding while substantially outperforming tool-using frontier generalists in physical execution throughput~\cite{pi2026pi1}. Routing low-level motor execution through lengthy chain-of-thought reasoning is misaligned with physical interaction: many coupled base--arm adjustments---such as coordinating wrist angle, pulling force, and base speed as contact changes---require fast, intuitive sensorimotor reflexes rather than high-level deliberation, making direct action learning a more natural inductive bias. The data bottleneck facing specialists is itself easing as foundation models become stronger at 3D scene modeling and automated simulation construction: real-to-sim-to-real frameworks such as Narcissus reconstruct physically faithful digital twins from ordinary videos across diverse robots, making scalable simulated experience a practical engine for scaling action-native models~\cite{sec4cao2026narcissus}. As both low-latency generalist serving and scalable embodied simulation advance, whether real-time, dexterous mobile manipulation will ultimately converge on tool-using generalists or action-native foundation models remains an open question.

\section{Data Acquisition and Processing}

\label{sec:data-acquisition}

\label{sec:data}

How a system divides coordination between policies and controllers (Sec.~\ref{sec:system}) shapes what supervision a learned policy needs. A mobile manipulator can reach the same object by moving its base, extending its arm, or combining both motions. Distinguishing these contributions requires knowing what was recorded and how each signal was obtained. Sec.~\ref{sec:data-sources} compares four data sources, and Sec.~\ref{sec:data-processing} examines how to align and validate their records and reconstruct coordinated motion.

\subsection{Data Sources}\label{sec:data-sources}

\begin{figure}[!t]
\centering
\begingroup
\setlength{\unitlength}{\linewidth}
\begin{picture}(1,0.39647)
\put(0,0){\includegraphics[width=\linewidth]{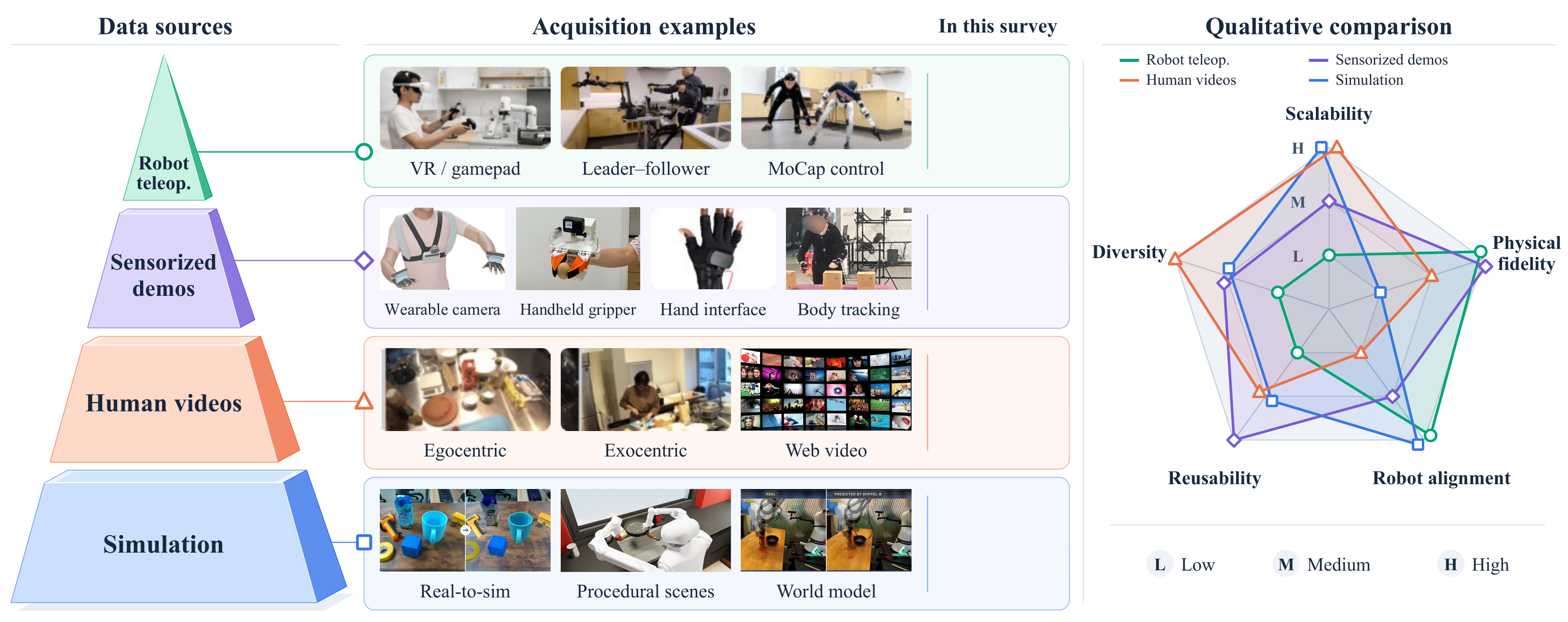}}
\newcommand{\mmSourceLinks}[5]{%
  \put(0.636,#1){%
    \makebox[0pt]{\color[RGB]{#2}\rule[-0.026\linewidth]{0.070\linewidth}{0.052\linewidth}}%
    \makebox[0pt]{\raisebox{0.0105\linewidth}{\makebox[0pt]{\hyperlink{source-#4}{\color[HTML]{#3}\fontfamily{ptm}\fontsize{6.7}{7}\selectfont\bfseries\S\ref*{#4}}}}}%
    \makebox[0pt]{\raisebox{-0.0135\linewidth}{\makebox[0pt]{\hyperref[#5]{\color[HTML]{192940}\fontfamily{ptm}\fontsize{5}{6}\selectfont Tab.~\ref*{#5}}}}}}}
\mmSourceLinks{0.3198}{243,252,248}{006C52}{sec:mm-robot-teleoperation}{tab:mm-teleop}
\mmSourceLinks{0.2299}{247,246,254}{573A9F}{sec:mm-sensorized-demonstrations}{tab:mm-sensorized}
\mmSourceLinks{0.1400}{255,246,242}{A04222}{sec:mm-human-videos}{tab:mm-datasets}
\mmSourceLinks{0.0501}{243,248,255}{214E97}{sec:mm-simulation-data}{tab:mm-sim}
\end{picture}\endgroup
\caption{\textbf{Data sources and their trade-offs in mobile manipulation.} \textbf{Left: Data pyramid.} Wider tiers indicate a greater potential volume of collected or generated data. \textbf{Middle: Acquisition examples.} Each row pairs representative acquisition methods with the relevant subsection and the corresponding dataset table in Appendix~\ref{app:datasets}. \textbf{Right: Qualitative comparison.} The radar chart compares scalability (ease of expanding data collection), diversity (coverage of tasks and environments), reusability (transfer of motion supervision across embodiments), robot alignment (compatibility with the target robot's observations and actions), and physical fidelity (realism of the recorded or generated physical interactions). Ratings reflect typical acquisition settings. Markers with identical ratings are slightly offset for clarity.}
\label{fig:mm-data-sources}
\end{figure}

\begin{figure}[!t]
    \centering
    \includegraphics[width=0.85\linewidth]{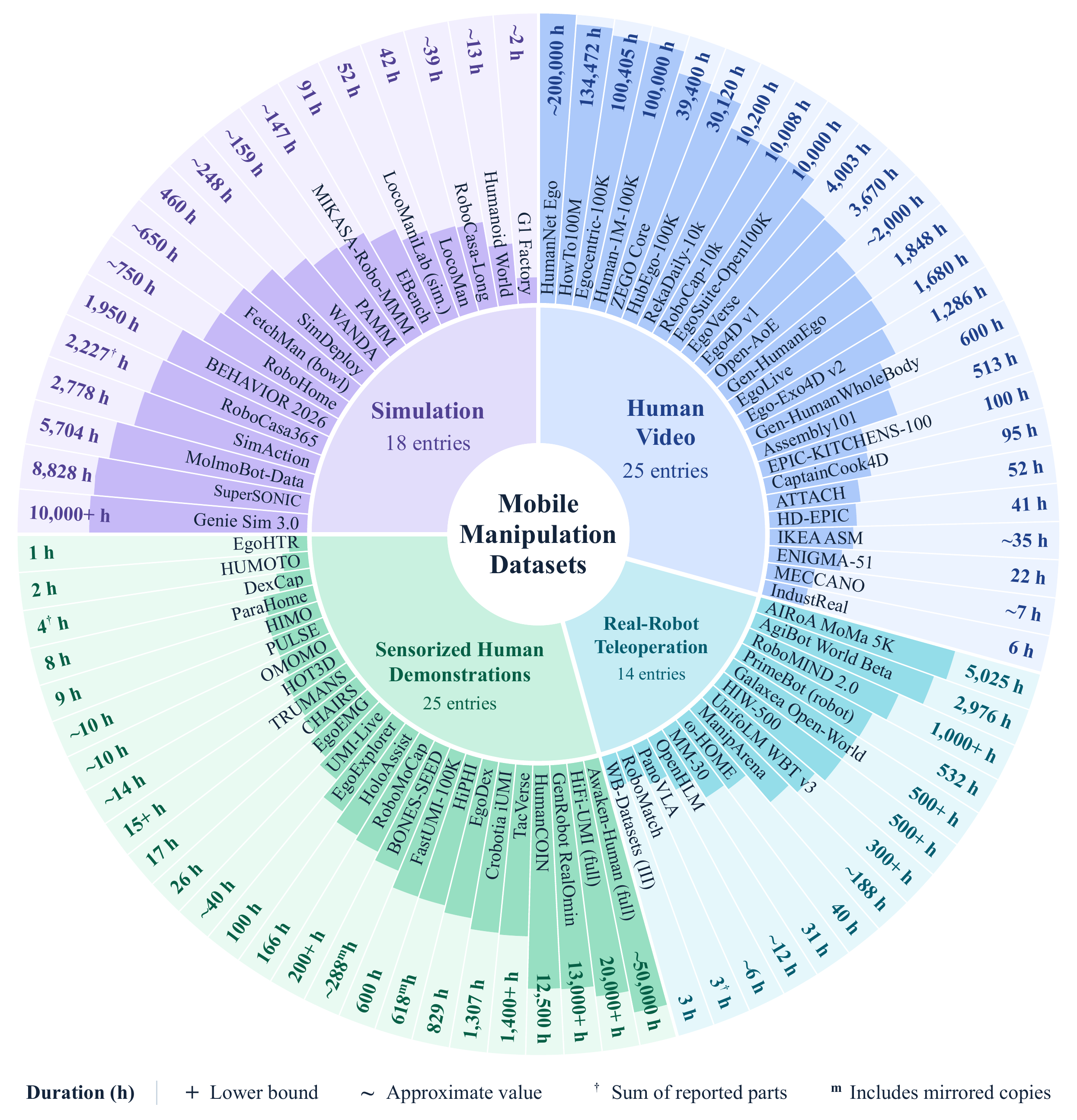}
    \caption{\textbf{Duration of mobile manipulation datasets.} The chart includes entries with reported hours in Tabs.~\ref{tab:mm-teleop}--\ref{tab:mm-sim}. Colors distinguish the data sources. Each outer sector represents a dataset entry. The darker fill shows duration on a logarithmic scale. For more details on the datasets, please refer to our
\href{https://captain-robotics.github.io/mobile-manipulation-survey}{project page}.}
    \label{fig:mm-dataset-sunburst}
\end{figure}

When a robot carries a tray around a corner, different combinations of base and arm motion can produce nearly identical tray paths~\cite{ha2025umionlegs}. Even if the tray stays level, a cup on it may slide~\cite{sec41huang2026steadytray}. The tray path alone thus shows neither how the body produced it nor what happened to the load. Interpreting such trajectories requires identifying who generated the motion and distinguishing measured signals from inferred labels. We examine four sources of supervision, namely robot teleoperation, sensorized human demonstrations, human videos, and simulation. A method may combine several sources~\cite{ren2026any2act}. Drawing on the data pyramid for embodied manipulation~\cite{sec41ye2026pyramid}, Fig.~\ref{fig:mm-data-sources} compares these sources along five dimensions. Tabs.~\ref{tab:mm-teleop}--\ref{tab:mm-sim} in Appendix~\ref{app:datasets} list representative datasets, and Fig.~\ref{fig:mm-dataset-sunburst} summarizes their reported durations.

\newlength{\mmPanelWidth}
\makeatletter
\newcommand{\mmPanelStyle}{%
  \captionsetup{format=plain,labelsep=quad,labelfont={sf,bf}}%
  \fontsize{8.5}{10}\selectfont
  \setlength{\tabcolsep}{2.5pt}%
  \setlength{\extrarowheight}{1.8pt}%
  \definecolor{mmDatasetLink}{HTML}{244A6B}%
  \hypersetup{urlcolor=mmDatasetLink}}
\makeatother

\newcommand{\mmComparisonStyle}{%
  \mmPanelStyle
  \setlength{\tabcolsep}{2.6pt}%
  \setlength{\extrarowheight}{0.8pt}}
\newcommand{\mmComparisonGroup}[2]{%
  \rowcolor{paperline!34}[0pt][0pt]%
  \multicolumn{#1}{@{}l@{}}{\rule{0pt}{2.3ex}\hspace{3pt}\textbf{#2}}\\*}

\subsubsection{Robot Teleoperation}\label{sec:mm-robot-teleoperation}

\leavevmode\raisebox{3.2em}[0pt][0pt]{\hypertarget{source-sec:mm-robot-teleoperation}{}}%
Robot teleoperation records what a physical robot observes and how it moves under human guidance~\cite{fu2025mobilealoha,new25arxiv240307869,fu2025humanplus,ahn2024autort}, and some systems also log the reference motion separately~\cite{sec4cao2026holosoma}. Not every recorded movement comes from the operator. The controller may choose the base motion for an end-effector target~\cite{new25arxiv240915095,ch3ref04}.

\paragraph{Acquisition.} Teleoperation interfaces differ in which movements the operator controls directly and which the robot must infer. Three common interfaces are \emph{handheld controllers}, \emph{leader arms}, and \emph{body tracking}. A gamepad maps buttons and joysticks to commands for the base, head, or torso~\cite{sec41palgamepad}. With tracked VR controllers, the operator can guide both end effectors while steering the base with a joystick~\cite{new25arxiv240307869,ch3ref04}. Mobile ALOHA frees both hands to move the leader arms by letting the operator push the base with the torso~\cite{fu2025mobilealoha}. The relative advantage of leader arms and handheld controllers depends on the task. In the Pixel study, participants tidied a pillow faster with leader arms than with VR joysticks, but the order reversed when they poured into a wine glass~\cite{ch3ref04}. With body tracking, the robot may have to infer much of the posture from a few tracked points. OmniH2O uses the positions of the head and hands to guide the whole body~\cite{sec41he2025omnih2o}. An inertial suit can supply segment orientations and relative joint angles~\cite{sec41arxiv260512347}, giving the robot a more complete reference for how the operator moved while reaching.

Whichever device is used, base control can be direct or assisted. Under direct control, the operator steers while adjusting arm targets~\cite{new25arxiv240307869,ch3ref04,ch3v15source1}. Under assisted control, the operator may specify only the desired end-effector motion. MoMa-Teleop, for example, learns to position the base so that the arms can reach the target while the robot avoids obstacles~\cite{new25arxiv240915095}. A policy trained on these base trajectories therefore also imitates the controller's choice of where to stand.

\paragraph{Strengths and limitations.} Teleoperation links motion on the target robot to its physical consequences, which can vary even when the commands do not. In Mobile ALOHA, open-loop replays of the same turn-and-touch demonstration produced different contact points~\cite{fu2025mobilealoha}. Synchronized measurements of the base, arms, and tray would reveal how the arms adjust as the turn varies and whether the tray stays level.

Operator time and hardware deployment limit collection at scale. SoloXR addresses operator time by integrating recording, rejection of unsuccessful demonstrations, and automatic resets into a single-operator workflow. In a tabletop comparison using the upper body of a G1 humanoid, it collected successful demonstrations faster than the baseline, largely by saving time before grasping and after release~\cite{sec41arxiv261221978}. Broader scene coverage, however, still requires deploying hardware at each site~\cite{sec4liu2026pixelumi}.

\paragraph{Supervision.} Reusing an action label across platforms requires knowing whether it denotes a command or a measurement~\cite{sec4openx2024}. Mobile ALOHA~\cite{fu2025mobilealoha} records arm targets from the leaders but estimates base velocity from wheel measurements (see the \href{https://github.com/MarkFzp/mobile-aloha/blob/739ff73a3c34520dc42e55d44c77380b367f9200/aloha_scripts/record_episodes.py}{recording implementation}). In MM-30, the action field duplicates the measured state at the same instant~\cite{tblmm302026}. When an action field records execution rather than the command, it cannot reveal tracking error. Estimating that error requires separate reference and response signals, as in Holosoma-Tracker~\cite{sec4cao2026holosoma}. Even compatible labels may supervise only part of the body. During co-training, Mobile ALOHA pads fixed-base demonstrations with zero base actions~\cite{fu2025mobilealoha}. These examples can teach a grasp but cannot show how the arms compensate during a turn.

\subsubsection{Sensorized Human Demonstrations}\label{sec:mm-sensorized-demonstrations}

\begin{figure}[!t]
\centering
\includegraphics[width=\linewidth]{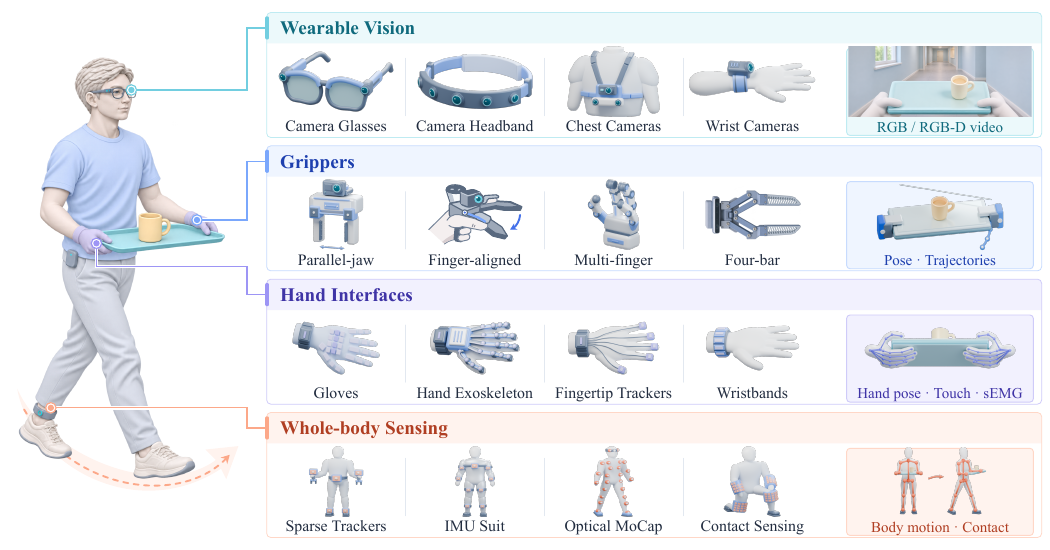}
\caption{\textbf{Sensorized human demonstrations for mobile manipulation.} Using a tray-turning task as an example, the figure summarizes \textbf{representative devices} across four groups---wearable vision, handheld grippers, hand interfaces, and whole-body sensing---and illustrates \textbf{typical information} they can provide. Individual systems may combine multiple groups and record additional signals depending on their sensor configuration.}
\label{fig:mm-sensorized-demonstrations}
\end{figure}

\leavevmode\raisebox{3.2em}[0pt][0pt]{\hypertarget{source-sec:mm-sensorized-demonstrations}{}}%
Sensorized human demonstrations capture body and tool motion and, with suitable sensors, physical contact~\cite{sec4chi2024umi,new25arxiv240609905,new25arxiv261010288,tblgrab2020}. Translating these measurements into action targets requires accounting for the robot's kinematic constraints~\cite{sec4liu2026pixelumi,sec4huang2026mobileumi}.

\paragraph{Acquisition.} Wearable cameras record the scene from the demonstrator's perspective, while instrumented tools provide a reference for the motion of the end effector. Head and chest cameras show the approach, while wrist cameras show how the hands meet the tray~\cite{sec4chi2024umi,new25arxiv240609905,xu2026hommi}. During a turn, the tray can move across the image even when held steady against the torso. Relating the images to the measured motion of the head and tools helps separate a change of viewpoint from an adjustment of the grasp~\cite{sec4yu2026egomi,sec4zeng2025activeumi} (Fig.~\ref{fig:mm-sensorized-demonstrations}). HALOMI records synchronized head and wrist views alongside head and hand trajectories~\cite{sec41zhao2026halomi}. For a handheld gripper, the Universal Manipulation Interface (UMI) estimates tool pose from images and inertial measurements and recovers gripper width from visual markers~\cite{sec4chi2024umi}.

Hand interfaces capture complementary aspects of a grasp through measurements of finger motion, muscle activity, and contact pressure. A demonstrator may tighten the grasp on the tray rim with little change in finger posture. Data gloves record finger motion during dexterous manipulation~\cite{sec4zhou2026dexroam}. In an electromagnetic glove, measurements of a known magnetic field locate the fingertips, from which a kinematic model estimates the joint configuration~\cite{sec41saggio2025glove}. Surface electromyography (sEMG) wristbands instead measure electrical potentials associated with muscle activity. These signals support gesture decoding~\cite{sec41kaifosh2025neuromotor} and, when paired with optical motion capture for training, hand pose estimation~\cite{sec41salter2024emg2pose}. To determine where the load bears on the hand, tactile sensors measure the distribution of contact pressure~\cite{new25arxiv261010288}.

Whole-body motion capture relates hand motion to torso rotation and gait. Inertial suits estimate body segment orientations from inertial measurement units (IMUs) and reconstruct posture using skeletal constraints. To correct their positional drift over long distances, Nymeria uses tracked device trajectories to align body poses and egocentric camera trajectories in a common frame~\cite{new25arxiv240609905}.

\paragraph{Supervision.} Local manipulation targets specify how the end effector moves and applies force. For motion, the reference frame matters. UMI represents motion through relative trajectories~\cite{sec4chi2024umi}, whereas Mobile UMI expresses hand motion in a chest frame to preserve displacement relative to the torso~\cite{sec4huang2026mobileumi}. When similar motions require different forces, pressure maps from TouchScale reveal how the load is distributed across contact regions~\cite{new25arxiv261010288}. ForceMimic instead measures tool loads with a force--torque sensor, compensates for tool weight under a quasi-static assumption, and jointly learns motion and force commands~\cite{new25arxiv241007554}.

Whole-body supervision links end-effector targets to posture and support conditions. Contact can be inferred~\cite{chen2026scenebot} or sensed directly. RoboMoCap infers foot contact from sole marker motion~\cite{new25arxiv261110994}, and PanTact senses contact at sites including the forearms and knees~\cite{new25arxiv261012558}. Aligning these contact events with wrist trajectories identifies the support phase during each hand adjustment. To transfer demonstrations to robots, EMBODY optimizes whole-body motion references using interactions reconstructed from smart-glasses tracking data~\cite{sec41arxiv261210702}. Pixel-UMI uses scene geometry to balance pose tracking against collision avoidance and accounts for measured joint tracking delays when estimating action labels~\cite{sec4liu2026pixelumi}.

\paragraph{Strengths and limitations.} Unlike teleoperation, portable devices let demonstrators collect data without deploying a robot on site~\cite{sec4chen2026supersuit}. RDT2 extends handheld gripper data collection to homes~\cite{sec4liu2026rdt2}. A shared tool interface also supports reuse across platforms~\cite{rewardai2026om1}. AIRoA-0 demonstrates policy transfer between different arms equipped with the same gripper~\cite{airoa0_2026}.

Measurement errors and differences between human and robot motion affect demonstration quality. HiFi-UMI checks for both. During recording, it flags blurred images and targets leaving the field of view, then screens trajectories for feasibility through offline replay~\cite{new25arxiv260725895}. Even with identical tactile hardware on the handheld device and robot, WT-UMI still requires contact phase alignment and pose correction~\cite{sec4jang2026wtumi}.

\subsubsection{Human Videos}\label{sec:mm-human-videos}

\leavevmode\raisebox{3.2em}[0pt][0pt]{\hypertarget{source-sec:mm-human-videos}{}}%
Human videos capture visible changes in body motion and object state~\cite{sec4damen2018epickitchens,sec4grauman2024egoexo4d}. They can reveal task steps, visual relations, and motion goals~\cite{huang2026egocraft}, but determining how a robot should coordinate mobility and manipulation to achieve those goals usually requires additional data or models~\cite{sec41ma2026humanvideos,new25arxiv220312601,new25arxiv240501527}.

\paragraph{Acquisition.} Egocentric and exocentric views reveal complementary aspects of coordination. As a person carries a tray around a corner, a head camera can show grip adjustments, but turning the head also shifts the rim in the image. An external view of the torso and hands can reveal whether the adjustment precedes or follows the turn. EPIC-KITCHENS-100 records kitchen activities from the wearer's perspective~\cite{sec4damen2018epickitchens}. Assembly101 and Ego-Exo4D use multiple views to relate local manipulation to whole-body motion~\cite{sec4grauman2024egoexo4d,sec4sener2022assembly101}.

Web videos expand task coverage across both viewpoints, although selection criteria affect which behaviors survive filtering~\cite{sec41ma2026humanvideos,new25arxiv221204498}. VideoDex, for example, recovers wrist and finger motion from online footage~\cite{new25arxiv221204498}. Masquerade, however, discards clips with excessive camera motion~\cite{new25arxiv250809976}. In mobile manipulation, such a filter may also discard the approach to an object or a turn preceding a grasp.

\paragraph{Supervision.} The task steps, visual relations, and motion goals that videos reveal support three forms of transfer. Task-oriented transfer identifies steps and their intended effects~\cite{sec41ma2026humanvideos}. For instance, the tray leaving the table marks the transition from grasping to transport. VLMimic decomposes each demonstration into subtasks and extracts object-centric interaction trajectories~\cite{new25arxiv241020927}. XSkill instead learns skill prototypes shared across human and robot demonstrations~\cite{new25arxiv230709955}.

Observation-oriented transfer preserves visual relations that remain useful when a gripper replaces a hand, such as the grasp location relative to the rim. What transfers may be a representation or a reward. R3M pretrains a visual encoder on human videos~\cite{new25arxiv220312601}, and VIP derives visual rewards from goal-conditioned representations~\cite{new25arxiv221000030}. Ag2x2 addresses the change from hand to gripper directly by reducing sensitivity to hand appearance while preserving the image locations of both hands~\cite{new25arxiv250719817}.

Methods for action-oriented transfer differ in how they translate motion observed in video into robot commands~\cite{allshire2025videomimic,skild2026s1}. ATM conditions a policy on predicted image tracks~\cite{new25arxiv240100025}. Track2Act recovers object motion in 3D from such tracks and uses robot demonstrations to learn corrections to the resulting end-effector motion~\cite{new25arxiv240501527}. To open a drawer, for instance, the gripper must follow the path of the handle after grasping it. A robot with a shorter reach than the demonstrator may need to stand closer. The robot can adjust its stance to bring the handle within reach or plan a new approach and align the demonstrated motion with the drawer~\cite{sec45praxis2026,ren2026atlas}. Motion can also be learned without explicitly tracking the object. LAPA learns a latent motion representation from pairs of video frames and maps it to robot commands during fine-tuning~\cite{sec4ye2025lapa}.

\paragraph{Strengths and limitations.} Existing footage covers diverse tasks, objects, and environments at low marginal collection cost. The same clips can support skill discovery, visual pretraining, and motion prediction across robots~\cite{new25arxiv220312601,new25arxiv230709955,new25arxiv240100025}.

Video reveals only part of a physical interaction. A cup may visibly slide while the forces applied at the rim remain unknown. Even recovering metric hand and object trajectories requires a scale reference. H2O and HOI4D both obtain 3D labels from depth measurements, combined with pose refinement in H2O and with keypoint annotation in HOI4D~\cite{new25arxiv210411181,sec4liu2022hoi4d}.

Even complete hand trajectories do not determine how the robot should distribute motion between its base and arms~\cite{sec4liu2026pixelumi}. When pushing a cart, for example, the robot must keep its hands on the handle as it advances. Its steps need not match those of the demonstrator. EMBODY uses video and tracking signals from smart glasses to recover whole-body motion and refines it in simulation for tasks including cart pushing~\cite{sec41arxiv261210702}. Where the task is specified by a change in object state, that change can guide the generation of a new robot trajectory~\cite{sec41arxiv261228251}. In ReEnact, a coding agent derives a task specification from the video, and a physics-based compiler generates and checks the robot motion~\cite{sec45reenact2026}.

Successful tracking alone does not establish that the gait and contacts are plausible. In the study \emph{Human, Meta-Human, Humanoid}, fewer simulated trials passed when the authors required contact and gait checks in addition to the tracking criterion~\cite{sec41arxiv261223185}.

\subsubsection{Simulation}\label{sec:mm-simulation-data}

\leavevmode\raisebox{3.2em}[0pt][0pt]{\hypertarget{source-sec:mm-simulation-data}{}}%
Simulation generates mobile manipulation trajectories under controlled conditions and records both robot states and environmental responses~\cite{ha2025umionlegs,sec41huang2026steadytray}, such as whether the cup slides on the tray. Holding the task and environment fixed allows researchers to compare how different strategies for coordinating the base and arms affect stability and task success.

\paragraph{Simulation environments.} Simulated environments can be assembled from existing assets, generated procedurally, or reconstructed from real scenes. Reusing object models lets researchers vary the layout of obstacles and workstations while holding object geometry fixed. In NVIDIA's warehouse prototype, a multimodal model generates code to assemble robots and warehouse assets in a physics simulator~\cite{sec41nvidia2026agentsim}. Procedural generation allows the same task to be studied across layouts that change both the approach path and the positions from which the target is within reach. RoboCasa365 varies both kitchen layouts and appliance configurations~\cite{sec5nasiriany2026robocasa365}, while SAGE generates and checks indoor layouts from text descriptions~\cite{sec41xia2026sage}. Reconstructing a specific scene helps reproduce the spatial constraints under which a demonstration was recorded~\cite{sec4wang2026embodiedgenv2,sec41arxiv261018835,gu2026r2w}. AHa-3D, for instance, converts room images into a Blender program and refines object placement against the input views~\cite{sec41xu2026aha3d}.

The physical properties assigned to objects determine which interactions a simulator can reproduce. A static model of a cabinet may suffice for planning an approach, but opening the door also requires a model of its hinge. In scenes rendered with 3D Gaussian splatting (3DGS), LEGS computes collisions with static surroundings on separate meshes~\cite{tblsim260601458}, whereas RISC-3D also models collisions with movable objects and joint limits on articulated parts~\cite{sec41chen2026risc3d}. The choice of contact model similarly depends on what the demonstration should capture. Habitat 2.0 uses a simplified grasp model for navigation and object rearrangement~\cite{sec6szot2021habitat2}. To test whether a reconstructed scene supports particular grasps and releases, Real2Gym replays them and uses failures to correct the scene or trajectory~\cite{sec41ren2026real2gym}. Learned world models offer another way to predict the consequences of an action~\cite{ch3v2ref174,wu2026diffgr00t}. The prediction may be a future image conditioned on robot motion~\cite{sec41arxiv260604463} or the deformation of an object inferred from multiview video and joint states~\cite{sec41huang2026soma}.

\paragraph{Trajectory generation.} Human demonstrations provide motion references for generating robot trajectories in simulation~\cite{ch3v2ref200,liu2026supervisualmimic,lu2026nablamimic}. The choice of reference determines which movements the robot must reproduce and which it can adapt to its own kinematics. In BiGym, a headset guides the body and handheld controllers guide the arms, with inverse kinematics resolving arm joint motion~\cite{new25arxiv240707788}. A video may supply a reference for the demonstrator's posture, as in GRAIL~\cite{tblsim260605160}, or for the object being carried. In Ego2Robot, constraining both wrists to follow the same tray trajectory keeps the wrist targets a fixed distance apart during transport~\cite{sec41arxiv261228251}. When a grasp is transferred to a new scene, adjusting the demonstrated motion to the object's new pose~\cite{sec4mandlekar2023mimicgen} may leave the grasp out of reach or out of view. MoMaGen therefore replans base and torso motion before replaying contact segments~\cite{new25arxiv251018316}.

Given a task goal or a partial motion reference, planners and control policies determine how the base and arms move together~\cite{xu2026emelia}. A planner can allow the reach to begin before the base stops by optimizing the timing of base, arm, and object motion jointly~\cite{new25arxiv260316861,tblsim260412565}. In reinforcement learning, the reward specifies which consequences of the movement matter. SteadyTray rewards the robot for maintaining load orientation, tray pose, and contact during transport~\cite{sec41huang2026steadytray}. The policy can adjust only the movements under its control. An upper-body expert generating demonstrations with a fixed lower-body policy must accommodate the resulting gait~\cite{sec4zhao2026agile}, whereas the controller in UMI-on-Legs can adjust both leg and arm motion to track the end effector~\cite{ha2025umionlegs}. A trained controller can also teach a policy with fewer observations~\cite{mmXueDoor}, for instance by labeling the states the student visits~\cite{mmHeViral}. When a robot learns from its own trials, even a successful delivery can be a poor demonstration of how to carry a box. A robot that stumbles may still reach the destination. Emelia checks both the outcome and the quality of the motion before adding a trial to the reference library for further training~\cite{xu2026emelia}.

\paragraph{Strengths and limitations.} Simulation allows demonstration volume and scene diversity to vary independently. SAGE scales up the collection of transport demonstrations across scenes through parallel simulation~\cite{sec41xia2026sage,nvidiaIsaacSimWeb}. To isolate the effect of scene diversity, Real2Worlds2Real increases the number of training environments while holding the demonstration count fixed~\cite{gu2026r2w}. The same trajectory can also supply several forms of supervision. ManiSkill3 supports replaying saved states to record additional images~\cite{mmTaoMS3,mmFetchDrawer,mmReplayDocs}, and SimVLA generates question--answer pairs about spatial relations and task progress alongside robot actions~\cite{sec4baik2026simvla}. The signals available for training depend on what a dataset records and releases. Genesis, for example, exposes contact forces between objects~\cite{mmGenesisContact}, but the standard demonstration format for Genesis-based ManiLadder lists multiview images and action labels without specifying contact forces~\cite{mmGaoLadder}.

Differences in contact conditions and actuator responses can limit transfer to hardware~\cite{ha2025umionlegs,sec41huang2026steadytray,sec4cao2026narcissus}. A video can show that a cup slides across the tray during a turn without providing a direct measurement of the contact forces. A simulator can report those forces directly, yet an inaccurate friction model may predict that the cup stays in place. Across the tasks evaluated in RISC-3D, average success was lower on hardware than in simulation~\cite{sec41chen2026risc3d}, but the gap alone does not identify its cause. Domain randomization trains policies to tolerate the mismatch by broadening the range of payloads, friction coefficients, and delays encountered during training. System identification instead aims to reduce it by calibrating model parameters against measured responses~\cite{ha2025umionlegs,sec41huang2026steadytray,sec4baik2026simvla}. Assessing calibration requires hardware tests~\cite{gu2026r2w,sec4cao2026narcissus} and care in separating the effects of model and controller changes. ASAP learns motion residuals from hardware data and incorporates the residual model into simulation training~\cite{mmHeASAP}. Narcissus revises the simulator, stress tests, and control program together, which makes the contribution of calibration alone difficult to isolate~\cite{sec4cao2026narcissus}. For mobile manipulation, hardware tests can also show whether differences in stability between coordination strategies observed in simulation persist on the physical robot.

A base trajectory may reflect an operator's steering, a planner's choice of path, or a controller's adjustment to track a hand target~\cite{fu2025mobilealoha,new25arxiv240915095,tblsim260412565}. In the PAC framework (Sec.~\ref{sec:system}), a successful approach can provide a goal for \textit{Planning}, such as a stance from which the robot can reach the cup. The commands issued along the way can supervise \textit{Acting}. To study how \textit{Controlling} corrects a deviation, we also need the measured response and its timing relative to the command.

\subsection{Data Processing}
\label{sec:data-processing}
\label{subsubsec:data_processing}

\begin{figure}[!t]
\centering
\includegraphics[width=\linewidth]{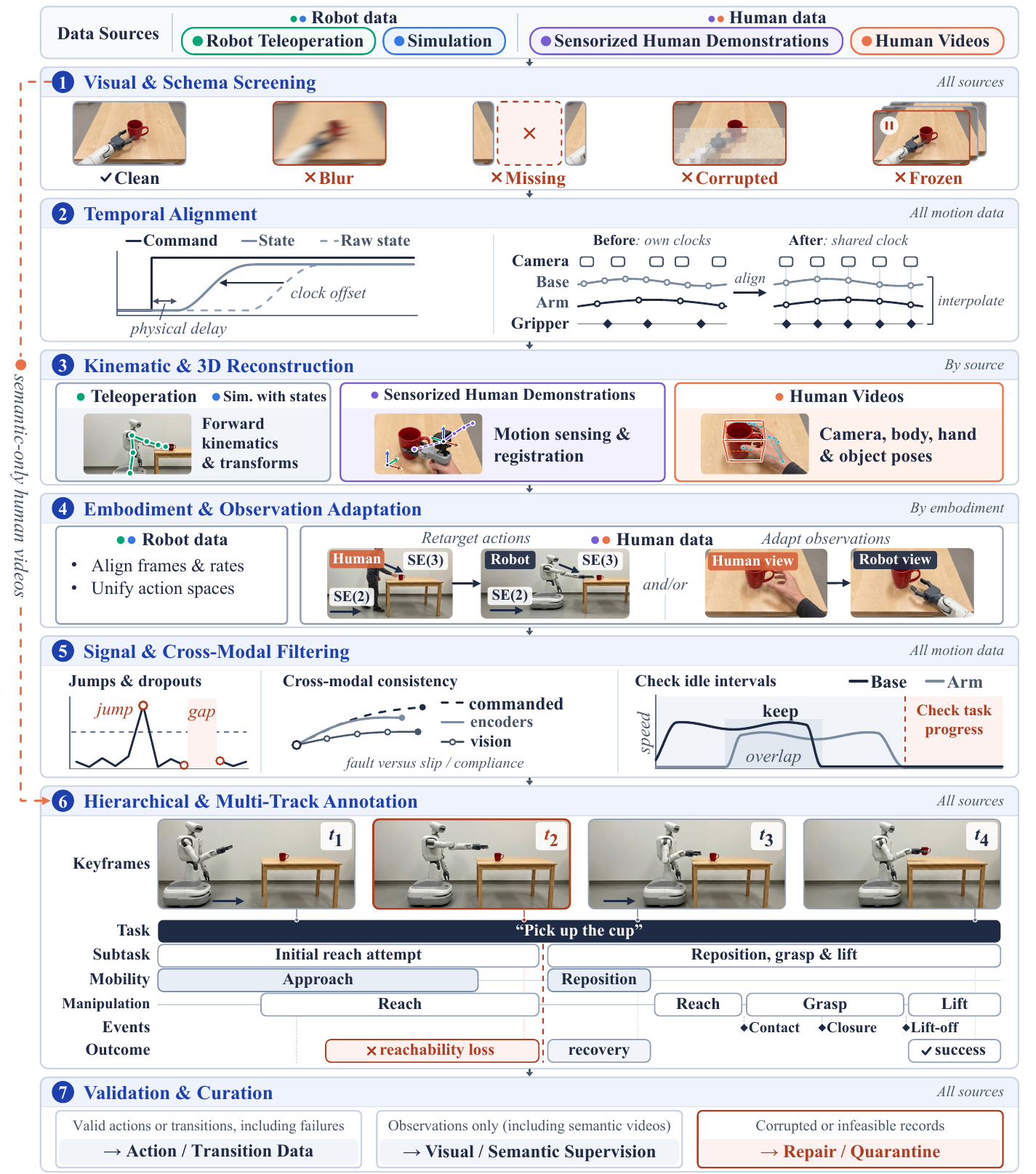}
\caption{\textbf{End-to-end data processing and curation pipeline for heterogeneous mobile manipulation datasets.} \textbf{(1) Screening} checks images, fields, units, and frames. \textbf{(2) Alignment} synchronizes streams while preserving response delays. \textbf{(3) Reconstruction} recovers motion from joint states, registered sensors, or images. \textbf{(4) Adaptation} retargets actions and adjusts viewpoints. \textbf{(5) Filtering} checks anomalies and pauses across signals. \textbf{(6) Annotation} links concurrent motions to events and outcomes. Here the cup is initially out of reach. Videos used only for semantics skip (2)--(5). \textbf{(7) Curation} validates actions and transitions, retains usable observations, and flags data for repair or quarantine.}
\label{fig:mm-processing-flow}
\end{figure}

Before raw recordings can supervise robot learning, processing must preserve the spatial, temporal, and physical dependencies between mobility and manipulation and associate coordinated behaviors with task outcomes. Fig.~\ref{fig:mm-processing-flow} illustrates the processing pipeline through a failed grasp and a subsequent recovery. The robot approaches a cup, misses it on the first attempt, repositions its base, and reaches again.

\paragraph{Visual and schema screening.}
Identifying when mobility and manipulation overlap requires distinguishing commands from measured motion and checking for gaps in the recording. An arm command and a measured base velocity may share a timestamp~\cite{sec4openx2024,fu2025mobilealoha} even though the arm has yet to respond. To establish whether the reach began before the base stopped, the joint measurements or video must capture the onset of arm motion. A dropped frame or a frozen view near that instant can make the order of events ambiguous~\cite{new25arxiv251224653}.

\paragraph{Temporal alignment.}
The apparent lag between a command and the resulting motion can include both a clock offset and an actuator response delay. Correcting the offset should preserve the physical delay. Shifting the measured base and arm trajectories independently to match their respective commands, for instance, can distort the duration of their overlap in Fig.~\ref{fig:mm-processing-flow}. Once the streams share a clock, continuous states can be interpolated at image timestamps, with discrete events such as gripper closure retained at their recorded times. A calibrated delay also helps recover action labels when a demonstration specifies only a desired trajectory. Pixel-UMI~\cite{sec4liu2026pixelumi} estimates each joint's tracking delay from paired targets and measured positions on the robot. It then uses the position that the retargeted joint should reach after that delay as the current action label.

\paragraph{Kinematic and 3D reconstruction.}
Kinematic reconstruction separates the contribution of base or torso motion to the end-effector trajectory from that of the arm. When a person walks with a tray, the hands travel forward even if they remain fixed relative to the torso. A robot that reproduces this displacement with its base and also commands the arms to follow the full world-frame displacement will carry the tray too far. Mobile UMI~\cite{sec4huang2026mobileumi} separates the two motions by registering the chest and handheld device trajectories in a common frame and expressing the gripper pose relative to the chest. For robot demonstrations, odometry supplies the base motion and forward kinematics gives the end-effector pose relative to the base~\cite{sec4li2025clone}. These signals show when the arm retracts to offset base motion while the gripper stays nearly still in the room.

Egocentric video alone leaves this decomposition ambiguous. Stepping forward and leaning over a table both move a head camera forward, and even a world-frame hand trajectory~\cite{new25arxiv250102973} may be consistent with either motion. To recover how the hand moves an object, one can reconstruct the person and object jointly in 3D and refine their relative poses using contact constraints~\cite{new25arxiv251211988}. A simulator can supply the object trajectory directly if it logs object poses. When only images predicted by a world model~\cite{sec41arxiv260604463} are available, object displacement still has to be estimated from those images.

\paragraph{Embodiment and observation adaptation.}
Retargeting adapts a demonstration to the robot's kinematics while preserving task constraints such as the path of the hand relative to the object~\cite{new25arxiv261008381}. Where a person bends forward to reach an object, a wheeled robot may lower its torso and extend its arm or move its base closer. For tasks that also require maintaining a grasp or keeping a foot planted, additional constraints can preserve contacts among the body, objects, and terrain~\cite{new25arxiv250926633}.

Hand--object interaction and whole-body motion can also be learned from separately annotated demonstrations. $\Sigma_0$~\cite{guan2026sigma0} learns hand interactions from wrist and fingertip trajectories in EgoDex and body motion from skeletal sequences in EgoSuite and Ego-Exo4D-HM. This allows pretraining without paired hand and skeleton labels or explicit retargeting of the human trajectories. Teleoperated demonstrations then teach the model to coordinate mobility and manipulation given the robot's proprioceptive state.

A robot may reproduce the gripper path yet fail to reproduce the demonstrator's viewpoint. During training, Pixel-UMI increases the probability of masking head-camera tokens as the head pose deviates from the demonstrated pose~\cite{sec4liu2026pixelumi}. A policy following a demonstration must recognize the same stage of a task from a different viewpoint. Any2Act translates demonstrations from different sources into the executing robot's camera layout and action space~\cite{ren2026any2act}. A 3D reconstruction allows the camera pose to vary during training. MoMaSplat~\cite{sec4kumar2026momasplat} renders the demonstration from a new base viewpoint and updates the object pose after contact. Without this update, the rendered cup could remain on the table as the gripper rises. EgoTrack renders the view from the head poses obtained by running the controller in simulation~\cite{wang2026egotrack}.

\paragraph{Signal and cross-modal filtering.}
A continuous video and a smooth joint trajectory can still describe different robot configurations. Qwen-RobotManip~\cite{new25arxiv260617846} projects the robot model into each image using the recorded joint states and rejects samples with little overlap between the projection and the segmented robot. Agreement is less informative when two signals share an error source. A jump in the estimated base pose propagates to the computed end-effector path, so the two remain consistent despite the error. Disagreement need not imply a recording error. Spinning wheels on an apparently stationary chassis may indicate slip.

Small movements can carry useful supervision. Thresholding changes between consecutive states helps locate prolonged pauses~\cite{gigabrain2026scaling}, but a still arm or a stopped base need not signal a pause in the task. In Fig.~\ref{fig:mm-processing-flow}, the arm initially stays still as the base approaches, and the base stops before the gripper closes. Gripper closure itself may warrant retaining a frame even when little changes visually~\cite{new25arxiv260617846}. The value of a pause also depends on the task. In multitask simulations, the TRI LBM team~\cite{trilbm2025careful} found that removing low-motion segments from pretraining led the policy to move sooner but made it more likely to perform a task other than the one requested when tasks began in similar scenes.

\paragraph{Hierarchical and multi-track annotation.}
Multi-track annotation preserves the temporal boundaries of mobility and manipulation while capturing their overlap. Splitting an entire demonstration when the base stops can divide a single reach in two. A grasp command may identify the cup and record when the program requested the grasp. Aligning the call with the measured base and arm motion reveals whether the reach began before the base stopped. Lu and Pan~\cite{new25arxiv260924059} identify periods of activity from base, torso, arm, and gripper signals, describe each phase using local video observations, and merge semantically continuous segments within each action stream. Within a task and subtask hierarchy~\cite{robocasa2026subtaskdocs,new25walloss}, separate mobility and manipulation tracks in Fig.~\ref{fig:mm-processing-flow} show how long the approach overlaps the reach and distinguish the two attempts on either side of repositioning.

Video often reveals when the gripper closes and whether the cup leaves the table. Attributing a failed reach to the base position requires further evidence. Fig.~\ref{fig:mm-processing-flow} assumes that the cup initially lies outside the robot's reach, but in a recorded episode the second attempt might instead succeed because the robot localized the cup more accurately. Labeling the target unreachable requires checking whether the original base pose admits a collision-free grasp given the object pose, joint limits, and scene geometry.

\paragraph{Validation and curation.}
An accurate reconstruction of human motion may still be infeasible for the target robot. HiFi-UMI~\cite{new25arxiv260725895} replays reconstructed trajectories in simulation with the target robot's whole-body controller to screen for kinematic and dynamic infeasibility. Successful tracking alone leaves the outcome of the grasp unresolved. For the cup task, validation must also establish whether the cup rises with the gripper and remains in its grasp.

A failed attempt can teach a policy about the consequences of an action even when the action is a poor target for imitation~\cite{amin2026pistar06,song2026rapid}. Pairing the state after the missed reach with the subsequent base adjustment and second reach yields a recovery demonstration. The initial attempt can also supply transitions for offline reinforcement learning~\cite{sec5jauhri2026wholemoma} if the record includes states, actions, rewards, next states, and termination flags. Even a successful demonstration may yield unreliable action labels when retargeted to another robot. EgoCraft uses retargeting error to decide which recordings can supervise action prediction. Recordings with larger errors may still support prediction of future images, while failed reconstructions are discarded~\cite{huang2026egocraft}. Datasets covering similar tasks can provide quite different supervision for whole-body coordination. A recording that begins just before a grasp may omit the base adjustment that brought the object within reach. Even if the full approach is recorded, separating it from the reach during processing can obscure how the two motions overlapped. Once that timing is preserved, the choice of observation and action representations determines which cues the policy can use to coordinate the reach with the approach (Sec.~\ref{sec:Representations}).

\section{Observation and Action Representations}
\label{sec:Representations}

As a mobile manipulator approaches a workbench, a hole that was out of reach may come within the arm's workspace just as the gripper obscures it. Once the peg tip is aligned with the hole, the arm may have to retract as the base advances to maintain alignment. The robot's own motion thus changes both what it can observe and what it must do to complete the task~\cite{sec4jauhri2024actpermoma,song2026mobilerua,ha2025umionlegs}. We begin with how policies represent the environment and the robot's state. We then examine how action parameterization divides responsibility for whole-body coordination between the policy and the controller, and how reference frames and encodings represent the resulting motion.

\subsection{Observation Representation}
\label{sec:mm-observation}
A single view often captures only part of the scene as the robot moves. By integrating current multimodal observations with information retained in memory, the robot can update its scene representation and track its position relative to the target~\cite{su2026dspv2,song2026mobilerua,new25arxiv260522283}.

\paragraph{Multimodal sensing.} Vision, proprioception, and force sensing provide complementary information about the position of the target and the onset of contact. A head-mounted camera provides a broad view of the workbench on approach, yet the gripper may obscure the hole during insertion. A wrist camera shows whether the peg tip is centered over the hole. As the base advances, the arm may retract to keep the tip centered. An external camera reveals both motions even when the wrist image barely changes. BeyondEgo uses both views to select actions and, during training, predicts future visual features from each. At deployment the policy still receives both camera streams but no longer runs the prediction head~\cite{yang2026beyondego}. RGB images capture color and texture, and depth measurements locate visible surfaces in 3D. DSPv2~\cite{su2026dspv2}, for example, aligns visual features from head, wrist, and torso cameras with 3D features extracted from a head-camera point cloud. In the ManiSkill-HAB experiments reported for SG-VLA, adding depth to multiview RGB observations improved the average success rate~\cite{tu2026sgvla}.

Proprioception helps distinguish changes in viewpoint from motion of the target. As the base turns, the hole can move across the image even though the workbench is stationary. If the gripper then blocks the view, the robot can use its measured motion to express the last measured 3D position of the stationary hole in the current gripper frame. Once the peg touches the rim, a wrist force sensor provides information that the image alone may no longer reveal. If the contact force rises as the base advances, the arm may need to yield while the base slows. An increase in force magnitude alone does not indicate which way to move the peg to align it with the hole.

\paragraph{Scene representations.} Locating the fixture, choosing a stance, and aligning the peg require different spatial information. A semantic map can locate the fixture, while a scene graph can also identify the workbench that supports it. ConceptGraphs~\cite{gu2024conceptgraphs} fuses observations of the same object into a 3D node and encodes relations between objects as edges. A change of stance leaves these relations intact but may bring the hole within reach. MobileRUA~\cite{song2026mobilerua} uses the current base and torso configuration to overlay a reachability mask for each arm on the head-camera image. If the target falls outside both masks, the robot can reposition its base or adjust its torso height. For fine alignment, the robot can estimate the hole axis from a local point cloud and express it in the same frame as the peg tip (Sec.~\ref{sec:mm-frames}). The distance from the tip to this axis gives the lateral insertion error.

\paragraph{Memory mechanisms.} A short sequence of observations can reveal whether a correction reduced this error. Over longer intervals, the robot may need to recall both what it saw and what it did. RoboCasa-Mem~\cite{sec5chen2026robocasamem} evaluates these two forms of memory separately. Environment memory helps the robot find the fixture again after turning away to pick up a peg. SOMA~\cite{new25arxiv260522283} integrates views from a movable head camera into a spatial memory and retrieves views relevant to the task instruction. The stored location may suffice for the approach, whereas precise alignment may require fresh observations. Through active perception, the robot can reposition its head or base to reduce occlusion and refine its estimate of the hole pose. Process memory records past actions and informs the next attempt~\cite{agibot2026geniemaster,zhang2026wbrsi}. After a failed insertion into one of two holes, both may look empty again. A record of the attempt identifies the untested hole. MOST~\cite{ch3ref19} compresses multiview observations into temporal tokens that guide action prediction. Object states and subtask progress supervise these tokens during training.

\subsection{Action Parameterization}
\label{sec:mm-parameterization}
\begin{figure}[!t]
\centering
\includegraphics[width=\linewidth]{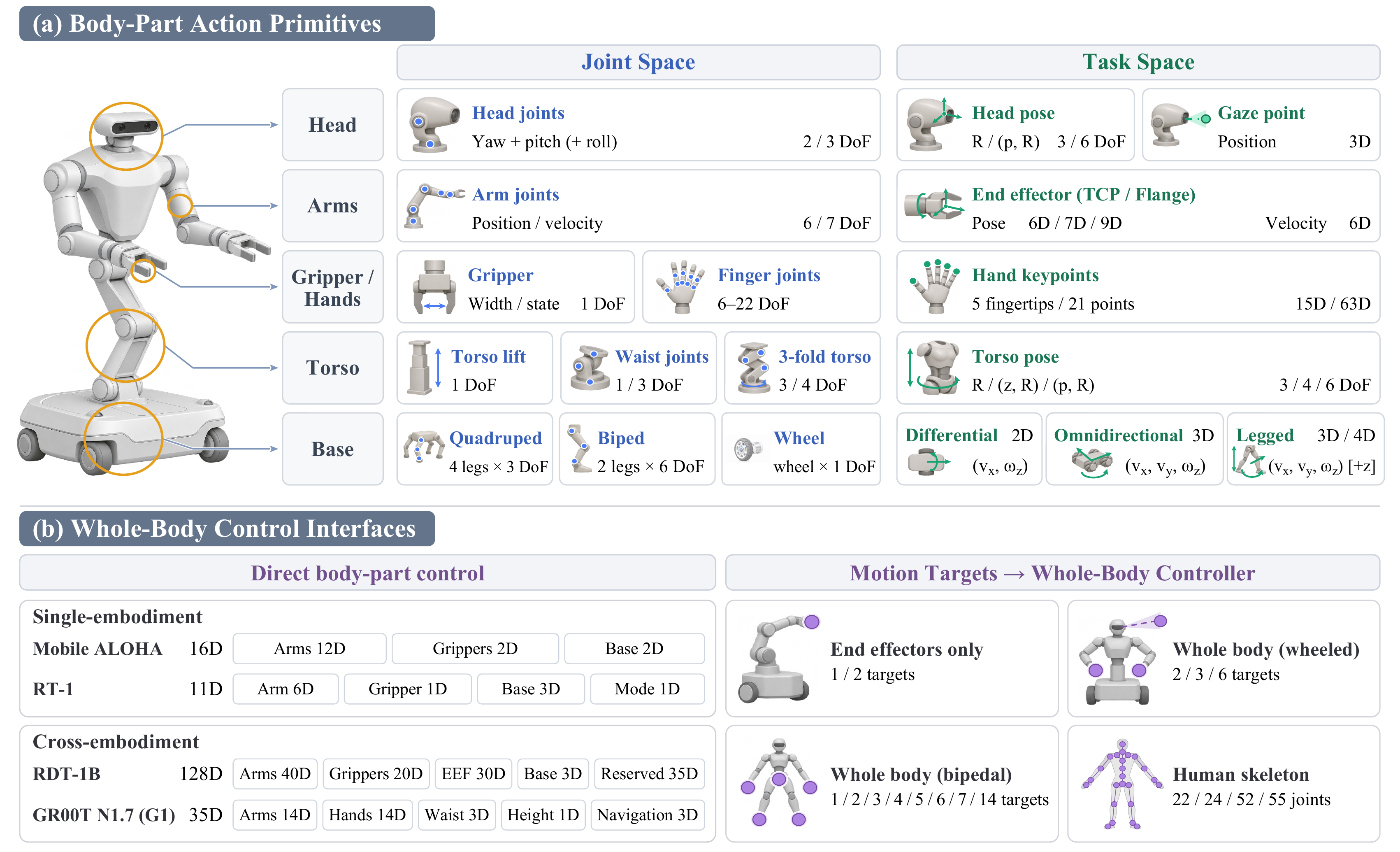}
\caption{\textbf{Action parameterization} for mobile manipulation. \textbf{(a)}~Joint-space (blue) and task-space (green) primitives by body part. DoF denotes physical degrees of freedom; D denotes the number of encoded scalars per step. \textbf{(b)}~Direct body-part control specifies subsystem commands, whereas motion-target interfaces leave coordination to a whole-body controller. Examples cover end-effector targets, selected whole-body targets, and human skeletons.}
\label{fig:mm-body-actions}
\end{figure}

Action parameterization determines what the policy commands for each body part and how it delegates coordination to a controller (Fig.~\ref{fig:mm-body-actions}). For each body part, a policy can specify joint motion or a task-space target. For the robot as a whole, it can issue commands to individual body parts or supply motion targets that a whole-body controller coordinates. In the PAC framework (Sec.~\ref{sec:system}), choosing an approach speed belongs to \textit{Acting}, even when a whole-body controller makes that choice. Correcting deviations from the chosen speed belongs to \textit{Controlling}. Tab.~\ref{tab:policy-action-space} in Appendix~\ref{app:policy-action-spaces} compares the fields and per-step dimensions of representative action interfaces.

\paragraph{Body-part actions.} Joint-space actions specify target joint positions or velocities. To raise the peg to the height of the hole, the policy can specify the lift height and the shoulder, elbow, and wrist angles. Neck pitch and yaw set the head orientation, and gripper aperture or finger joint angles specify the grasp~\cite{fu2025mobilealoha,sec42zhang2026bsp}. Because these commands depend on the robot's kinematics, differences in link lengths and joint arrangements can lead to different joint trajectories even when two robots trace the same hand path~\cite{feng2026demystifying,esser2025actionspace}.

Task-space actions instead specify the pose or velocity of a body part, such as the end effector or base. To align the peg with the hole, the policy can specify a target gripper pose and leave the choice of lift height and arm configuration to the controller~\cite{ha2025umionlegs,sundaresan2026homer}. During contact, the policy may also specify a desired force~\cite{new25arxiv260630988,liu2026opt2vla,ch3v2ref201,li2026flore}. Common representations of end-effector orientation include Euler angles, a unit quaternion, and a representation based on columns of the rotation matrix~\cite{zhou2019continuity}. HoMeR~\cite{sundaresan2026homer} uses quaternions, and HoMMI~\cite{xu2026hommi} uses the matrix-based representation. A gaze point suffices when the task only requires the head to face a target~\cite{xu2026hommi,sun2024optimizing}. Forward speed and yaw rate commonly describe base motion, with an independent lateral velocity for omnidirectional bases~\cite{fu2025mobilealoha,chen2026mopa}. Task-space trajectories also facilitate transfer across embodiments. Pixel~\cite{ch3ref04} uses hand trajectories as a common source of supervision for human and robot demonstrations. Both capture hand motion, but only robot demonstrations provide direct joint measurements.

\paragraph{Whole-body actions.} In direct body-part control, the policy issues separate commands for mobility and manipulation and specifies how they should be coordinated~\cite{liu2026nav2manip}. Low-level controllers track the resulting commands. Mobile ALOHA~\cite{fu2025mobilealoha} jointly predicts forward speed and yaw rate for the base and targets for both arms and grippers. RT-1~\cite{sec4brohan2022rt1} also retains separate base and arm commands but uses a mode variable to select which subsystem to control. MoPA~\cite{chen2026mopa} assigns torso and base commands to one prediction branch and arm and gripper commands to another, and lets the branches exchange information. A cross-embodiment policy must also select the commands that apply to each robot~\cite{nvidia2026gr00tn17}. RDT-1B~\cite{sec42liu2025rdt} reserves fields for multiple body parts in a unified action vector. Its \href{https://github.com/thu-ml/RoboticsDiffusionTransformer/blob/c15486674f6e6bc4599642c4f6f15e03ddd3d23c/scripts/agilex_model.py}{AgileX adapter} reads only the joint positions of both arms and the gripper apertures. For pick-and-place on the G1, GR00T N1.7 specifies arm, hand, and waist targets directly and guides lower-body motion through navigation commands and a body height target~\cite{nvidia2026gr00tn17g1}.

A policy can instead supply motion targets to a whole-body controller that coordinates the body parts~\cite{ha2025umionlegs,sundaresan2026homer,limx2026cosa05}. Given only end-effector targets, the controller can choose how the base and arms contribute to the requested motion. HoMeR~\cite{sundaresan2026homer} coordinates the base and arm through whole-body inverse kinematics, and UMI-on-Legs~\cite{ha2025umionlegs} trains a whole-body controller to track end-effector trajectories on a legged robot. Additional targets can constrain how other body parts move~\cite{tessler2024maskedmimic}. HoMMI~\cite{xu2026hommi} adds a gaze point, and Dyna-2.1~\cite{dyna2026dyna21} also specifies elbow, chest, and base motion. HOVER~\cite{he2024hover} uses a mask to indicate which body parts to track, so one controller can follow sparse targets or a full human skeleton. In ATLAS, a generalist agent identifies the interaction phases in a human video. The system plans the intervening navigation and aligns each interaction with the target object before a frozen whole-body tracker follows the resulting reference~\cite{ren2026atlas}. Direct commands and motion targets can coexist. CHAMP~\cite{sec42han2026champ} and MotionWAM~\cite{encsyncmotionwam} issue hand commands directly and convey body motion targets to a whole-body controller through latent actions. Sec.~\ref{sec:action-encoding} describes how CHAMP uses these codes for tracking.

Skills and programs provide a higher-level action interface through which an agent can coordinate mobility and manipulation. An agent may select a skill from a predefined library~\cite{ichter2023saycan} or generate a program that invokes motion primitives in response to sensory feedback~\cite{liang2023codeaspolicies,chu2026openrua}. The choice of primitives matters when mobility and manipulation must overlap. To pull a door open, for example, a robot may need to retreat while maintaining its grasp on the moving handle. A door-opening skill can coordinate both motions internally, whereas executing separate pulling and navigation skills in sequence may bring the arm to its reach limit before the base begins to move. MobileRUA~\cite{song2026mobilerua} provides both goal-level and motion-level primitives, allowing the agent to specify actions at different levels of detail. In AgentHOI~\cite{liu2026agenthoi}, a program uses measured robot and object poses to switch among turning, walking, and placing behaviors.

\subsection{Reference Frames}
\label{sec:mm-frames}
\begin{figure}[!t]
\centering
\includegraphics[width=\linewidth]{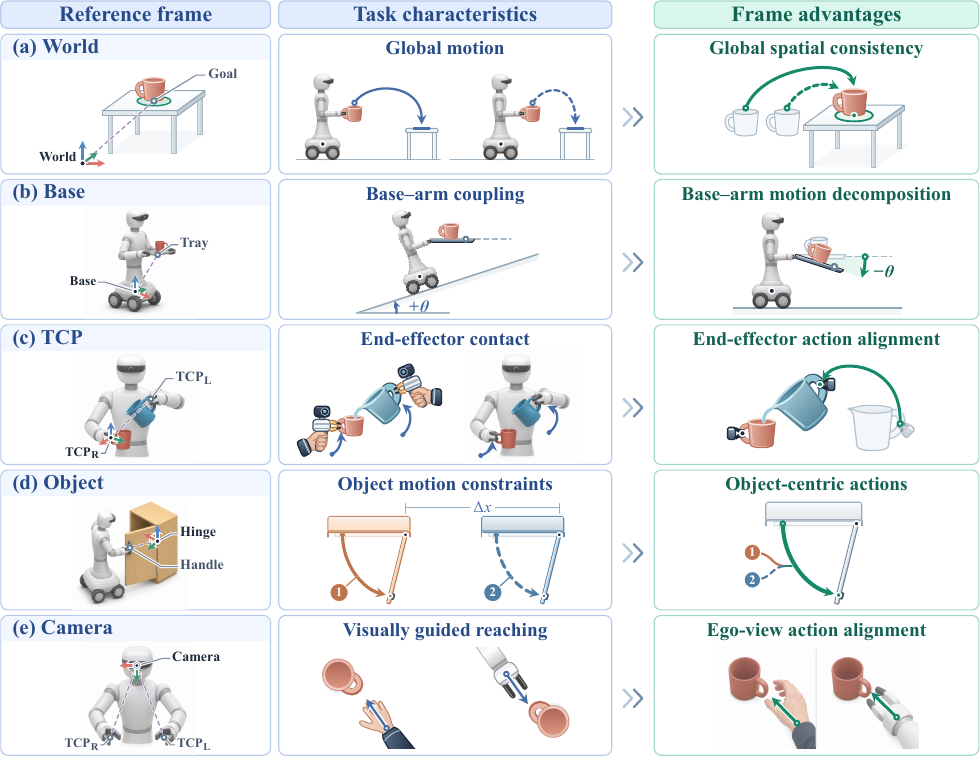}
\caption{\textbf{Reference frames for mobile manipulation.} Each row identifies a reference frame (left), illustrates a task characteristic (middle), and shows what the selected frame reveals (right). \textbf{(a)~World.} A fixed world frame relates different mug starting positions to a shared goal. \textbf{(b)~Base.} Aligning the base poses isolates the tray's rotation relative to the base. As the base pitches uphill by $\theta$, the arms compensate with a relative rotation of $-\theta$ to keep the tray level in the world frame. \textbf{(c)~TCP.} Using the moving tool center point (TCP) of the mug-holding gripper as the reference removes motion shared by both hands, retaining the pitcher's relative motion. \textbf{(d)~Object.} The two trials (1, solid; 2, dashed) differ by a cabinet translation $\Delta x$. Their circular handle paths coincide in the hinge frame. \textbf{(e)~Camera.} Human and robot reaches approach from opposite sides but point toward the handle in their respective initial camera images. Red, green, and blue denote the $x$-, $y$-, and $z$-axes, respectively. Purple dashed lines connect frame origins to the points being described; arrows indicate schematic motion.}
\label{fig:mm-reference-frames}
\end{figure}

A task-space target is meaningful only relative to a reference frame. The motion a trajectory describes depends both on the choice of frame and on whether that frame moves during execution. A suitable choice removes common motion that is incidental to the task while preserving the geometric relations needed for control (Fig.~\ref{fig:mm-reference-frames}).

\paragraph{World.} A world frame provides a fixed reference across robot stances. In Fig.~\ref{fig:mm-reference-frames}(a), the mug must reach the same location on the table from different starting positions. YOR~\cite{new25arxiv260211150} fixes the world frame to the initial odometry frame of each episode. This choice provides a stable reference within an episode, but reusing the same goal coordinates across different starting poses requires registration. A fixed spatial reference does not require the policy to predict absolute positions. UMR~\cite{sec4liu2026umr} expresses task-induced object motion in the world frame and executable end-effector trajectories in a local frame.

\paragraph{Base.} A frame that moves with the base isolates hand motion relative to the robot body. As the base pitches upward on a slope in Fig.~\ref{fig:mm-reference-frames}(b), the arm must rotate the tray in the opposite direction relative to the base to keep it level. MoMa-NMP~\cite{rf261129913} expresses both the current and desired end-effector poses in the current base frame.

Fixing the base frame at the start of a trajectory instead preserves the contribution of base motion. Let $T_{AB}$ map coordinates from frame $B$ to frame $A$. We call a sequence of actions predicted together an \emph{action chunk}. Let $t$ denote the start of a chunk, $s$ a target time within it, and $B$ and $E$ the base and tool center point (TCP) frames, respectively. Equations~(\ref{eq:mm-base})--(\ref{eq:mm-camera}) follow from the composition of rigid transformations~\cite{lynch2017modernrobotics}. The end-effector pose at $s$ in the initial base frame is
\begin{equation}
T_{B_t E_s}=\underbrace{T_{B_t B_s}}_{\text{base motion}}\cdot\underbrace{T_{B_s E_s}}_{\text{hand in }B_s}
\label{eq:mm-base}
\end{equation}
The first factor captures base motion and the second describes the hand in the moving base frame. If the arm and torso stay fixed relative to the base, $T_{B_s E_s}$ remains constant while $T_{B_t B_s}$ accounts for the displacement of the hand. A policy can predict $T_{B_t E_s}$ directly without knowing the future base pose.

To express human hand trajectories relative to a proxy for the robot base, one can construct a reference frame from body landmarks. Mobile UMI~\cite{sec4huang2026mobileumi} uses the chest and its ground projection as references for hand and base motion, respectively. An error in a shared reference frame can shift both hand targets~\cite{ch3ref04}. At the start of each chunk, Pixel~\cite{ch3ref04} defines a fixed pseudo-base frame using the ground projection of the head as its origin and the horizontal heading and gravity to orient its axes. In experiments with human demonstrations, this frame yielded higher mean task progress than head-centered or individual hand frames. With a head-centered reference, drift in the predicted head height displaced both hand targets.

\paragraph{TCP.} Expressing one hand's motion in the moving TCP frame of the other cancels motion common to both hands. In Fig.~\ref{fig:mm-reference-frames}(c), moving both hands forward together leaves the spout's approach and tilt relative to the cup unchanged. To describe how far each hand must move from its own starting pose, we can instead fix its TCP frame at the start of the chunk. For a given hand,
\begin{equation}
T_{E_t E_s}=\underbrace{T_{E_t B_t}}_{\text{base in }E_t}\cdot\underbrace{T_{B_t B_s}}_{\text{base motion}}\cdot\underbrace{T_{B_s E_s}}_{\text{hand in }B_s}\label{eq:mm-initial-tcp}
\end{equation}

Separate hand trajectories in their respective initial TCP frames omit the initial pose of one hand relative to the other. HoMMI~\cite{xu2026hommi} expresses both hand targets and scene points in a shared frame attached to the left gripper. UMI~\cite{sec4chi2024umi} keeps per-hand frames as in Eq.~(\ref{eq:mm-initial-tcp}) and instead supplies the relative gripper pose as an additional observation. Its ablations show that this observation is particularly useful for bimanual coordination when the wrist cameras have little overlap.

The preferred reference can change as the hands assume different roles. MoF~\cite{sec4wang2026mof} weights and combines predictions made in different frames. In its real-world experiments, the left hand held the receiving cup, and the weight assigned to the left-hand frame increased as pouring began. Using that frame alone throughout the task, however, led to frequent failures when the right hand first had to grasp the other cup.

\paragraph{Object.} Object frames allow manipulation trajectories to transfer across scene layouts~\cite{sec4mandlekar2023mimicgen}. In Fig.~\ref{fig:mm-reference-frames}(d), translating the cabinet leaves the handle path unchanged in a frame centered at the hinge with axes fixed to the cabinet. MimicGen~\cite{sec4mandlekar2023mimicgen} segments each demonstration by the object involved and transforms the end-effector targets according to the object's pose at the start of the segment. Nearby obstacles can still obstruct the transformed path, so it must be checked for collisions.

Whether the frame should move with the object depends on the relative motion of interest. A hinge frame fixed to the cabinet captures the arc of the handle as the door opens. A frame attached to the moving handle reveals whether the gripper slips along it. Fixing the reference at the object pose observed at the start of the chunk gives
\begin{equation}
T_{O_t E_s}=\underbrace{T_{O_t B_t}}_{\text{base in }O_t}\cdot\underbrace{T_{B_t B_s}}_{\text{base motion}}\cdot\underbrace{T_{B_s E_s}}_{\text{hand in }B_s}.
\label{eq:mm-object}
\end{equation}
To express the hand pose relative to the moving object at execution time, the robot must track or predict the object's motion. Transforming the target in Eq.~(\ref{eq:mm-object}) to the object frame at $s$ gives $T_{O_s E_s}=T_{O_s O_t}T_{O_t E_s}$. Object poses can also serve solely as training signals. Acting in Meters~\cite{rf260918243} uses object-relative end-effector trajectories for auxiliary supervision and predicts robot actions directly at deployment.

Aligning object positions should preserve the directional cues needed for grasping. GSL~\cite{zhao2025generalizable} selects an anchor on the object point cloud and translates the cloud and demonstration trajectory together to place the anchor at the origin, preserving the original axes. Oriented Affordance Frames~\cite{rfoaf} instead point one axis from the interaction point toward the tool at the start of a subtask. The origin can then follow the interaction point while the axes retain their initial orientation. This alignment reduces variation across approach directions but can obscure constraints that the handle orientation imposes on the grasp. MSG~\cite{sec4vonhartz2025msg} transforms trajectory distributions learned in end-effector and object frames into a common frame and combines them to account for both the initial hand pose and the required approach direction.

\paragraph{Camera.} A camera frame gives visual observations and hand actions a common reference. In Fig.~\ref{fig:mm-reference-frames}(e), a human hand and a robot gripper approach a mug from different directions, yet both move toward the handle in their respective initial views. Fixing the camera frame at exposure time $t$ keeps subsequent viewpoint changes out of the hand trajectory. The target pose is
\begin{equation}
T_{C_t E_s}=\underbrace{T_{C_t B_t}}_{\text{base in }C_t}\cdot\underbrace{T_{B_t B_s}}_{\text{base motion}}\cdot\underbrace{T_{B_s E_s}}_{\text{hand in }B_s},
\label{eq:mm-camera}
\end{equation}
where $T_{C_t B_t}$ maps the initial base frame to the camera frame at exposure.

Camera-frame alignment allows demonstrations to be shared across embodiments. ACE-Ego-0~\cite{rf260617200} expresses human hand and robot end-effector trajectories in a head-camera frame, and UCAG-P~\cite{new25arxiv260826058} represents different end effectors through the motion of geometric anchors in camera coordinates. Transforming a predicted pose from the camera frame to the robot base frame requires the camera pose relative to the base. With known extrinsics, OC-VLA~\cite{rfocvla} transforms base-frame actions into camera coordinates for training and maps predictions back for execution. When calibration is unavailable, CalibAll~\cite{rf251117001} estimates extrinsics from existing data. CamVLA~\cite{rf260705396} jointly predicts camera-frame actions and hand--eye extrinsics, then transforms the actions into base-frame commands. Since joint motion changes the pose of a head or wrist camera relative to the base, each image must be paired with the robot configuration at exposure.

A single trajectory can draw on several frames. The hybrid representation in SRT~\cite{rfsrt} expresses translation relative to the endoscope tip and rotation relative to the current tool frame. MoF~\cite{sec4wang2026mof} instead uses experts to denoise the same trajectory in different frames and transforms their predictions into a common frame for fusion. MoF's base expert retains the base axes but places a separate origin at each hand's current position. The trajectories share a common orientation but describe displacements from different origins.

\subsection{Action Encoding}
\label{sec:action-encoding}
\begin{figure}[!t]
\centering
\begingroup
\setlength{\unitlength}{\dimexpr\linewidth/940\relax}
\begin{picture}(940,610)
\put(0,0){\includegraphics[width=\linewidth]{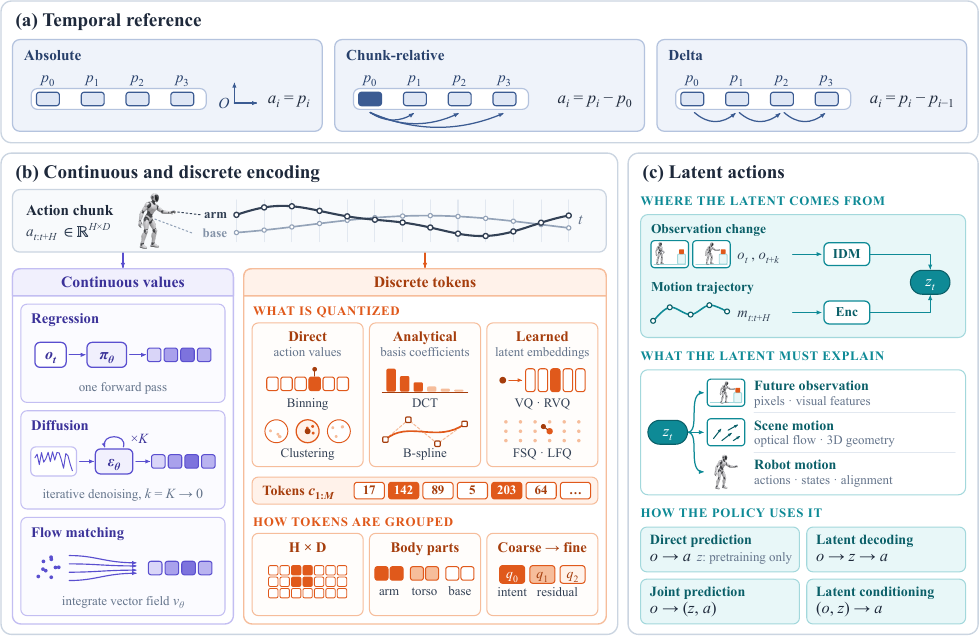}}
\definecolor{obsblue}{HTML}{27406B}
\put(357,537){\color{obsblue}\fontsize{5}{5}\selectfont obs}
\put(666,537){\color{obsblue}\fontsize{5}{5}\selectfont obs}
\put(47,537){\color{obsblue}\fontsize{5}{5}\selectfont obs}
\end{picture}
\endgroup
\caption{\textbf{Action encoding for mobile manipulation.}  \textbf{(a)} For targets $p_1,p_2,\ldots$, the chunk-relative and delta encodings use the last observed position $p_0=p_0^{\mathrm{obs}}$ as their initial reference. Absolute targets are expressed in the chosen frame. \textbf{(b)} Continuous values and discrete tokens are alternative encodings of an action chunk. Tokenization operates on raw controls, trajectory coefficients, or learned features, and tokens may be grouped across time and action dimensions, by body part, or by level of detail. \textbf{(c)} Latents learned from visual transitions or motion data support pretraining, action decoding, joint latent--action prediction, or latent-conditioned control.}
\label{fig:mm-action-encoding}
\end{figure}

An action encoding specifies how a trajectory is represented for prediction (Fig.~\ref{fig:mm-action-encoding}). A program may specify which part to grasp and leave the trajectory to a learned skill. To generate the reach, the skill might predict joint positions at each step or the control points of a spline that traces the joint trajectory~\cite{sec4zhao2023act,mmencbeast}. Either set of values can be quantized into discrete tokens~\cite{sec4brohan2022rt1,mmencbeast}. When the reach overlaps with the approach, the reconstructed arm motion must also keep pace with the moving base.

\paragraph{Temporal reference.} Each target in an action chunk can be specified directly or as an offset. Absolute targets specify the desired state at each step in the chosen frame. Chunk-relative encoding expresses every target relative to the last measured state in the observation window~\cite{gear2025gr00tn16,feng2026demystifying}. Delta encoding gives the change from that measured state to the first target, then the change between successive targets~\cite{sec4chi2024umi,rf250611916,feng2026demystifying}. Consider a peg tip that reaches the hole and pauses. In a fixed workbench frame, the absolute target gives the tip position, the chunk-relative target retains the displacement from the starting point to the hole, and the delta is zero during the pause. For full poses, rotational increments must be composed in sequence according to the frame convention~\cite{lynch2017modernrobotics}.

The choice of reference affects how errors propagate. With delta encoding, increments accumulate, so an early prediction error affects subsequent targets. With chunk-relative targets, an error in measuring the shared starting state affects the entire chunk. In mimic-one~\cite{rf250611916}, the first commanded pose may differ from the last observed pose. If the first command serves as the reference, the relative trajectory alone omits the offset from the last observation to that command. In UMI~\cite{sec4chi2024umi}, trajectories relative to a common starting pose outperformed both stepwise increments and absolute targets, although the authors noted that calibration errors may have affected the latter. Feng et al.~\cite{feng2026demystifying} also found an advantage for a common starting state in both joint and end-effector spaces. Their chunk-wise delta and step-wise delta correspond to the Chunk-relative and Delta representations, respectively.

\paragraph{Continuous and discrete encoding.} Continuous encodings represent action values or trajectory parameters as real numbers. In mobile manipulation, a single action sequence may combine base velocities, arm joint positions, and gripper apertures~\cite{fu2025mobilealoha}. These quantities have different units and ranges. A common numerical scale can help balance their contributions to a prediction loss, but equal errors on that scale can have very different effects at the gripper. For a small, uncompensated error in base heading, the gripper's position error grows with its horizontal distance from the base yaw axis. Continuous models can predict the values at successive steps directly~\cite{sec4zhao2023act} or generate a sequence by denoising~\cite{sec4chi2023diffusionpolicy} or flow matching~\cite{black2025pi0,yu2026walloss05,yu2026dmzero,dexmal2026dm05}. A smooth trajectory can also be represented more compactly by predicting the control points of a spline~\cite{mmencbeast}.

In a discrete representation, the choice of what to quantize determines which corrections remain distinguishable (Fig.~\ref{fig:mm-action-encoding}(b)). When action components are quantized individually~\cite{sec4brohan2022rt1,sec4zitkovich2023rt2,sec4kim2025openvla}, two steering commands assigned to the same bin become indistinguishable. If a small steering correction is lost, the resulting heading error may displace the peg enough to miss the hole, particularly when the arm is extended. Quantizing trajectory parameters instead, as in FAST for cosine coefficients~\cite{sec4pertsch2025fast} and BEAST for spline control points~\cite{mmencbeast}, spreads the effect of a rounding error over the steps influenced by that parameter.

Action tokens can be grouped across time and action dimensions, by body part, or by level of detail. FASTer divides an action chunk into time windows and groups channels within each window by physical quantity~\cite{encsyncfaster}. BiCAT keeps a sequence of tokens for each arm, exchanges information between arms before quantization, and decodes both trajectories together~\cite{mmencodingbicat}. A coarse trajectory can also be refined progressively by encoding the residual error with additional tokens~\cite{mmencodingroat,new25arxiv260614752}. For mobile manipulation, a useful test of this refinement is whether the reconstructed base and arm trajectories together keep the gripper aligned with the object.

\paragraph{Latent actions.} A model can also learn a motion code from the change between video frames, even when no robot commands were recorded (Fig.~\ref{fig:mm-action-encoding}(c)). The code may consist of discrete tokens~\cite{sec4ye2025lapa,agibot2025colosseo} or continuous vectors~\cite{mmencodingcomo}. WholeBodyVLA learns from separate videos of locomotion and manipulation and uses the learned representation to predict both types of motion jointly~\cite{jiang2026wholebodyvla}. For a camera moving with the robot, an object can shift in the image because the robot turned, because the gripper moved the object, or both. Optical flow describes the apparent motion~\cite{mmencodinglaof}, but attributing it to the grasp requires further information. RynnVLA-Latent estimates camera motion separately and compensates for it when extracting object motion from 3D flow~\cite{mmencodingrynn}. DECOWAM conditions its prediction of the next view on the current base velocity~\cite{ma2026decowam}. Other methods tie the learned representation to measurements or labels of the manipulation itself, such as 3D end-effector motion~\cite{mmencodinggala}, robot action codes~\cite{ae11clap}, or hand trajectories~\cite{mmencodingjala}.

Models can also encode body motion directly as latent actions~\cite{li2026bfmzero}. Drolet et al.~\cite{drolet2026stochastic} encode a segment of whole-body motion as discrete tokens and supervise reconstruction through both joint angles and the spatial poses of body parts. To share such representations across embodiments, models must bridge differences in human and robot kinematics, since the same movement can yield different joint trajectories. SONIC~\cite{ch3v15source2} uses separate encoders for human poses and robot motion and an alignment loss that brings their codes for corresponding movements closer together. CrossBFM~\cite{do2026crossbfm} instead retargets the same human motion capture sequence to multiple robots. Framewise correspondences across the resulting trajectories then supervise a shared encoder that maps corresponding robot states into a common latent space.

A latent representation learned during training need not form part of the control interface at deployment. LAPA replaces the latent prediction head with a robot action head during fine-tuning~\cite{sec4ye2025lapa}. DLAM predicts both latent actions and robot commands at inference but executes only the robot commands~\cite{ae11dlam}. In both cases the robot can act without decoding a latent action.

At execution time, a motion code can specify a command or serve as a reference for feedback control. A decoder may recover actions from the code alone~\cite{mmencodingclam} or together with visual context~\cite{new25arxiv250506111}. A controller can instead treat the code as a motion reference and update joint targets as the robot moves~\cite{cheng2026gigabrainwbc}. CHAMP~\cite{sec42han2026champ} passes body motion codes to SONIC~\cite{ch3v15source2} for tracking, and SuperSONIC~\cite{sec5luo2026supersonic} combines predicted motion tokens with proprioceptive feedback to generate whole-body joint targets. When the controller tracks a reference, it can coordinate movements that the policy leaves unspecified.

To keep a peg aligned while the base turns, the robot needs an estimate of the hole location even when the gripper blocks the view. A policy that commands the base and arm directly must anticipate the effect of the turn on the peg, and its action encoding must preserve the small adjustments needed to clear the rim. If the policy specifies the desired peg pose relative to the hole, a whole-body controller can use the same estimate to coordinate the arm with the turning base. Task success alone therefore provides limited evidence about the respective contributions of the policy and the controller to whole-body coordination (Sec.~\ref{sec:benchmark}).

\section{Benchmarks and Evaluation}
\label{sec:benchmark}

Consider two robots that open a door and pass through it. One may push the
door from a stationary stance and then walk through, while the other
keeps a hand on the door as it steps forward. Both strategies can succeed. To evaluate the coordination mechanisms
discussed in Sec.~3 and the data and representations that support
them in Secs.~4 and~5, we examine where mobile manipulators are
tested, how their performance is scored, and how existing
systems perform on representative mobile manipulation benchmarks.

\subsection{Benchmark Overview}
\label{sec:benchmark-overview}

We select benchmarks with at least one task that involves both mobility
and physical interaction with an object or the environment.
This scope includes sequential navigation and manipulation as well as
tasks that couple them during contact. A suite may also contain
stationary manipulation or locomotion tasks. Its size alone therefore
says little about how often coordinated motion is required.

\paragraph{Simulation benchmarks.}
In the ArmPointNav task of ManipulaTHOR~\cite{sec6ehsani2021manipulathor},
the robot navigates to an object, picks it up, carries it to a target
location, and releases it.
The ThreeDWorld (TDW) Transport Challenge~\cite{sec6gan2021tdw} extends this sequence to multiple objects
and rooms. Using a container can reduce the number of trips.
Habitat 2.0~\cite{sec6szot2021habitat2} introduced the Home Assistant Benchmark
(HAB), whose three household rearrangement tasks
ManiSkill-HAB~\cite{sec5shukla2025maniskillhab} reimplements with whole-body
control.

For long-horizon execution, BEHAVIOR-1K~\cite{sec4li2023behavior1k} spans
1,000 everyday activities in 50 scenes.
HomeRobot OVMM~\cite{yenamandra2023homerobot} tests a common sequence across
environments. The robot searches for an object, grasps it, locates a
suitable receptacle, and places the object.
The intermediate outcomes show how often the robot reaches each stage
and where the sequence breaks down.

For motion feasibility and contact,
M\textsuperscript{3}Bench~\cite{sec5zhang2025m3bench} checks whether planned
base and arm trajectories can achieve a manipulation goal within the robot's
physical limits. ManiSkill-HAB~\cite{sec5shukla2025maniskillhab} exposes
drops and excessive contact forces during household rearrangement.
RoboCasa365~\cite{sec5nasiriany2026robocasa365},
MobileManiBench~\cite{sec5wang2026mobilemanibench}, and
EBench~\cite{sec5gao2026ebench} vary tasks, objects, or scenes to test how
well policies generalize beyond their training conditions.

Embodiment also changes the constraints on a solution. In the second season
of RoboColiseum~\cite{sec5yin2026robocoliseum}, the whole-body track
includes conveyor pickup and door passage among eight task configurations.
For humanoids, SIMPLE~\cite{sec5wei2026simple} and
HumanoidDojo~\cite{sec5guo2026humanoiddojo} support tests of balance and
object interaction in the same rollout. For quadrupeds,
ODYSSEY~\cite{sec5wang2026odyssey} uses a mounted arm, whereas
QLM-Bench~\cite{sec5long2026qlmbench} assigns manipulation to a front leg
that also serves as a support.
In the latter case, reaching for an object changes which feet can
support the body.

\paragraph{Real-world evaluation.}
Real-world evaluation examines how mobile manipulation systems
perform under physical constraints, including sensor noise,
uncertain object contacts, and execution delays.
HomeRobot OVMM~\cite{yenamandra2023homerobot} implements object
search, grasping, navigation, and placement on a Stretch robot.
ManipArena~\cite{sec5sun2026maniparena} includes five mobile
manipulation tasks, such as collecting clothes and placing them
in a laundry basket, which combines navigation with deformable
object manipulation.
CurrentDojo~\cite{currentdojo2026} evaluates four mobile bimanual
tasks on a wheeled platform equipped with YAM arms.
HumanoidDojo-Real~\cite{sec5guo2026humanoiddojo}
evaluates four tasks on a physical Unitree G1, including drawer
retrieval and foot-operated waste disposal, extending evaluation
to whole-body coordination.

Real-world benchmarks also differ in their evaluation protocols
and the units used to measure success.
For example, CurrentDojo~\cite{currentdojo2026} evaluates its
mobile bimanual tasks at the goal level, accounting for retries
within each goal. The authors of REAL-Bench~\cite{realbench}
separately evaluate 600 low-level manipulation skill executions
and 60 end-to-end episodes on a physical ARX LIFT2 dual-arm
mobile robot.
HumanoidDojo-Real~\cite{sec5guo2026humanoiddojo} involves manual
resets and safety supervision, and its physical tasks have no
one-to-one counterparts in simulation.
These differences complicate direct comparisons across benchmarks.
Meaningful comparisons therefore require explicit reporting of
robot embodiments, action interfaces, initial conditions, success
criteria, retry and reset procedures, and human intervention.

\subsection{Evaluation Metrics}
\label{sec:evaluation-metrics}

Two robots may successfully place a mug on the same shelf,
yet one may take a longer route or knock over a nearby glass.
A success criterion based solely on the final position of
the mug would assign both trials the same score.
To examine how existing benchmarks capture such differences,
we organize the evaluation metrics of the 42 benchmarks in
Tab.~\ref{tab:benchmark-evaluation-coverage} into 11 categories
across five dimensions: completion, efficiency, safety,
accuracy, and adaptability.
A benchmark is counted in a category if it defines or reports
at least one corresponding metric.
These dimensions can overlap. For example, reporting success
rates separately for familiar and unseen objects provides
information about both task completion and generalization.

\begin{table}[!t]
\centering
\caption[Coverage of evaluation metrics across representative
mobile manipulation benchmarks]{%
\textbf{Coverage of evaluation metrics across representative
mobile manipulation benchmarks.}
Benchmarks are grouped by robot platform.
For each benchmark, we summarize its evaluation setting,
task and scene counts, and coverage of 11 metric categories
across five dimensions.
The bottom row counts benchmarks covering each metric category.}
\label{tab:benchmark-evaluation-coverage}
\begingroup
\footnotesize
\setlength{\tabcolsep}{2.1pt}
\renewcommand{\arraystretch}{1.49}
\newcommand{\benchNR}{\textendash}
\newcommand{\benchCat}[1]{\mbox{#1$^{f}$}}
\definecolor{CovYes}{HTML}{79ADA5}
\definecolor{CovNo}{HTML}{F0F2F3}
\newcommand{\covblock}[1]{\textcolor{#1}{\rule[-0.15ex]{2.0em}{1.15ex}}}
\newcommand{\covfull}{\covblock{CovYes}}
\newcommand{\covnone}{\covblock{CovNo}}
\newcommand{\benchGroup}[1]{{\sffamily\bfseries
\fontsize{11}{12}\selectfont #1}}

\newcommand{\benchSub}[1]{{\sffamily\bfseries
\fontsize{10}{11}\selectfont #1}}

\newcommand{\benchMeta}[1]{\multirow{2}{*}[-0.7ex]{%
{\sffamily\bfseries\fontsize{11}{11}\selectfont
\shortstack[c]{#1}}}}

\begin{adjustbox}{max totalsize={\linewidth}{0.925\textheight},center}
\begin{minipage}{\linewidth}
\centering
\fontsize{10}{11.4}\selectfont
\begin{adjustbox}{max width=\linewidth,center}
\begin{tabular}{@{}c@{\hspace{0.65em}}lcccc@{\hspace{0.7em}}cc@{\hspace{0.75em}}ccc@{\hspace{0.75em}}cc@{\hspace{0.75em}}cc@{\hspace{0.75em}}cc@{}}
\toprule
\benchMeta{Type} & \benchMeta{Benchmark} & \benchMeta{Year} &
\benchMeta{Setting} & \benchMeta{Tasks} & \benchMeta{Scenes} &
\multicolumn{2}{c}{\benchGroup{Completion}} &
\multicolumn{3}{c}{\benchGroup{Efficiency}} &
\multicolumn{2}{c}{\benchGroup{Safety}} &
\multicolumn{2}{c}{\benchGroup{Accuracy}} &
\multicolumn{2}{c@{}}{\benchGroup{Adaptability}} \\
\cmidrule(r){7-8}\cmidrule(r){9-11}\cmidrule(r){12-13}\cmidrule(r){14-15}\cmidrule{16-17}
& & & & & &
\benchSub{Success} & \benchSub{Progress} &
\benchSub{Time} & \benchSub{Distance} & \benchSub{Cost} &
\benchSub{Collision} & \benchSub{Stability} &
\benchSub{Spatial} & \benchSub{Decision} &
\benchSub{Generalization} & \benchSub{Robustness} \\
\midrule

\multirow{21}{*}{\rotatebox[origin=c]{90}{\benchGroup{Wheeled}}}
& TDW Transport~\cite{sec6gan2021tdw}
& 2021 & S & 1 & 15
& \covnone & \covfull  & \covnone & \covnone & \covnone  & \covnone & \covnone  & \covnone & \covnone  & \covfull & \covnone \\

& ManipulaTHOR~\cite{sec6ehsani2021manipulathor}
& 2021 & S & 1 & 30
& \covfull & \covnone  & \covfull & \covnone & \covnone  & \covfull & \covnone  & \covnone & \covnone  & \covfull & \covnone \\

& Habitat 2.0~\cite{sec6szot2021habitat2}
& 2021 & S & 3 & 105
& \covfull & \covfull  & \covfull & \covnone & \covnone  & \covfull & \covnone  & \covnone & \covfull  & \covfull & \covfull \\

& BEHAVIOR-1K~\cite{sec4li2023behavior1k}
& 2023 & S+R & 1,000 & 50
& \covfull & \covfull  & \covfull & \covfull & \covnone  & \covnone & \covnone  & \covnone & \covnone  & \covfull & \covnone \\

& OVMM~\cite{yenamandra2023homerobot}
& 2023 & S+R & 1 & 61
& \covfull & \covfull  & \covfull & \covnone & \covnone  & \covnone & \covnone  & \covnone & \covnone  & \covfull & \covnone \\

& M\textsuperscript{3}Bench~\cite{sec5zhang2025m3bench}
& 2024 & S & \benchCat{2} & 119
& \covfull & \covnone  & \covnone & \covnone & \covfull  & \covfull & \covnone  & \covfull & \covnone  & \covfull & \covnone \\

& ManiSkill-HAB~\cite{sec5shukla2025maniskillhab}
& 2024 & S & 3 & 84
& \covfull & \covfull  & \covnone & \covnone & \covnone  & \covfull & \covnone  & \covnone & \covnone  & \covfull & \covfull \\

& MoMa-Kitchen~\cite{sec6zhang2025momakitchen}
& 2025 & S & 1 & 569
& \covfull & \covnone  & \covnone & \covnone & \covnone
& \covnone & \covnone  & \covnone & \covnone
& \covfull & \covnone \\

& Kitchen-R~\cite{sec6kachaev2025kitchenr}
& 2025 & S & \benchNR & 1
& \covfull & \covnone  & \covfull & \covnone & \covnone  & \covnone & \covnone  & \covfull & \covfull  & \covnone & \covnone \\

& Genie Sim Benchmark~\cite{sec6yin2026geniesim}
& 2026 & S+R & \benchNR & \benchNR
& \covfull & \covnone  & \covnone & \covnone & \covnone  & \covnone & \covnone  & \covnone & \covnone  & \covfull & \covfull \\

& MobileManiBench~\cite{sec5wang2026mobilemanibench}
& 2026 & S & 100+ & 100
& \covfull & \covnone  & \covnone & \covnone & \covnone  & \covnone & \covnone  & \covnone & \covnone  & \covfull & \covnone \\

& RoboCasa365~\cite{sec5nasiriany2026robocasa365}
& 2026 & S+R & 365 & 2,511
& \covfull & \covnone  & \covnone & \covnone & \covnone  & \covnone & \covnone  & \covnone & \covnone  & \covfull & \covfull \\

& ManipArena~\cite{sec5sun2026maniparena}
& 2026 & R & 20 & \benchNR
& \covfull & \covfull  & \covnone & \covnone & \covnone  & \covnone & \covnone  & \covnone & \covnone  & \covnone & \covnone \\

& EBench~\cite{sec5gao2026ebench}
& 2026 & S & 26 & 26
& \covfull & \covfull  & \covnone & \covnone & \covnone  & \covnone & \covnone  & \covnone & \covnone  & \covfull & \covnone \\

& REAL-Bench~\cite{realbench}
& 2026 & S+R & \benchCat{4} & \benchNR
& \covfull & \covfull
& \covfull & \covfull & \covfull
& \covnone & \covnone
& \covnone & \covnone
& \covfull & \covnone \\

& RMMBench~\cite{sec5li2026rmmbench}
& 2026 & S & 90 & \benchNR
& \covfull & \covfull  & \covfull & \covnone & \covnone  & \covnone & \covnone  & \covfull & \covfull  & \covnone & \covfull \\

& RobotAgentBench~\cite{sec6mao2026robotagentbench}
& 2026 & S+R & 116 & 50
& \covfull & \covfull  & \covfull & \covnone & \covnone  & \covnone & \covnone  & \covnone & \covfull  & \covnone & \covfull \\

& RoboCasa-Mem~\cite{sec5chen2026robocasamem}
& 2026 & S+R & 9 & \benchNR
& \covfull & \covfull  & \covnone & \covnone & \covnone  & \covnone & \covnone  & \covnone & \covfull  & \covnone & \covnone \\

& RoboColiseum~\cite{sec5yin2026robocoliseum}
& 2026 & S+R & \benchNR & \benchNR
& \covfull & \covfull  & \covfull & \covnone & \covnone  & \covnone & \covnone  & \covnone & \covnone  & \covnone & \covfull \\

& MIKASA-Robo-MMM~\cite{sec5volovikov2026mikasarobommm}
& 2026 & S & 6 & 1
& \covfull & \covnone  & \covnone & \covnone & \covnone  & \covnone & \covnone  & \covnone & \covnone  & \covnone & \covnone \\

& PAMM~\cite{sec5song2026pamm}
& 2026 & S+R & \benchNR & 29
& \covfull & \covfull  & \covfull & \covfull & \covfull  & \covfull & \covnone  & \covfull & \covnone  & \covnone & \covnone \\
\midrule

\multirow{13}{*}{\rotatebox[origin=c]{90}{\benchGroup{Bipedal}}}
& HumanoidBench~\cite{sec5sferrazza2024humanoidbench}
& 2024 & S & 27 & \benchNR
& \covfull & \covfull  & \covnone & \covnone & \covnone  & \covnone & \covnone  & \covnone & \covnone  & \covnone & \covnone \\

& SIMPLE~\cite{sec5wei2026simple}
& 2026 & S+R & 16 & 50
& \covfull & \covnone  & \covnone & \covnone & \covnone  & \covnone & \covnone  & \covnone & \covnone  & \covfull & \covnone \\

& HumanoidArena~\cite{sec5wang2026humanoidarena}
& 2026 & S & 7 & \benchNR
& \covfull & \covnone  & \covnone & \covnone & \covnone  & \covnone & \covfull  & \covnone & \covnone  & \covfull & \covnone \\

& HumanoidToolBench~\cite{sec6jang2026humanoidtoolbench}
& 2026 & S+R & 18 & \benchNR
& \covfull & \covnone  & \covnone & \covnone & \covnone  & \covnone & \covnone  & \covnone & \covfull  & \covfull & \covnone \\

& BiGym 2.0~\cite{sec5zhang2026bigym2}
& 2026 & S & 20 & \benchCat{4}
& \covfull & \covnone  & \covnone & \covnone & \covnone  & \covnone & \covfull  & \covnone & \covnone  & \covnone & \covnone \\

& HuMeGo~\cite{sec5chen2026humego}
& 2026 & S+R & 12 & \benchNR
& \covfull & \covnone  & \covnone & \covnone & \covnone  & \covnone & \covnone  & \covnone & \covfull  & \covnone & \covfull \\

& LocoManiLab~\cite{sec5wang2026locomanilab}
& 2026 & S+R & 234 & 13
& \covfull & \covnone  & \covfull & \covnone & \covnone  & \covnone & \covfull  & \covfull & \covnone  & \covfull & \covfull \\

& Zero-HLM-Bench~\cite{sec5yang2026zerohlm}
& 2026 & S+R & 3 & 3
& \covfull & \covnone  & \covnone & \covnone & \covnone  & \covnone & \covnone  & \covnone & \covnone  & \covfull & \covnone \\

& HELM~\cite{yang2026beyondego}
& 2026 & S & 5 & 200
& \covfull & \covfull
& \covnone & \covnone & \covnone
& \covnone & \covnone
& \covfull & \covfull
& \covfull & \covnone \\

& HUMANO~\cite{sec5fu2026humano}
& 2026 & S+R & 100 & 90
& \covfull & \covnone  & \covnone & \covnone & \covnone  & \covnone & \covnone  & \covnone & \covnone  & \covfull & \covfull \\

& LocoMan~\cite{sec5zhu2026locoman}
& 2026 & S+R & 121 & 384
& \covfull & \covfull  & \covnone & \covnone & \covnone  & \covnone & \covnone  & \covfull & \covnone  & \covfull & \covnone \\

& HumanoidDojo~\cite{sec5guo2026humanoiddojo}
& 2026 & S+R & 48 & 6
& \covfull & \covfull  & \covfull & \covnone & \covnone  & \covnone & \covnone  & \covnone & \covnone  & \covnone & \covnone \\

& Humanoid World~\cite{sec5zuo2026humanoidworld}
& 2026 & S+R & 100 & 50
& \covfull & \covfull  & \covnone & \covnone & \covnone  & \covnone & \covnone  & \covnone & \covnone  & \covfull & \covnone \\
\midrule

\multirow{4}{*}{\rotatebox[origin=c]{90}{\adjustbox{max width=5.0em}{\benchGroup{Quadrupedal}}}}
& Habitat 3.0~\cite{sec6puig2024habitat3}
& 2023 & S & 2 & 59
& \covfull & \covnone  & \covfull & \covnone & \covnone  & \covfull & \covnone  & \covnone & \covnone  & \covfull & \covnone \\

& PARTNR~\cite{sec6chang2025partnr}
& 2024 & S & \benchCat{4} & 60
& \covfull & \covfull  & \covfull & \covnone & \covfull  & \covnone & \covnone  & \covnone & \covnone  & \covfull & \covnone \\

& ODYSSEY~\cite{sec5wang2026odyssey}
& 2025 & S+R & 12 & 10
& \covfull & \covfull  & \covnone & \covnone & \covnone  & \covnone & \covnone  & \covfull & \covnone  & \covfull & \covnone \\

& QLM-Bench~\cite{sec5long2026qlmbench}
& 2026 & S+R & 10 & \benchNR
& \covfull & \covnone  & \covfull & \covnone & \covfull  & \covnone & \covnone  & \covnone & \covnone  & \covfull & \covnone \\
\midrule

\multirow{4}{*}{\rotatebox[origin=c]{90}{\benchGroup{Mixed}}}
& GRBench~\cite{sec6wang2024grutopia}
& 2024 & S & \benchCat{3} & 100
& \covfull & \covfull  & \covnone & \covfull & \covnone  & \covnone & \covfull  & \covnone & \covnone  & \covnone & \covnone \\

& LAMBDA~\cite{sec5jaafar2024lambda}
& 2024 & S+R & \benchCat{1} & 8
& \covnone & \covfull  & \covnone & \covnone & \covnone  & \covnone & \covnone  & \covnone & \covnone  & \covfull & \covnone \\

& MoDeSuite~\cite{sec5zhang2026modesuite}
& 2025 & S+R & 8 & \benchNR
& \covfull & \covnone  & \covfull & \covnone & \covnone  & \covnone & \covnone  & \covnone & \covnone  & \covfull & \covnone \\

& CurrentDojo~\cite{currentdojo2026}
& 2026 & R & 18 & \benchNR
& \covfull & \covfull
& \covnone & \covnone & \covfull
& \covfull & \covnone
& \covnone & \covnone
& \covnone & \covnone \\

\midrule
\multicolumn{6}{@{}l}{\benchGroup{Benchmarks with a metric (out of 42)}} &
\textbf{40} & \textbf{23} & \textbf{16} & \textbf{4} & \textbf{6} & \textbf{7} & \textbf{4} & \textbf{8} & \textbf{8} & \textbf{28} & \textbf{10} \\
\bottomrule
\end{tabular}
\end{adjustbox}
\par\smallskip
\raggedright
\fontsize{7}{9}\selectfont
\setlength{\parindent}{0pt}
\setlength{\parskip}{1.2pt}
\newcommand{\benchLabel}[1]{\textsf{\textbf{#1}}}
\newcommand{\benchNote}[2]{%
  \hangindent=3.5em\hangafter=1
  \makebox[3.5em][l]{\benchLabel{#1}}#2\par}
\noindent\mbox{\covfull~Metric defined or reported}\hfill
\mbox{\covnone~No matching metric identified}\hfill
\mbox{$^{f}$~Task or scene families}\hfill
\mbox{\benchNR~Count not reported}\par
\smallskip

\benchNote{Setting}{S = simulation, R = physical trials, S+R = both.}
\benchNote{Time}{Time covers duration, step counts, relative temporal efficiency, idle-time ratios, and budget penalties.}

\end{minipage}
\end{adjustbox}
\endgroup
\end{table}

\paragraph{Completion.}
Task success is the most widely covered metric category,
appearing in 40 of the 42 benchmarks.
A trial succeeds when the robot satisfies all required
conditions, and the success rate (SR) is the fraction of
trials that do so.
For multistage tasks, however, a binary outcome provides
little information about how far the robot progressed
before failing. Twenty-three benchmarks quantify partial progress
through intermediate stages or individual goal conditions.
OVMM~\cite{yenamandra2023homerobot} assigns equal weight
to four stages in its partial success metric.
A robot that finds the object, picks it up, and locates
the target receptacle but fails at placement receives
a progress score of \(3/4\), although the trial counts
as a failure when computing the overall SR.
BEHAVIOR-1K~\cite{sec4li2023behavior1k} instead computes
its \(Q\)-score from the fraction of goal conditions
satisfied.

\paragraph{Efficiency.}
Among the 42 benchmarks, 16 measure temporal efficiency,
whereas only four measure travel distance and six
measure computational cost.
Time-related metrics include execution duration, control
steps, relative efficiency against an expert or baseline,
idle-time ratios, and penalties for exceeding time or
step budgets.
Distance metrics measure the path traveled by the mobile
base or the end effector.
BEHAVIOR-1K~\cite{sec4li2023behavior1k}, for example,
reports both simulated time and the distance traveled
by the base when collecting trash.
Computational cost matters when a system repeatedly
invokes a language model during
planning or execution.
PAMM~\cite{sec5song2026pamm} reports the number of language model calls and tokens per episode.

\paragraph{Safety.}
A robot may complete a task despite unintended contact
with its surroundings or a temporary loss of balance.
Collision metrics capture unintended contacts, including
those between different parts of the robot.
M\textsuperscript{3}Bench~\cite{sec5zhang2025m3bench}
reports separate rates for environmental collisions
and self-collisions.
ManipulaTHOR~\cite{sec6ehsani2021manipulathor}
incorporates safety into its success rate without
disturbance (SRwD). A trial contributes to SRwD only
when the robot completes the task without colliding
with or displacing other objects.
Stability metrics capture losses of balance or support
during locomotion and manipulation.
HumanoidArena~\cite{sec5wang2026humanoidarena}, for
example, reports the average fall rate (AFR) across tasks.

\paragraph{Accuracy.}
A failed grasp may result from selecting the wrong object
or moving the end effector to an incorrect position.
These two sources of error are captured by decision
accuracy and spatial accuracy, respectively, each covered
by eight of the 42 benchmarks.
Spatial accuracy quantifies deviations from a target
position, pose, or trajectory.
M\textsuperscript{3}Bench~\cite{sec5zhang2025m3bench}
records the minimum distance between the end effector
and the target along the trajectory, distinguishing
failed attempts by how closely the robot approached
the goal.
Decision accuracy measures how often the robot selects
the correct object or action.
In its waste selection task,
RobotAgentBench~\cite{sec6mao2026robotagentbench}
credits the robot for touching an item in the requested
category, even if the subsequent grasp fails.

\paragraph{Adaptability.}
Generalization is evaluated in 28 of the 42 benchmarks,
compared with ten that assess robustness.
Generalization measures performance on unseen objects,
scenes, or tasks, as well as across domains such as
simulation and the real world.
M\textsuperscript{3}Bench~\cite{sec5zhang2025m3bench}
reports success rates separately for cases in which
only the object is new, only the scene is new, or
both are new.
Robustness concerns the ability to withstand perturbations
and recover from failures.
GenieSim-Robust~\cite{sec6yin2026geniesim} measures
changes in task scores relative to an unperturbed
baseline under conditions such as camera displacement.
RobotAgentBench~\cite{sec6mao2026robotagentbench}
groups repeated physical failures into a single segment.
Its recovery rate measures the fraction of these segments
followed by successful completion of the same task.

\paragraph{Gaps in evaluation coverage.}
The distribution of metrics in
Tab.~\ref{tab:benchmark-evaluation-coverage} reveals a
substantial imbalance between evaluating task outcomes
and assessing the quality of physical execution.
While 40 of the 42 benchmarks (95.2\%) cover task success,
only seven (16.7\%) cover collisions and four (9.5\%)
cover stability. Of the 40 benchmarks that measure task
success, 29 cover neither safety category.
Consequently, a robot that maintains balance and stable
contact throughout a task may receive the same success
score as one that completes it after repeated collisions
or near falls.
Aggregate success rates also reveal little about how
much disturbance a robot can tolerate or how effectively
it recovers when coordinated motion breaks down.
Evaluating base stability and manipulation accuracy
throughout execution, together with recovery rates under
perturbations of increasing magnitude, would provide
a more direct assessment of whole-body coordination.

\subsection{Benchmark Performance Analysis}
\label{sec:comparative-results}

A wide range of benchmarks have been developed to evaluate mobile
manipulation across diverse tasks, robot embodiments, and
environments~\cite{sec4li2023behavior1k,yenamandra2023homerobot,
sec5nasiriany2026robocasa365,sec5guo2026humanoiddojo,
sec6puig2024habitat3}.
Given the number and diversity of existing benchmarks, an exhaustive
analysis of the reported performance of individual methods across
all benchmarks is impractical. To identify common challenges and
assess the capabilities of existing methods, we organize our analysis
around seven representative aspects of mobile manipulation derived
from recurring task requirements across the 42 benchmarks in
Tab.~\ref{tab:benchmark-evaluation-coverage}.

Multistage tasks that span several work areas require the robot to
sequence subgoals, seek out information, and use earlier observations
after its viewpoint changes. These requirements correspond to
long-horizon planning, active perception, and memory, respectively.
During physical interaction, controlling fingertip contacts and
object pose requires fine manipulation. Whole-body coordination
involves positioning the mobile base for manipulation and adjusting
body and limb movements to maintain contact and balance.
Human--robot interaction requires the robot to adjust the division
of labor in response to a partner's actions.
Generalization requires the robot to achieve familiar task goals under new conditions.
Several of these demands may arise within a single trial.

\begin{figure}[!tp]
\centering
\includegraphics[width=\linewidth]{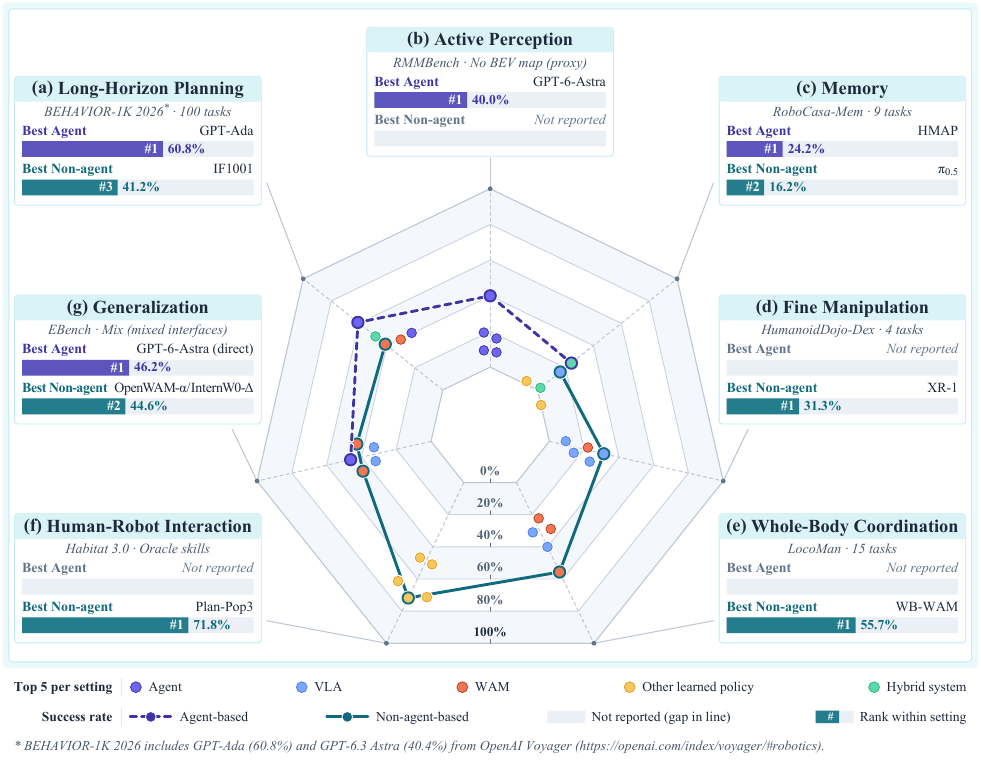}
\caption[Task success rates across seven capabilities in simulated mobile manipulation]{%
\textbf{Task success rates across seven capabilities in simulated mobile manipulation.}
Filled circles show the task success rates of the five leading entries in each setting.
Circle fill colors indicate method families. To reduce overlap, some circles
are shifted along contours of equal success rate. Dashed and solid lines connect
the best agent-based and non-agent-based results, respectively.
The surrounding bars show the highest success rate for each group.
Numbers inside the bars indicate each method's rank among all entries
compared within that setting. Where no result is reported for a group,
its line is interrupted and its bar is left empty.
Detailed results, evaluation settings, and data sources are provided in
Tab.~\ref{tab:benchmark-results}.}
\label{fig:benchmark-topn}
\end{figure}

We select one simulation setting for each aspect. We favor settings
in which the tasks place clear demands on the capability of interest,
published results cover multiple methods on the same tasks, and
performance differences can be examined through task-level results
or controlled comparisons.
Because task success is the most widely reported metric
(40/42 in Tab.~\ref{tab:benchmark-evaluation-coverage}), we
use task success rate (SR) under each benchmark's evaluation
protocol as our primary metric and draw on stage-level scores
and failure cases to interpret the results.
Fig.~\ref{fig:benchmark-topn} summarizes the five highest-ranked
systems in each setting. Rankings apply only within a setting.
The appendix (Tab.~\ref{tab:benchmark-results}) details the
task sets, control interfaces, and data sources.

\paragraph{Long-horizon planning.}
Planning over long horizons requires a robot to sequence
interdependent subgoals, monitor task progress, and revise
its plan when execution deviates from expectations.
The order of subtasks can also change the physical difficulty
of subsequent actions. In \emph{Packing Meal for Delivery},
for example, HiPhys-RSI~\cite{hiphysrsi2026} first places
three empty paper bags upright inside a box and then inserts
the burgers. The box supports the bags, freeing the robot
from having to hold each one during insertion.
While HomeRobot OVMM~\cite{yenamandra2023homerobot} follows
a largely predetermined sequence of search, grasping,
navigation, and placement, the household activities in
BEHAVIOR-1K~\cite{sec4li2023behavior1k} offer greater
flexibility in how robots sequence interdependent subgoals.
This flexibility makes BEHAVIOR-1K~2026 particularly
suitable for evaluating long-horizon planning.
Its evaluation protocol further distinguishes the fraction
of goal conditions satisfied (\(Q\)-score) from the fraction
of trials in which all goal conditions are met (full-task SR),
allowing us to examine how partial progress translates into
complete task execution.

Among the five systems compared in
Fig.~\ref{fig:benchmark-topn}(a), GPT-Ada~\cite{openai2026gptada}
achieved the highest reported full-task SR of 60.8\%,
19.6 percentage points above IF1001~\cite{behavior2026finalresults},
the best-performing non-agent-based system.
In a separate real-robot experiment, GPT-Ada detected that
a vase was tilted as the robot lifted it from a 3D printer
and guided the robot to straighten it before placement.
This example illustrates how dynamically adjusting actions
in response to execution feedback during multistage tasks
can support long-horizon planning.
The results of HiPhys-RSI~\cite{hiphysrsi2026}, developed
by The North Star team, further illustrate the difficulty
of translating partial progress into complete task execution.
Despite achieving a mean \(Q\)-score of 0.683, the system
completed only 48.2\% of trials.
HiPhys-RSI uses execution feedback to refine task programs
before deployment. Its failure analysis reveals that
grasping failures (32.7\%) and timeouts (32.4\%) were each
roughly three times as frequent as planning errors (11.0\%).
Even with a feasible plan, prolonged object searches and
repeated attempts to find collision-free paths can leave
insufficient time to execute the remaining subgoals.
These findings highlight the importance of reliable
physical execution and timely adjustments to subsequent
actions in long-horizon tasks.

\paragraph{Active perception.}
Seeing a target object does not always tell a robot whether
it is close enough to grasp it. Active perception allows the
robot to reduce such uncertainty by deliberately changing its
position or viewpoint to acquire additional visual information.
In HomeRobot OVMM~\cite{yenamandra2023homerobot}, the robot
must actively explore its surroundings to locate a target
object and subsequently find a suitable receptacle.
RMMBench~\cite{sec5li2026rmmbench} tests how robots cope with limited spatial information
on the same 30 navigation and manipulation tasks
with and without a bird's-eye-view (BEV) map.
Without the map, robots must rely more heavily on egocentric
observations and acquire new views through movement.
Since the map also supports path planning, we use performance
in the no-map condition as an indirect measure of active
perception.

Removing the BEV map reduced the SR of all eight evaluated
models. GPT-6-Astra's SR fell from 48.9\% to 40.0\%,
although it retained the highest SR in the no-map condition,
followed by Gemini-3-Flash at 21.1\%
(Fig.~\ref{fig:benchmark-topn}(b)).
The reported failure cases reveal that difficulties persist
even after the target becomes visible.
Some robots repeatedly rotate in place to keep the target
within their field of view, making little progress toward it.
Others switch to manipulation prematurely, repeatedly
attempting to grasp objects that remain beyond their
reach~\cite{sec5li2026rmmbench}.
In both cases, the robot detects the target but struggles
to use visual feedback to determine how far to move and
when to begin grasping.

\paragraph{Memory.}
Memory enables a robot to retain and retrieve information
from earlier interactions when its current observation is
insufficient to guide the next action. As robots move between
work areas, they may lose sight of objects and other cues
needed to complete a task. In \emph{SameDrawer} from
MIKASA-Robo-MMM~\cite{sec5volovikov2026mikasarobommm},
for example, the robot must remember which drawer it closed
and reopen it after performing another task elsewhere.
RoboCasa-Mem~\cite{sec5chen2026robocasamem} distinguishes
environment memory, which concerns previously observed
states, from process memory, which tracks completed and
pending actions. A robot may fail a task before it ever
needs to recall such information. By reporting both
stage-level outcomes and full-task success rates,
RoboCasa-Mem allows us to distinguish these early failures
from errors in memory-dependent decisions.

HMAP explicitly records object attributes, spatial
relationships, and task progress to guide subsequent
subgoal selection. Across the nine RoboCasa-Mem tasks,
it achieved the highest mean SR of 24.2\%, compared with
16.2\% for \(\pi_{0.5}\)
(Fig.~\ref{fig:benchmark-topn}(c)).
The largest difference occurred in \emph{TempReport},
where the robot must recall whether it previously
dispensed hot or cold water. HMAP completed this task
in 86\% of trials, compared with 22\% for \(\pi_{0.5}\).
Even among trials that reached the reporting stage,
the difference remained substantial. HMAP correctly
recalled the water temperature in 90\% of these trials,
compared with 41\% for
\(\pi_{0.5}\)~\cite{sec5chen2026robocasamem}.
To assess how strongly this single task influenced
the overall comparison, we recomputed the unweighted
mean SRs using the per-task results in Tab.~3 of
RoboCasa-Mem~\cite{sec5chen2026robocasamem}.
Excluding \emph{TempReport}, HMAP averaged 16.5\% and
\(\pi_{0.5}\) averaged 15.5\%, narrowing the gap from
eight percentage points to one.
Most of HMAP's overall advantage therefore came from
a task requiring the recall of a single environmental
attribute. Its advantage was less apparent when the
robot had to track multiple unfinished activities.
None of the evaluated methods completed either of
the two tasks that required switching between activities
and resuming them at the appropriate stage.

\paragraph{Fine manipulation.}
Fine manipulation requires precise coordination of finger movements
and fingertip contacts to control an object's position and orientation
during grasping, transport, and release. Different object geometries
and placement constraints require the robot to adapt its grasp
configuration and contact positions.
Several humanoid benchmarks evaluate fine manipulation.
Humanoid World~\cite{sec5zuo2026humanoidworld} examines finger
coordination through bimanual bottle opening and pouring.
HumanoidDojo-Dex~\cite{sec5guo2026humanoiddojo} covers skewer
transfer, bimanual tool use, and fingertip pinching.
We select HumanoidDojo-Dex as the representative benchmark because
its four tasks impose different grasping and placement requirements
while using the same five-fingered Wuji Hand configuration.
This setting allows us to examine how consistently existing policies
perform across different forms of fine manipulation under a common
hand configuration.

As shown in Fig.~\ref{fig:benchmark-topn}(d), without tactile
feedback, XR-1 achieved the highest mean SR of 31.3\%, followed
by \(\pi_{0.5}\) (27.5\%) and Fast-WAM (22.5\%).
Although \(\pi_{0.5}\) outperformed XR-1 by 5.0 percentage points
on each of the two skewer transfer tasks, XR-1 achieved a 25.0\%
SR on bimanual table cleaning, where \(\pi_{0.5}\) failed in
all trials. Fast-WAM achieved a 90.0\% SR on sausage skewer
transfer but failed to complete any of the other three tasks.
Even the two skewer transfer tasks, both requiring the robot to
grasp a bamboo shaft, yielded substantially different results.
Across all six policies, transferring a sausage skewer to a tray
succeeded in 63 of 120 trials, compared with only 14 of 120
trials for transferring a meatball skewer into a cup.
On the sugar cube transfer task, which requires a thumb--index
pinch followed by precise placement into a mug, the six policies
collectively succeeded only once in 120
trials~\cite{sec5guo2026humanoiddojo}.
These results suggest that current policies remain sensitive to
variations in object geometry, grasp configuration, and placement
constraints. A key challenge is to adapt fingertip contacts and
coordinate finger movements throughout the manipulation process,
particularly when tasks require precise pinching or controlled
release into confined spaces.

\paragraph{Whole-body coordination.}
Across wheeled, legged, and hybrid robots, whole-body
coordination ranges from selecting an appropriate base
position before contact to continuously adjusting body
and limb movements during manipulation.
Different benchmarks examine how these coordination
requirements vary across robot embodiments.
In M\textsuperscript{3}Bench~\cite{sec5zhang2025m3bench},
a wheeled robot must coordinate base and arm movements
to reach and grasp a target object while avoiding collisions.
In ODYSSEY~\cite{sec5wang2026odyssey}, a quadrupedal
manipulator must maintain end-effector tracking accuracy
as its body moves over uneven terrain.
For bipedal humanoids, Humanoid World~\cite{sec5zuo2026humanoidworld}
and LocoMan~\cite{sec5zhu2026locoman} examine how robots
coordinate upper- and lower-body movements while maintaining
balance. In pedal-bin disposal tasks, for example, the robot
must hold down a pedal with one foot while placing an object
inside the bin.
Differences in task design and evaluation protocols
across existing benchmarks limit direct comparisons
of whole-body coordination across robot platforms.
LocoMan~\cite{sec5zhu2026locoman} provides a common
evaluation setting in which six policies share the
same observation and action interfaces and low-level
controller. Its 15 whole-body coordination tasks range
from pushing a cart while walking to retrieving an object
from the floor while kneeling.
We therefore focus the quantitative comparison in
Fig.~\ref{fig:benchmark-topn}(e) on whole-body coordination
in bipedal humanoids under varying postural and balance
constraints.
Within the PAC framework (Sec.~\ref{sec:system-routes}),
choosing where to position the robot before grasping
an object falls under task reasoning and planning.
LocoMan does not evaluate such decisions separately.
Each policy generates motion tokens and hand-closure
commands (action generation), while the same low-level
controller, SONIC, tracks the commanded body motion
(real-time control).

Among the six non-agent-based systems evaluated, WB-WAM
achieved the highest mean SR of 55.7\%, leading
\(\pi_{0.5}\) (40.0\%) by 15.7 percentage points.
The difference in mean SR masks a difficulty shared by
all six policies. Each achieved an SR of at least 90\%
when pushing a loaded cart into a garage, yet none
exceeded 15\% on any of the four tasks requiring the
robot to kneel, grasp an object on the floor, and stand
up holding it. Pooling the results for these four tasks
from LocoMan~\cite[Tabs.~15 and~21]{sec5zhu2026locoman},
we find that WB-WAM succeeded in 7 of 80 trials and
\(\pi_{0.5}\) in 8 of 80.
Rising with an object requires the robot to preserve
its grasp as its posture and weight distribution change.
Even with SONIC held fixed, the SR alone cannot distinguish
a poor choice of kneeling position from a mistimed grasp
or a loss of balance while rising.
Across embodiments, tracking base pose, end-effector
motion, and contact state throughout execution would help
identify when and how coordination breaks down.

\paragraph{Human--robot interaction.}
A robot may correctly anticipate which object its human
partner intends to move and still fail to complete its
own share of the task. Collaborative mobile manipulation
requires the robot to adapt the division of labor to its
partner's behavior and reliably execute the resulting
actions. PARTNR~\cite{sec6chang2025partnr} examines
collaborative planning under spatial and temporal
constraints while accounting for differences in human
and robot capabilities. The Social Rearrangement task
in Habitat~3.0~\cite{sec6puig2024habitat3} allows us to
examine how partner diversity and low-level execution
separately affect team performance. A robot and a
simulated human partner must relocate two objects,
and the team succeeds only when both objects reach
their designated locations.
With a mixed pool of ten familiar and previously unseen
simulated partners, Plan-Pop3 achieved a team SR of
71.8\% using oracle skills
(Fig.~\ref{fig:benchmark-topn}(f)).
Replacing these skills with learned navigation and
manipulation skills reduced the team SR to 21.4\%,
a drop of 50.4 percentage points, even though the
high-level policy and partner pool remained unchanged.
The oracle skills provide access to an environment map
for navigation and assume instantaneous, error-free
picking and placement. Under these conditions, the high-level policy had little chance
to learn how to handle navigation and manipulation failures~\cite{sec6puig2024habitat3}.

With oracle skills, the policy ranking also depended on the partner pool.
With their respective training partners, Learn-Single
outperformed Plan-Pop3 in team SR (98.5\% versus 77.8\%).
The ranking reversed under the mixed partner pool,
with Learn-Single achieving 50.9\% and Plan-Pop3
achieving 71.8\%.
Learn-Single had learned a fixed division of labor
with a single partner. When a new partner targeted
the same object as the robot, the other object could
remain unattended. Plan-Pop3, trained with three
partners exhibiting different object-selection behaviors,
adapted more consistently to changes in its partner's
choices~\cite{sec6puig2024habitat3}.

\paragraph{Generalization.}
Generalization enables a robot to accomplish familiar
tasks under previously unseen conditions.
In mobile manipulation, this may require identifying
a target from a rephrased instruction and adapting
the grasp to an unfamiliar object shape.
RoboCasa365~\cite{sec5nasiriany2026robocasa365} tests changes
in instruction wording and camera pose separately.
EBench~\cite{sec5gao2026ebench} varies object instances, scene
backgrounds, and instruction wording both individually and
jointly. Its \emph{Mix} condition lets us examine whether
systems that perform well under each change in isolation
retain their advantage when all three occur together.

OpenWAM-\(\alpha\) achieved the highest SR in each of the
three individual conditions. Under \emph{Mix}, all eight
post-trained policies recorded their lowest SR.
GPT-6-Astra, operating under direct control, ranked first
among the nine systems compared, completing 60 of 130
episodes (46.2\%). OpenWAM-\(\alpha\) and InternW0-\(\Delta\)
each completed 58 episodes (44.6\%) and tied for second
(Fig.~\ref{fig:benchmark-topn}(g))~\cite[Tab.~B.4]{yao2026ebench}.

The \emph{Background} condition covers the same 19 mobile
manipulation tasks and seven tabletop tasks as \emph{Mix}.
With only the background varied, OpenWAM-\(\alpha\) led
GPT-6-Astra by 10.7 percentage points (61.5\% versus 50.8\%).
When object instances and instruction wording also varied,
the SR of OpenWAM-\(\alpha\) dropped by 16.9 percentage points,
compared with 4.6 points for GPT-6-Astra.
The ranking also reversed for stage-completion scores,
which fell from 0.767 to 0.604 for OpenWAM-\(\alpha\) and
from 0.692 to 0.643 for GPT-6-Astra~\cite[Tab.~B.4]{yao2026ebench}.
OpenWAM-\(\alpha\)'s advantage under individual changes
therefore did not carry over to their combination.
An unfamiliar object may be harder to identify against
a new background and may also require a different grasp.
Neither SR nor the stage-completion score alone can
determine how much each difficulty contributed to
the observed performance decline.

\section{Real-World Applications}
\label{sec:Application}

\begin{figure*}[t]
  \centering
  \includegraphics[width=\textwidth]{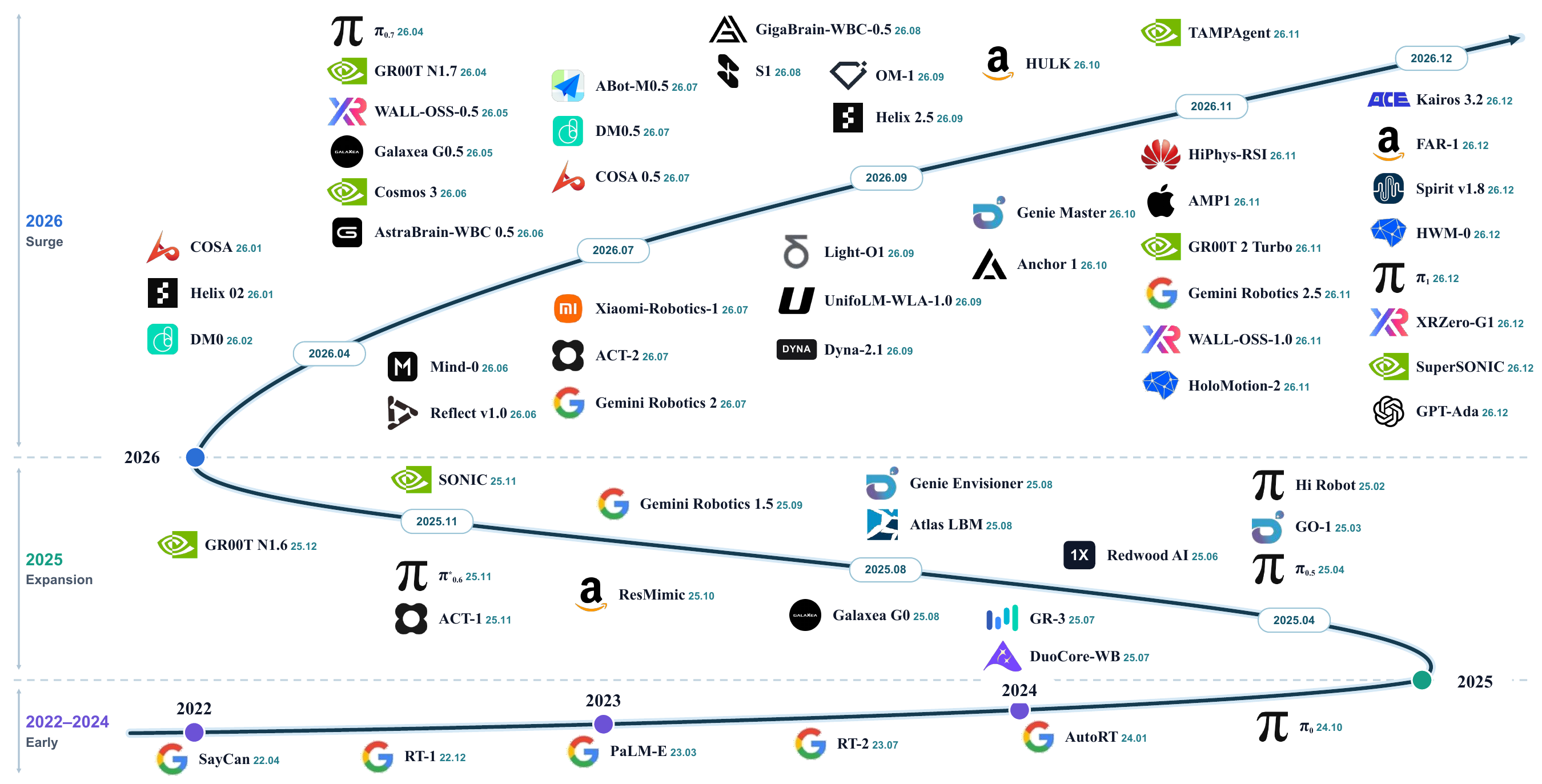}
  \caption{\textbf{Timeline of industry-led releases in mobile manipulation.}
  Each entry demonstrates or evaluates how a robot combines
  mobility with manipulation. A public paper, technical report,
  or engineering blog post details the methods or evaluation.
  We order the 63 entries by public release date and group
  them into three periods for this survey. The labels Early
  (2022--2024), Expansion (2025), and Surge (2026) reflect
  the number of releases in our collection, with 6, 15, and
  42 entries, respectively.}
  \label{fig:industry_timeline}

\end{figure*}

Industry has moved quickly into mobile manipulation, and
most of the releases we collected appeared in 2026
(Fig.~\ref{fig:industry_timeline}). The kind of whole-body
coordination an application needs depends on what moving
the body does for the work. Sometimes the robot only needs
to travel between the places where the work happens. Often
it must also choose where to stand so that its hands can
finish the task. When the hands stay in contact with an
object or a person, or must meet a moving ball, the body
has to keep moving with them. Sec.~\ref{sec:demo} follows
these demands through ten application areas, and
Sec.~\ref{sec:industrial-demands} asks what robots still
need to take on a whole job and keep working through it.

\subsection{Representative Applications}
\label{sec:demo}

\begin{figure}[!tp]
    \centering
    \includegraphics[width=\linewidth]{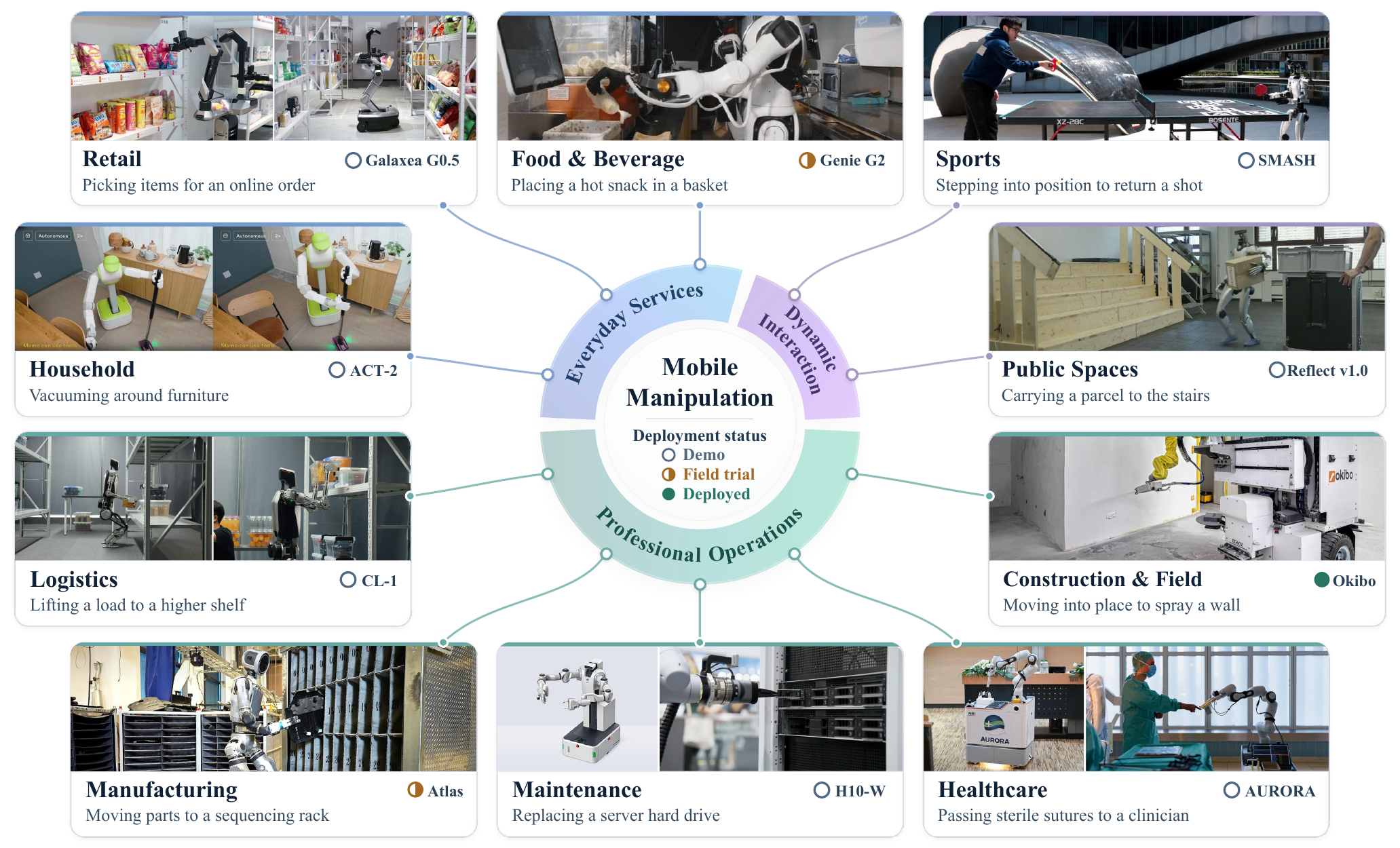}
    \caption{\textbf{Representative real-world applications of mobile manipulation.}
    Applications are categorized into everyday services
    (household, retail, and food and beverage), professional
    operations (logistics, manufacturing, maintenance,
    healthcare, and construction and field work), and dynamic
    interaction (sports and public spaces).
    Each example is marked as a demonstration, a field trial,
    or an operational deployment.}
    \label{fig:applications}
\end{figure}

We group ten application areas into everyday services,
professional operations, and dynamic interaction
(Fig.~\ref{fig:applications}). Public reports often describe
what a robot does in more detail than how it coordinates
its movements. We therefore focus on the coordination
demands that can be inferred from the task and the
observed behavior.

The setting also matters. A demonstration can establish
that a behavior is feasible under the conditions shown.
Field trials test it in the intended setting, while
deployments document its use in routine work.
Appendix~\ref{app:applications} (Tab.~\ref{tab:industry_demos})
records this distinction for a broader set of examples.

\subsubsection{Everyday Services}

\paragraph{Household.}
Household chores such as laundry take a robot from one
work area to another~\cite{dyna2026dyna21}. Where it
stops in each area depends on both the objects it handles
and the space available. In the ACT-1 dishwasher-loading
demonstration~\cite{sunday2025act1},
the arm needs a clear path past the open door to place
a dish in the rack and withdraw. Even within a single
cupboard, retrieving items from different shelves may
require the robot to raise or lower its body to bring
each shelf within reach~\cite{onex2025redwood}. In an
unfamiliar home~\cite{pi2025pi05}, nearby furniture can
rule out an approach that worked in another kitchen.

\paragraph{Retail.}
When picking several items for an order, a robot can
often save a stop by retrieving nearby items from the
same position. Whether it can do so depends on shelf
depth and item size. A bulky item may also leave too
little room to turn in a narrow aisle, making it worth
collecting last. These constraints link the picking
order to the route through the store. Fig.~\ref{fig:applications}
shows a shelf-picking demonstration~\cite{galaxeaG05fulfillment}.
Galbot G1 has also been used for picking, packing, and
dispatch in routine pharmacy operations~\cite{wic2025galbotVLA,haidian2026galbotpharmacy}.

\paragraph{Food and beverage.}
In a convenience-store trial, Genie G2 prepared coffee
and handled hot food~\cite{agibot2026genieg2store}.
A fixed appliance allows a robot to approach from the
same position each time. Once the robot picks up a
full cup, however, its motion between stations matters
as well. Starting, turning, or stopping abruptly can
set the liquid in motion even if the hand keeps the cup
upright. Avoiding spills therefore depends on how the
robot accelerates as well as how it holds the cup.

\subsubsection{Professional Operations}

\paragraph{Logistics.}
Specialized mobile manipulators are deployed for
trailer unloading, transferring boxes to a
conveyor~\cite{bostonDynamicsStretchGap,winn2025pickle}.
As the stack recedes, the robot advances farther
into the trailer, while the conveyor provides a
relatively consistent destination for each box.
Digit has operated in GXO facilities
transferring totes between mobile transport robots
and conveyors~\cite{agilityDigitNextSteps}. Predictable
handover locations simplify the choice of where to
pick up or place the goods. The load itself also
affects the robot's motion. Lifting a heavy load onto
a shelf, as in the CL-1 demonstration~\cite{limx2024cl1},
shifts the combined center of mass of the robot and
load. A biped may need to shift its weight or adjust
its stance to stay balanced as it extends its arms.

\paragraph{Manufacturing.}
In automotive part sequencing, a task studied in field
trials~\cite{bostondynamicsAtlasSequencing,bostondynamics2026atlasHMGMA,parada2026geminirobotics25},
a fixture can constrain the pose of a part much more
tightly than the initial grasp does. The robot must
approach with enough range of motion left in the arm
to align and insert the part. This margin also allows
for small corrections if the fixture has shifted, as
illustrated in demonstrations with
Atlas~\cite{bostondynamicsAtlasPerception}.

\paragraph{Maintenance.}
In a narrow server aisle, a robot may be able to grasp
a drive yet lack the clearance to slide it out of the
rack. The robot needs to line up with the slot and
leave space for the arm to retract with the drive in
hand. In an exhibition demonstration, H10-W navigated to a server,
identified the slot, and used tactile feedback to replace
a drive~\cite{agileRobots2025ServerMaintenance}. The
demonstration used a specific rack layout. In a facility
with varying aisle widths, the robot would need to
reassess the extraction path at each rack.

\paragraph{Healthcare.}
Hospital delivery robots such as Moxi travel between
departments and use elevators to reach other
floors~\cite{tietze2020robotics,diligent2024moxielevators}.
When supplies pass directly into a clinician's hands,
the handover determines where the robot should stop.
For a sterile handover, as studied with the AURORA
robotic circulating nurse prototype~\cite{bernhard2026rcn},
the robot must be close enough to pass the item without
getting in the way of clinical staff. In tele-nursing
and bedside assistance~\cite{li2017trina,kapusta2019bedside},
a patient may shift position during the interaction.
To follow that movement, the robot may need to adjust
its arm or even reposition its base while leaving
enough room to withdraw the arm safely.

\paragraph{Construction and field.}
Construction work often extends over an area much
larger than the workspace of an arm. Robots have been
trialed for installing ceiling boards and raised
floors~\cite{hachijo2024construction}, and systems such as
Okibo are deployed for surface
treatment~\cite{okiboMobileManipulation,okiboRobotsLearn}.
A robot can cover a surface region by region, stopping
at a series of positions from which the tool reaches
each part. If the tool continues working while the body
moves, the arm may have to compensate for changes in
the body's distance and orientation relative to the
surface. For contact-based finishing, the robot
may also need to regulate contact force. Greenhouse
harvesting, investigated in field
trials~\cite{comparetti2025fieldrobots,syngenta2023gr100trial},
poses a related problem. The robot extends its working
space by moving to viewpoints from which the next
fruit can be seen and reached.

\subsubsection{Dynamic Interaction}

\paragraph{Sports.}
In table tennis and tennis
demonstrations~\cite{kinetix2026smash,agibot2026a3tabletennis,zhang2026latent},
the incoming ball sets a deadline for the return.
The robot uses the predicted flight of the ball to
choose where to step and when to begin the swing.
If the body is still moving at impact, its velocity
contributes to the velocity of the racket. The arm
motion needed for the same return therefore depends
on how the robot arrives at the ball.

\paragraph{Public spaces.}
The route a robot takes through a shared building
can change how it handles a parcel. On a route with
stairs, as in the Reflect demonstration~\cite{flexion2026reflect},
a legged robot must account for the load as it steps.
Taking the elevator may instead require it to free
a hand to operate the controls~\cite{baird2023elevators}.
Where the robot waits then matters both for reaching
the button and for letting passengers leave before
it enters.

\subsection{Emerging Application Requirements}
\label{sec:industrial-demands}

\paragraph{Coordination across task stages.}
In several deployments reviewed in Sec.~\ref{sec:demo},
the workflow defines a handoff point, such as the
conveyor in trailer unloading. The robot can plan its
approach and arm motion around this known endpoint.
When a robot takes on successive stages of a job, it
must also decide how to finish each stage so that it
can begin the next. Planning each stage in isolation
can leave the robot with too little room to turn or
extend its arm, even after a successful operation.
When selecting a stance, grasp, or placement,
\textit{Planning} must therefore consider what the
arm will need to reach later and how much space
the body will need to move.

\paragraph{Adaptation during physical interaction.}
In the surface-finishing and bedside examples above,
the robot may need to change posture during contact.
Moving the body to extend the arm's reach can also
alter the force exerted by the hand or tool. The robot
must then coordinate body and arm motion to regulate
that force while remaining stable. As discussed in
Sec.~\ref{sec:system}, \textit{Acting} can specify those
motions jointly, or part of their coordination can be
left to \textit{Controlling} through a whole-body
controller that follows hand targets. When actual
loads or contact conditions differ from what was
expected, the system needs to determine whether
feedback can maintain the interaction or whether
a new motion reference or approach is needed.

\paragraph{Recovery during sustained operation.}
When an interruption changes the state of the task,
repeating the last action may no longer work~\cite{sunday2026act2,bostondynamicsStretchRecovery}. An object
dropped in transit may roll out of reach. The robot
must first find a position from which it can grasp the
object again. At the task level, \textit{Planning} must
determine which steps remain feasible from the new
state and when to seek help. Over a full shift, the
time spent repositioning, grasping again, or waiting
for help adds up, even if every task eventually
succeeds. Of the 42 benchmarks reviewed in
Sec.~\ref{sec:evaluation-metrics}, 40 measure task
success, 16 measure temporal efficiency, and 10 assess
robustness. To evaluate sustained operation, we also
need to know how often work stops, how long recovery
takes, and how often a person has to intervene.

\section{Open Challenges and the Road Ahead}
\label{sec:challenges}

Consider two mobile manipulators tracking the same tool path with equally small error. If the workpiece shifts slightly, one robot can still adjust its wrist and finish the job; the other is already near its joint limits and has to break contact just to reposition. Their ability to recover differed even before the workpiece shifted. In the sustained operations examined in Sec.~\ref{sec:industrial-demands}, the value of whole-body coordination often shows up only after an action succeeds, in the options the robot has kept open for whatever comes next.

Keeping those options open forces a system-level choice about how responsibilities are divided across Planning, Acting, and Controlling (PAC): which constraints must be anticipated before moving, which can be folded into real-time motion generation, and which can wait for fast physical feedback once contact begins. No single split fits every setting, because checking whether a corridor will remain passable calls for very different evidence from judging whether a grasp can hold through the next step.

\subsection{Long-Horizon Spatiotemporal Coordination}
\label{subsec:challenge_long_horizon}

In multi-step workflows, finishing one skill cleanly does not guarantee that the next skill still has a workable starting point. Options can vanish in both space and time: setting a box down on a counter may block the only feasible approach to a shelf three steps later, while pausing during an approach to sharpen localization can close the window for intercepting a moving target. Simply counting the steps in a task tells us little about when such a loss becomes irreversible; the harder problem is knowing how far ahead the robot must protect its future choices.

Planning under uncertainty~\cite{kaelbling2013integrated,ch3ref08}, reachability-guided active perception~\cite{sec4jauhri2024actpermoma}, and persistent scene or object-state memory~\cite{sec4liu2025dynamem,ch3ref19} all help anticipate these dependencies, but only when matched to the decision at hand. After a slight bump shifts an object on a table, for instance, a coarse map may still be good enough for navigating back to the room even though the intended grasp already requires a fresh look. Neither deeper lookahead nor continual re-observation is free, however: under a fixed compute and time budget, searching farther across every branch wastes effort on details that never bind, while checking every uncertain fact stalls moves that were already feasible. The core planning challenge is therefore selective verification---spotting the specific assumption that could cut off a downstream option. In scenes where viable approaches to the next object can be enumerated, comparing placements that are equally easy to execute yet leave different numbers of workable stances later shows directly whether targeted checks prevent more dead ends than uniform lookahead without delaying feasible actions.

\subsection{Whole-Body Contact and Dynamic Coordination}
\label{subsec:challenge_whole_body}

Because a mobile manipulator is kinematically redundant, many combinations of base, torso, and arm motion can trace the same hand trajectory. Classical redundancy resolution uses this extra freedom to keep the arm away from singularities and preserve manipulability~\cite{bayle2003manipulability}. Recent learning systems split Acting and Controlling in contrasting ways: Mobile ALOHA predicts base and arm commands together~\cite{fu2025mobilealoha}, whereas HoMeR and UMI-on-Legs hand off hand targets to a whole-body controller~\cite{ha2025umionlegs,sundaresan2026homer}. That split trades anticipation against flexibility: planning a preparatory step ahead of time lets the body brace for an expected load, while leaving body motion to the controller preserves the room to comply with the force the robot actually encounters.

In practice, that balance can shift within a single step. When pulling a heavy cart, a legged robot may easily sustain the required force in both its initial and final stances and still lose balance mid-stride as one foot unloads. On a wheeled base, pushing harder against a resistive load can redistribute normal forces or saturate tire traction until too little margin remains to steer. In both cases, how much room the robot has to correct itself depends on the direction of the required force and on how its support changes during the motion.

That shifting support exposes a gap across current methods: knowing when redistributing forces among existing contacts is no longer enough and the robot must step, brace, or change its grip. Multicontact planners reason explicitly over contact sequences and whole-body trajectories~\cite{sleiman2023versatile,ciebielski2025task}, while on the learning and control side, MuSe brings force and torque feedback into a visuomotor policy~\cite{new25arxiv260630988} and force-adaptive controllers adjust locomotion to loads at the hands~\cite{zou2026forpc,zhang2025falcon}. Probing these systems at matched hand-tracking accuracy with unexpected loads that vary in direction and onset across a support transition gives a much sharper picture than nominal tracking error, because it shows directly which disturbances a robot can absorb without slipping, tipping, or releasing the object.

\subsection{Safe Coordination under Uncertainty}
\label{subsec:challenge_uncertainty}

Positioning errors change their physical cost once contact is made. When the arm reaches out, a slight mistake in base heading translates into a noticeable offset at the hand. Before contact, the robot can usually clean up the error by nudging its approach; once a tool engages a surface, the same offset generates forces that can threaten balance or traction. Worse, a controller that shifts the body to keep the tool on its nominal path can quietly use up the clearance needed to withdraw, turning a minor tracking error into a trap.

Avoiding that lock-in cuts across the PAC architectures in Sec.~\ref{sec:coordination-perspectives}, because reacting locally to resistance is quite different from revising a goal. In OpenRUA, an agent generated a program that stopped pulling as soon as hand progress stalled~\cite{chu2026openrua}, handling the fault locally without waiting for another model call. Deciding whether to re-grasp or reposition the base is a much harder call, which has pushed newer architectures to give higher-level models broader reach over motion. MobileRUA lets an agent issue both base and hand commands~\cite{song2026mobilerua}, while single-model designs such as $\pi_{0.5}$ and $\pi_{1}$ combine slower subtask reasoning with faster action generation inside one model~\cite{pi2025pi05,pi2026pi1}. Even inside a single model, how much authority can the faster loop safely exercise on its own?

Setting that boundary is tricky because higher-level recovery failures mix two distinct bottlenecks: a policy may notice a conflict too late, or notice it in time and simply take too long to respond. Recent work on real-time action generation tackles inference delay directly~\cite{mmencrtc}. At the Controlling-to-Acting interface, a complementary idea is to report the directions in which the body can still retreat safely, giving the policy an early warning while hand-tracking error remains small. Because a policy conditioned on joint states and scene geometry may already infer much of this margin implicitly, separating the benefit of explicit retreat estimates from target-update delay requires varying the two independently.

How long a robot can wait for a revised decision also depends on the contact itself. Pausing in front of a fixture to take a second look before insertion costs little, whereas holding a spring-loaded door in place takes steady effort and leaves thin margins against any further disturbance. Granting the controller freedom to reposition can save the contact, yet overly eager adjustments can disturb a secure grasp, forcing a tight trade-off between local adjustment, replanning, and controlled release.

\subsection{Cross-Embodiment Representations of Coordination}
\label{subsec:challenge_representations}

A demonstration mixes the demands of the environment with the constraints of the demonstrator's body. A hinged lid fixes the arc the hand must follow, whereas stepping aside, leaning in, or switching hands depends on the demonstrator's own reach and support. Copying the demonstrator's full-body motion can cut off better alternatives for a robot with a different workspace, yet dropping body motion altogether erases support contacts the demonstration quietly relied on. Deciding what to keep therefore depends on what the observations in Sec.~\ref{sec:Representations} actually reveal---a perceptual limit shared by methods as different as HoMMI, which transfers human hand and gaze targets to a robot-specific controller~\cite{xu2026hommi}, and CrossFormer, which shares policy parameters across robots with different observation and action spaces~\cite{sec4doshi2025crossformer}.

In visual data, a hand resting on a worktop looks much the same whether it is bearing substantial weight or barely touching the surface, telling the learner neither why the person made contact nor whether another embodiment needs an analogous brace. When platforms with different stability and reach must produce the same object trajectory, this ambiguity produces transfer errors in both directions: a robot may omit a brace it genuinely needs, or mimic an unnecessary one and tie up a hand required for the next operation. Sorting out which pose, contact-timing, and load cues belong in a shared policy representation---and what the target controller can infer from the robot's own state---determines whether a skill transfers cleanly.

\subsection{Data Scaling and Continual Learning}
\label{subsec:challenge_data_flywheels}
\label{subsec:challenge_self_improvement}

Large datasets of standalone navigation and tabletop manipulation are far easier to gather than synchronized whole-body demonstrations, yet combining them is not straightforward. Navigation logs may span a wide range of turning speeds, and fixed-base demonstrations may show how to hold a tray under different loads, but neither records how the wrist adjusts while the base turns under load. Even when auxiliary data are available, how they are combined matters~\cite{spiritai2026spirit18}: on the Wipe Wine task in Mobile ALOHA, co-training with fixed-base data improved success over task data alone, whereas pretraining followed by fine-tuning did not~\cite{fu2025mobilealoha}. To tell how much synchronized experience other data can replace under a fixed collection budget, component skill scores are not enough; comparing tray tilt on unseen speed--load combinations across policies matched on turning and stationary load-holding separates genuine interaction learning from improving one skill alone.

Offline datasets also hide a practical logging blind spot that is easy to overlook. When a tray stays level through a turn in a recorded episode, that stability might have come from an operator anticipating the turn, a policy commanding a wrist adjustment, or a controller compensating for the load. All three leave a nearly identical kinematic trace. Unless datasets record the commands issued at each PAC interface alongside measured motion, a learner has no reliable way to know which part of that behavior it still needs to reproduce when the underlying controller changes.

Once a robot begins adapting after deployment, improving one skill can quietly shift the conditions under which another must operate. Systems such as M4M and Nav4Manip use manipulation outcomes to refine upstream mobility choices~\cite{m4m,nav4manip}, yet a revised approach that stops closer to a target may present an unfamiliar view to the grasping policy. Testing old and new grasping policies from the exact same saved states reached by each navigation policy separates better stopping poses from fragile co-adaptation: if gains appear only when both policies change together, retaining older skills in isolation offers little assurance that their coordination will survive the next update.

\subsection{Evaluating Mobility--Manipulation Coordination}
\label{subsec:challenge_evaluation}

Many current benchmarks include both navigation and grasping without forcing the two to constrain each other tightly. If a robot can grasp an object from almost any nearby spot, task success says very little about whether it anticipated manipulation demands when choosing how to approach. Even the seven capability dimensions reviewed in Sec.~\ref{sec:comparative-results} do not cleanly isolate mobility--manipulation coupling, and \emph{whole-body coordination} itself groups together quite different behaviors. In LocoMan, for example, operating a bin pedal with a foot while placing an object inside tests hand--foot coordination~\cite{sec5zhu2026locoman}, yet the aggregate score does not show how the robot adapted its stance to the placement.

One way to make coordination explicit is to vary how tightly mobility and manipulation constrain each other within the same task. Take opening a drawer while keeping hold of its handle: adjusting the required pull distance and available floor space creates cases where many initial stances permit the full pull, cases where only a few do, and cases where the robot has to reposition mid-pull. Comparing policies across those regimes cleanly separates choosing a suitable stance in advance from adjusting body posture under contact.

Evaluation also needs to diagnose coordination throughout execution rather than judging it only at completion, since task success rate alone blurs distinct failures across \emph{completion}, \emph{efficiency}, and \emph{safety}. A robot that stops in the path of the drawer may grasp the handle yet fail to open the drawer far enough; another may finish only after repeatedly repositioning its base, or open the drawer far enough while letting it collide with the base. If only the final opening distance counts, both the delay and the collision go unpenalized.

This blind spot is widespread in current suites: across the 42 benchmarks in Tab.~\ref{tab:benchmark-evaluation-coverage}, only 16 include time-related efficiency metrics, four measure travel distance, seven assess collisions, and four assess stability. Even stage-level breakdowns rarely settle causal attribution: OVMM's stage scores can show that a robot found an object yet failed during pickup~\cite{yenamandra2023homerobot}, leaving unclear whether the grasp itself failed or an approach pose chosen several steps earlier left the arm boxed in. Recording synchronized base, arm, and object trajectories together with contact forces from initial approach through release goes a long way toward closing this gap, because such traces show when clearance first vanished or a target moved out of reach. Replaying episodes from saved states while perturbing the approach pose or the timing of base motion one at a time then ties each coordination choice directly to completion, execution time, and unintended contact.

\section{Conclusion}
\label{sec:conclusion}

Mobile manipulation is rarely solved by making navigation and manipulation stronger in isolation. Across wheeled, legged, and hybrid robots, moving, balancing, seeing, and applying force are tightly linked. In practice, anticipating manipulation when choosing where to stop is sometimes enough, whereas tighter spaces, heavier loads, or changing contacts demand continuous whole-body adaptation. Because systems handle these demands at different layers, viewing Planning, Acting, and Controlling (PAC) as functions rather than fixed modules clarifies how classical planners, whole-body controllers, learned policies, and robot-use agents divide the work. That division, in turn, shapes observation representations and action spaces, as well as how real and simulated data, from human videos to robot logs, are processed and reused across embodiments.

Yet comparing current benchmarks with real-world deployments shows that task success alone hides whether a robot relied on a good approach, active whole-body adjustment, or fast feedback, and says little about recovery when conditions shift. Moving beyond controlled demonstrations still faces concrete hurdles: systems must preserve future options over long horizons while handling contact and uncertainty across the whole body, and learning pipelines must scale diverse data and representations across embodiments without breaking coordination as robots adapt after deployment. Alongside these advances, diagnostic benchmarks are needed to show when whole-body coordination is essential and what gains it brings. We hope this survey gives researchers across navigation, manipulation, whole-body control, and robot learning a shared language for comparing ideas and building more dependable mobile manipulators.

\beginpaperappendix
\section{Supplementary Dataset Catalog}
\label{app:datasets}

Tabs.~\ref{tab:mm-teleop}--\ref{tab:mm-sim} group 148 entries by the source of supervision discussed in Sec.~\ref{sec:data-sources}. The unit of classification is the recording or subset, so a method can draw on several groups. Teleoperation on hardware belongs to Tab.~\ref{tab:mm-teleop}, whereas teleoperation in a virtual scene belongs to Tab.~\ref{tab:mm-sim}. Years refer to the cited publications or releases. Counts retain the original units and may include fixed-base tasks. We mark estimates and conversions from minutes or frame counts. Fig.~\ref{fig:mm-dataset-sunburst} covers the 82 entries with reported or recoverable durations.

\subsection{Robot Teleoperation Datasets}
\label{app:robot_teleoperation}

The motion signals recorded during teleoperation vary with robot embodiment and control interfaces. Wheeled manipulators typically pair arm joint measurements with base or wheel motion, while bipedal humanoids commonly record joint and root motion. Some also report end-effector trajectories. Visual observations vary from onboard views of the workspace to complementary wrist and external views of manipulation.

\begingroup
\mmComparisonStyle
\setlength{\LTpre}{5pt}
\setlength{\LTpost}{3pt}
\setlength{\LTleft}{0pt}
\setlength{\LTright}{0pt}
\fontsize{6.8}{8}\selectfont
\setlength{\tabcolsep}{1.4pt}
\setlength{\extrarowheight}{0.9pt}
\setlength{\mmPanelWidth}{\dimexpr\linewidth-14\tabcolsep\relax}
\begin{longtable}{@{}>{\raggedright\arraybackslash}p{0.30\mmPanelWidth}>{\centering\arraybackslash}p{0.045\mmPanelWidth}>{\centering\arraybackslash}p{0.045\mmPanelWidth}>{\raggedright\arraybackslash}p{0.11\mmPanelWidth}>{\centering\arraybackslash}p{0.07\mmPanelWidth}>{\raggedright\arraybackslash}p{0.18\mmPanelWidth}>{\raggedleft\arraybackslash}p{0.14\mmPanelWidth}>{\raggedleft\arraybackslash}p{0.10\mmPanelWidth}@{}}
\caption{%
\textbf{Real-robot teleoperation datasets for mobile manipulation.}
The 22 entries are grouped by robot platform, with 15 for wheeled
mobile manipulators and 7 for bipedal humanoids.
For each dataset, we summarize the arm configuration, camera
placement, and availability of depth information.
The Motion column specifies the recorded motion signals at the
joint, end-effector, mobile base, wheel, or humanoid root level.
The last two columns report episode counts and cumulative recording
duration in hours, where available.
AIRoA MoMa 5K reports primitive action counts.
For entries marked with $^{b}$, the reported totals may also include
stationary tasks, data from other platforms, or policy rollouts.}
\label{tab:mm-teleop}\\
\toprule
\textbf{Dataset} & \textbf{Year} & \textbf{Arm} & \textbf{Camera setup} & \textbf{Depth} & \textbf{Motion} & \textbf{Episodes} & \textbf{Hours} \\
\midrule
\endfirsthead
\multicolumn{8}{@{}l}{\textit{Table \thetable\ (continued)}}\\
\toprule
\textbf{Dataset} & \textbf{Year} & \textbf{Arm} & \textbf{Camera setup} & \textbf{Depth} & \textbf{Motion} & \textbf{Episodes} & \textbf{Hours} \\
\midrule
\endhead
\mmComparisonGroup{8}{Wheeled mobile manipulators}
RT-1 \cite{sec4brohan2022rt1} & 2023 & S & Onb. & -- & EEF+Base & 130K+ & -- \\
\rowcolor{papergray!60}
BRMData \cite{tblbrmdata2024,brmOriginal24}$^{b}$ & 2024 & B & Center+2W & \ding{51} & Joint+Base & 500$^{\dagger}$ & -- \\
AgiBot World Beta \cite{tblagibotworldbeta2025}$^{b}$ & 2025 & B & F+W+R & \ding{51} & Joint+EEF+Base & 1,003,672 & 2,976.4 \\
\rowcolor{papergray!60}
BEHAVIOR Robot Suite \cite{ch3ref13} & 2025 & B & H+W & \ding{51} & Joint+Base & 561$^{\dagger}$ & -- \\
Galaxea Open-World \cite{tblgalaxeaopenworld2025} & 2025 & B & H+W & \ding{55} & Joint+EEF+Base & 100K & 500+ \\
\rowcolor{papergray!60}
Mobile ALOHA \cite{fu2025mobilealoha} & 2025 & B & Onb.+2W & \ding{55} & Joint+Base & 290$^{\dagger}$ & -- \\
RoboMIND 2.0 \cite{new25arxiv251224653}$^{b}$ & 2025 & B & H+W$^{s}$ & \ding{51} & Joint+EEF+Base & 310K+ & 1,000+ \\
\rowcolor{papergray!60}
AgiBot World RL \cite{agibot2026theme3,agibotRlSchema26}$^{b}$ & 2026 & B & H+hand$^{s}$ & -- & Joint+Base$^{s}$ & 11,430 & -- \\
AIRoA MoMa 5K \cite{tblairoamoma5k2026} & 2026 & S & H+hand & \ding{55} & Joint+EEF+Base & 1,184,259 PA & 5,025.1 \\
\rowcolor{papergray!60}
ManipArena \cite{tblmaniparena2026,sec5sun2026maniparena}$^{b}$ & 2026 & B & F+W & \ding{55} & Joint+EEF+Base & 10,812 & $\sim$188 \\
MM-30 \cite{tblmm302026} & 2026 & B & H+W & \ding{55} & Joint+EEF+Base & 2,443 & 31.33 \\
\rowcolor{papergray!60}
PanoVLA \cite{sec4yang2026panovla} & 2026 & B & F+W+pano. & \ding{55} & Joint+Base & 800 & $\sim$5.5 \\
PrimeBot (robot) \cite{tblprimebot2026} & 2026 & B & H+W & -- & Joint+EEF+Whl & 32,518 & 531.7 \\
\rowcolor{papergray!60}
RoboChallenge WBC \cite{tblrobochallenge2026} & 2026 & B & H+W & \ding{51} & Joint+EEF+Base & 2,800 & -- \\
RoboMatch \cite{liu2026robomatch} & 2026 & B & 3 Onb. & \ding{55} & Joint+Base & 200$^{\dagger}$ & 3.2$^{\dagger}$ \\
\mmComparisonGroup{8}{Bipedal humanoids}
Humanoid Everyday \cite{tblhumanoideveryday2025}$^{b}$ & 2025 & B & E & \ding{51} & Joint+Root & $\sim$10.3K & -- \\
\rowcolor{papergray!60}
TWIST2 \cite{tbltwist22025} & 2025 & B & H & \ding{55} & Joint+Root & 257$^{\dagger}$ & -- \\
$\omega$-HOME~\cite{sec4li2026omega0} & 2026 & B & E+X & \ding{51} & Joint+Root & 4,827 & 40.3 \\
\rowcolor{papergray!60}
HIW-500 \cite{tblhiw5002026} & 2026 & B & H+W & -- & Joint+EEF+Root & 23K+ & 500+ \\
OpenHLM \cite{tblopenhlm2026}$^{b}$ & 2026 & B & H+W & \ding{55} & Joint+Root & 1,080$^{\dagger}$ & $\sim$11.86 \\
\rowcolor{papergray!60}
UnifoLM WBT v3 \cite{tblunifolmwbt2026} & 2026 & B & H+W & \ding{55} & Joint+Root & 25,760 & 300+ \\
WB-Datasets (III) \cite{tblwbdatasets2026,ch3v2ref169} & 2026 & B & E & -- & Joint+Root & 1,011 & 3.37 \\
\bottomrule
\addlinespace[2pt]
\multicolumn{8}{@{}p{\linewidth}@{}}{%
\raggedright\fontsize{6.5}{7.5}\selectfont\setlength{\parskip}{1pt}
\textsf{\textbf{Key}}\quad \ding{51} available, \ding{55} absent, -- not reported, $^{\dagger}$ sum of parts, $\sim$ approximate value, $^{b}$ broader-scope total, $^{s}$ platform- or schema-dependent.\par
\textsf{\textbf{Terms}}\quad S = single arm, B = dual arm. H/W/F/R = head/wrist/front/rear. Onb. = onboard, E/X = egocentric/exocentric, pano. = panoramic. Joint = joint state or target, EEF = end-effector pose or displacement, Base = wheeled-base pose or velocity, Whl = wheel state or target, Root = humanoid root state or target.\par
\textsf{\textbf{Units}}\quad PA = primitive actions.\par
\textsf{\textbf{Scope}}\quad Year follows the cited publication or release. Motion fields may store commands, measurements or derived targets. Mobile ALOHA measures base velocity. MM-30 copies the measured state into the action field. ManipArena includes 2,872 mobile episodes. OpenHLM includes 480 stationary teleoperation episodes and excludes HuMI. Its duration is computed at 30 Hz.\par

}\\
\end{longtable}
\endgroup

\subsection{Sensorized Human Demonstration Datasets}
\label{app:sensorized_demo}

Sensorized human demonstrations vary in the extent of body motion and physical interaction they capture. Handheld grippers primarily track tool motion, while hand-tracking systems capture finer details of hand articulation. Whole-body tracking extends coverage to the torso and lower limbs. Direct contact sensing cuts across these categories, ranging from force and torque measurements in handheld devices to pressure measurements in whole-body recordings.

\begingroup
\mmComparisonStyle
\setlength{\LTpre}{5pt}
\setlength{\LTpost}{3pt}
\setlength{\LTleft}{0pt}
\setlength{\LTright}{0pt}
\fontsize{6.8}{8}\selectfont
\setlength{\tabcolsep}{1.2pt}
\setlength{\extrarowheight}{0pt}
\setlength{\mmPanelWidth}{\dimexpr\linewidth-16\tabcolsep\relax}
\begin{longtable}{@{}>{\raggedright\arraybackslash}p{0.255\mmPanelWidth}>{\centering\arraybackslash}p{0.05\mmPanelWidth}>{\centering\arraybackslash}p{0.05\mmPanelWidth}>{\centering\arraybackslash}p{0.10\mmPanelWidth}>{\raggedright\arraybackslash}p{0.20\mmPanelWidth}>{\centering\arraybackslash}p{0.05\mmPanelWidth}>{\centering\arraybackslash}p{0.08\mmPanelWidth}>{\raggedleft\arraybackslash}p{0.12\mmPanelWidth}>{\raggedleft\arraybackslash}p{0.095\mmPanelWidth}@{}}
\caption{%
\textbf{Sensorized human demonstration datasets relevant to mobile manipulation.}
The 47 entries are grouped by their primary data collection
method, covering handheld grippers, hand tracking, and
whole-body tracking. For each dataset, we summarize the
hand or tool configuration, camera setup, and sensing
modalities. We also indicate the availability of body
motion data and direct contact measurements, including
tactile, pressure, and force/torque signals.
The last two columns report recording counts and cumulative
duration in hours, where available. Recording counts retain
the units reported by the original sources.}
\label{tab:mm-sensorized}\\
\toprule
\textbf{Dataset} & \textbf{Year} & \textbf{Hands} & \textbf{Camera setup} & \textbf{Sensors} & \textbf{Body} & \textbf{Contact} & \textbf{Recordings} & \textbf{Hours} \\
\midrule
\endfirsthead
\multicolumn{9}{@{}l}{\textit{Table \thetable\ (continued)}}\\
\toprule
\textbf{Dataset} & \textbf{Year} & \textbf{Hands} & \textbf{Camera setup} & \textbf{Sensors} & \textbf{Body} & \textbf{Contact} & \textbf{Recordings} & \textbf{Hours} \\
\midrule
\endhead
\addlinespace[1pt]
\mmComparisonGroup{9}{Handheld grippers}
FastUMI \cite{tblfastumi2024} & 2024 & S & W & Trk. & \ding{55} & -- & 10K+ & -- \\
\rowcolor{papergray!60}
ManiWAV \cite{tblmaniwav2024} & 2024 & S & W & Contact mic. & \ding{55} & -- & 1,014$^{\dagger}$ & -- \\
UMI \cite{sec4chi2024umi} & 2024 & S/B & W & IMU & \ding{55} & -- & 2,493$^{\dagger}$ & -- \\
\rowcolor{papergray!60}
Data Scaling Laws \cite{appALinScaling2025} & 2025 & S & W & IMU & \ding{55} & -- & 40K+ & -- \\
Touch in the Wild \cite{tbltouchinthewild2025} & 2025 & S & W & -- & \ding{55} & Tac. & 2.7K+ & -- \\
\rowcolor{papergray!60}
Crobotia iUMI \cite{tblcrobotiaiumi2026} & 2026 & B & W & IMU, audio & \ding{55} & -- & 104,634 & 1,306.8 \\
FastUMI-100K \cite{tblfastumi100k2025} & 2026 & S/B & W & Trk. & \ding{55} & -- & 100K+ & 600 \\
\rowcolor{papergray!60}
FreeTacMan \cite{new25arxiv250601941} & 2026 & S & W & MoCap & \ding{55} & Tac. & 10K+ & -- \\
GenRobot RealOmin \cite{tblgenrobotrealomin2026} & 2026 & B & W & IMU & \ding{55} & Tac. & 5M+ clips & 13,000+ \\
\rowcolor{papergray!60}
HandUMI \cite{tblhandumi2026} & 2026 & B & W+X$^{*}$ & Trk. & \ding{55} & -- & 562 & -- \\
HiFi-UMI (full) \cite{new25arxiv260725895} & 2026 & B & E+W & IMU & \ding{55} & -- & 4.32M+ & 20,000+ \\
\rowcolor{papergray!60}
HuMI \cite{sec4nai2026humi} & 2026 & B & W & Trk. & \ding{51} & -- & 750$^{\dagger}$ & -- \\
SenseXperience UMI \cite{tblsensexperienceumi2026} & 2026 & B & E+W & -- & \ding{55} & -- & 1,051 & -- \\
\rowcolor{papergray!60}
TacVerse \cite{tbltacverse2026} & 2026 & B & E$^{*}$+W & Trk. & \ding{55} & Tac. & 75K+ & 1,400+ \\
UMI Firm/Gentle \cite{appAUMIFirm2026} & 2026 & S & W+X & -- & \ding{55} & Tac. & 175 & -- \\
\rowcolor{papergray!60}
UMI-FT \cite{appAChoiUMIFT2026} & 2026 & S & W & ARKit & \ding{55} & F/T & 1,305$^{\dagger}$ & -- \\
UMI-Live \cite{tblumilive2026} & 2026 & B & W & LiDAR, IMU & \ding{55} & -- & 3,255 & $\sim$39.7 \\
\rowcolor{papergray!60}
ViTaMIn OXT \cite{tblvitamin2025} & 2026 & S & W & IMU & \ding{55} & Tac. & 747 & -- \\
\addlinespace[1pt]
\mmComparisonGroup{9}{Hand tracking}
FPHA \cite{tblfpha2018} & 2018 & S & E & Trk. & \ding{55} & -- & 1,175 & -- \\
\rowcolor{papergray!60}
OakInk-Image \cite{tbloakink2022} & 2022 & S & X & MoCap & \ding{55} & -- & 792 clips & -- \\
ARCTIC \cite{sec4fan2023arctic} & 2023 & B & E+X & MoCap & \ding{51} & -- & 339 & -- \\
\rowcolor{papergray!60}
HoloAssist \cite{tblholoassist2023} & 2023 & B & E & IMU, Eye & \ding{55} & -- & 2,221 sess. & 166 \\
DexCap \cite{appAWangDexCap2024} & 2024 & B & C/X & Glv., Trk. & \ding{51}$^{*}$ & -- & 787$^{\dagger}$ & 3.5$^{\dagger}$ \\
\rowcolor{papergray!60}
OakInk 2 \cite{sec4oakink22024} & 2024 & B & E+X & MoCap & \ding{51} & -- & 627 & -- \\
TACO \cite{tbltaco2024} & 2024 & B & E$^{*}$+X & MoCap & \ding{55} & -- & 2,317 seq. & -- \\
\rowcolor{papergray!60}
DexUMI \cite{tbldexumi2025} & 2025 & S & W & Exo., ARKit & \ding{55} & Tac. & 1,792$^{\dagger}$ & -- \\
DexWild \cite{new25arxiv250507813} & 2025 & S/B & P & Glv., Trk. & \ding{55} & -- & 9,290 & -- \\
\rowcolor{papergray!60}
HOT3D \cite{new25arxiv241119167} & 2025 & B & E & MoCap, Eye$^{*}$ & \ding{55} & -- & 425 rec. & $\sim$13.9 \\
EgoDex \cite{sec4hoque2025egodex} & 2026 & B & E & Trk. & \ding{51} & -- & 338,000 & 829 \\
\rowcolor{papergray!60}
EgoEMG \cite{tblegoemg2026} & 2026 & B & E+X & MoCap, IMU, EMG & \ding{55} & -- & 81 sess. & 25.92 \\
HumanCOIN \cite{tblhumancoin2026} & 2026 & B & H+W$^{*}$ & {\fontsize{5.2}{6.2}\selectfont Trk., Glv., EMG, EEG, Eye$^{*}$} & \ding{55} & -- & -- & 12,500 \\
\addlinespace[1pt]
\mmComparisonGroup{9}{Whole-body tracking}
GRAB \cite{tblgrab2020} & 2020 & S/B & -- & MoCap & \ding{51} & -- & 1,334 & -- \\
\rowcolor{papergray!60}
CHAIRS \cite{appAJiangChairs2023} & 2023 & B & X & MoCap, IMU, Glv. & \ding{51} & -- & 1,390 & 17.3 \\
OMOMO \cite{tblomomo2023} & 2023 & B & -- & MoCap & \ding{51} & -- & -- & $\sim$10 \\
\rowcolor{papergray!60}
HIMO \cite{tblhimo2024} & 2024 & B & X & MoCap, Glv. & \ding{51} & -- & 3,376 & 9.44 \\
TRUMANS \cite{tbltrumans2024} & 2024 & -- & -- & MoCap & \ding{51} & -- & -- & 15+ \\
\rowcolor{papergray!60}
CORE4D-Real \cite{tblcore4d2025} & 2025 & B & E+X & MoCap, IMU, Glv. & \ding{51} & -- & 1K & -- \\
HUMOTO \cite{tblhumoto2025} & 2025 & B & X & IMU, Glv. & \ding{51} & -- & 735 & 2.2 \\
\rowcolor{papergray!60}
ParaHome \cite{sec4kim2025parahome} & 2025 & B & X & IMU, Glv. & \ding{51} & -- & 207 & 8.1 \\
Awaken-Human (full) \cite{sec4engineai2026awakenhi} & 2026 & B & E & Trk. & \ding{51} & -- & $\sim$17.02M & $\sim$50,000 \\
\rowcolor{papergray!60}
BONES-SEED \cite{tblbonesseed2026} & 2026 & -- & -- & MoCap & \ding{51} & -- & 142,220$^{m}$ & $\sim$288$^{m}$ \\
EgoExplorer \cite{tblegoexplorer2026} & 2026 & B & E & Trk., Glv. & \ding{51} & Tac. & 2,715 & 100 \\
\rowcolor{papergray!60}
EgoHTR \cite{new25arxiv260713472} & 2026 & -- & E+X$^{*}$ & MoCap, IMU & \ding{51} & -- & 55 seq. & 1.37 \\
HiPHI \cite{tblhiphi2026} & 2026 & -- & -- & MoCap & \ding{51} & -- & -- & 617.5$^{m}$ \\
\rowcolor{papergray!60}
NymeriaPlus \cite{tblnymeriaplus2026} & 2026 & -- & E+W+X & IMU, Eye & \ding{51} & -- & 1,083 seq. & -- \\
PULSE \cite{tblpulse2026} & 2026 & B & E$^{*}$ & MoCap, IMU, EMG, Eye & \ding{51} & Pr.$^{*}$ & 337 & $\sim$9.6 \\
\rowcolor{papergray!60}
RoboMoCap \cite{new25arxiv261110994} & 2026 & S/B & E+W+X & MoCap, IMU & \ding{51} & -- & -- & 200+ \\
\bottomrule
\addlinespace[2pt]
\multicolumn{9}{@{}p{\linewidth}@{}}{%
\raggedright\fontsize{6.5}{7.5}\selectfont\setlength{\parskip}{1pt}
\textsf{\textbf{Key}}\quad \ding{51} available, \ding{55} absent, -- not reported, $^{*}$ partial coverage, $^{\dagger}$ sum of parts, $\sim$ approximate value, $^{m}$ includes mirrored copies.\par
\textsf{\textbf{Terms}}\quad S = one hand or tool, B = both, S/B = mixed. H/C/W/P = head/chest/wrist or tool/palm. E/X = egocentric/exocentric view. MoCap = motion capture, Trk. = tracker, Glv. = glove, Exo. = exoskeleton, Eye = gaze. Body covers torso, pelvis or leg motion. Contact lists tactile (Tac.), pressure (Pr.) or force/torque (F/T) measurements, excluding inferred contact.\par
\textsf{\textbf{Units}}\quad sess. = sessions, seq. = sequences, rec. = recordings.\par
\textsf{\textbf{Scope}}\quad Year follows the cited publication or release. Counts use source units. Totals can exceed public subsets. HumanCOIN sensor coverage varies by tier. CORE4D-Real excludes synthetic sequences. HOT3D duration is converted from minutes. Video-based supervision appears in Tab.~\ref{tab:mm-datasets}.\par
}\\
\end{longtable}
\endgroup

\subsection{Human Video Datasets}
\label{app:human_video}

Egocentric videos capture hand–object interactions from the demonstrator’s perspective, while external views provide broader coverage of body motion and the surrounding environment. Multi-view recordings combine these complementary perspectives. The available annotations range from semantic descriptions of activities to geometric representations of hands and objects, with some datasets further providing contact labels, gaze measurements, or three-dimensional hand trajectories.

\begingroup
\mmComparisonStyle
\setlength{\LTpre}{5pt}
\setlength{\LTpost}{3pt}
\setlength{\LTleft}{0pt}
\setlength{\LTright}{0pt}
\fontsize{6.8}{8}\selectfont
\setlength{\tabcolsep}{1.2pt}
\setlength{\extrarowheight}{0.8pt}
\setlength{\mmPanelWidth}{\dimexpr\linewidth-20\tabcolsep\relax}
\newsavebox{\mmVideoNotes}
\begin{lrbox}{\mmVideoNotes}\begin{minipage}{\linewidth}%
\raggedright\fontsize{6.5}{7.5}\selectfont\setlength{\parskip}{1pt}
\textsf{\textbf{Key}}\quad \ding{51} available, \ding{55} absent, -- not reported, $^{*}$ partial coverage, $\sim$ approximate value, $^{v}$ video hours summed across concurrent views.\par
\textsf{\textbf{Terms}}\quad Sem. = semantic labels or text, Geo. = boxes, masks, keypoints or poses, C. = contact labels. Hand denotes time-indexed 3D hand poses, Depth denotes depth maps or framewise point clouds, and Gaze denotes gaze samples. E/X/O = egocentric/exocentric/overhead. H/S/W/Rig = head/static/wrist/egocentric rig. Digits indicate camera counts. (+W) marks optional wrist views. Var. denotes variable setups.\par
\textsf{\textbf{Units}}\quad act. = action segments, int. = interactions, st. = steps, cl. = clips, seq. = sequences, tk. = takes, ep. = episodes, fr. = frames.\par
\textsf{\textbf{Scope}}\quad Entries emphasize visual supervision. Auxiliary sensing may be available. Year follows the cited publication or release. Hours follow the cited version and may sum concurrent views, as in Ego-Exo4D v2 (221.26 egocentric hours). MECCANO duration is rounded from reported video lengths.\par
\end{minipage}\end{lrbox}
\begin{longtable}{@{}>{\raggedright\arraybackslash}p{0.22\mmPanelWidth}>{\centering\arraybackslash}p{0.05\mmPanelWidth}>{\raggedright\arraybackslash}p{0.08\mmPanelWidth}>{\raggedright\arraybackslash}p{0.09\mmPanelWidth}>{\centering\arraybackslash}p{0.05\mmPanelWidth}>{\centering\arraybackslash}p{0.05\mmPanelWidth}>{\raggedright\arraybackslash}p{0.13\mmPanelWidth}>{\centering\arraybackslash}p{0.05\mmPanelWidth}>{\raggedleft\arraybackslash}p{0.075\mmPanelWidth}>{\raggedleft\arraybackslash}p{0.115\mmPanelWidth}>{\raggedleft\arraybackslash}p{0.09\mmPanelWidth}@{}}
\caption{%
\textbf{Human video datasets relevant to mobile manipulation.}
The table compares 34 datasets in terms of camera viewpoints,
recording setups, and available supervision for learning from
human demonstrations. For each dataset, we summarize the
availability of depth information, gaze data, and 3D hand poses,
along with semantic, geometric, and contact annotations.
The last three columns report the number of videos,
dataset-specific sample counts, and cumulative video duration
in hours, where available. Sample counts retain the units
reported by the original sources and may therefore differ
across datasets.}
\label{tab:mm-datasets}\\
\toprule
\textbf{Dataset} & \textbf{Year} & \textbf{View} & \textbf{Camera setup} & \textbf{Depth} & \textbf{Gaze} & \textbf{Annotation} & \textbf{Hand} & \textbf{Videos} & \textbf{Count} & \textbf{Hours} \\
\midrule
\endfirsthead
\multicolumn{11}{@{}l}{\textit{Table \thetable\ (continued)}}\\
\toprule
\textbf{Dataset} & \textbf{Year} & \textbf{View} & \textbf{Camera setup} & \textbf{Depth} & \textbf{Gaze} & \textbf{Annotation} & \textbf{Hand} & \textbf{Videos} & \textbf{Count} & \textbf{Hours} \\
\midrule
\endhead
HowTo100M \cite{tblhowto100m2019} & 2019 & Mixed & Var. & \ding{55} & \ding{55} & Sem. & \ding{55} & 1.221M & 136.6M cl. & 134,472 \\
\rowcolor{papergray!60}
HO-\allowbreak{}3D v2 \cite{tblho3dv22020} & 2020 & X & S1 or S5 & \ding{51} & \ding{55} & Geo. & \ding{51} & -- & 68 seq. & -- \\
DexYCB \cite{tbldexycb2021} & 2021 & X & S8 & \ding{51} & \ding{55} & Sem., Geo. & \ding{51} & -- & 1,000 seq. & -- \\
IKEA ASM \cite{tblikeaasm2021} & 2021 & X & S3 & \ding{51} & \ding{55} & Sem., Geo. & \ding{55} & 1,113 & 16,764 act. & $\sim$35.27 \\
\rowcolor{papergray!60}
Assembly\allowbreak{}101 \cite{sec4sener2022assembly101} & 2022 & E+X & H4+S8 & \ding{55} & \ding{55} & Sem., Geo. & \ding{51} & 4,321 & 1,013,523 act. & 513 \\
BEHAVE \cite{tblbehave2022} & 2022 & X & S4 & \ding{51} & \ding{55} & Geo., C. & \ding{55} & -- & 321 seq. & -- \\
\rowcolor{papergray!60}
Ego4D v1 \cite{sec4grauman2022ego4d} & 2022 & E & H & \ding{55} & \ding{51}$^{*}$ & Sem., Geo., C. & \ding{55} & 9,645 & -- & 3,670 \\
EPIC-\allowbreak{}KITCHENS-\allowbreak{}100 \cite{sec4damen2018epickitchens} & 2022 & E & H & \ding{55} & \ding{55} & Sem., Geo., C. & \ding{55} & 700 & 89,977 act. & 100 \\
\rowcolor{papergray!60}
HOI4D \cite{sec4liu2022hoi4d} & 2022 & E & H2 & \ding{51} & \ding{55} & Sem., Geo. & \ding{51} & -- & 4,000 seq. & -- \\
InterCap \cite{tblintercap2022} & 2022 & X & S6 & \ding{51} & \ding{55} & Geo., C. & \ding{51} & -- & 223 seq. & -- \\
\rowcolor{papergray!60}
ATTACH \cite{tblattach2023} & 2023 & X & S3 & \ding{51} & \ding{55} & Sem., Geo. & \ding{55} & 378 & 95.2K act. & 51.6 \\
HODome \cite{tblhodome2023} & 2023 & X & S76 & \ding{55} & \ding{55} & Geo. & \ding{51} & -- & 274 seq. & -- \\
\rowcolor{papergray!60}
MECCANO \cite{tblmeccanoMultimodal2023} & 2023 & E & H & \ding{51} & \ding{51} & Sem., Geo., C. & \ding{55} & 20 & 8,857 act. & $\sim$7 \\
Captain\allowbreak{}Cook4D \cite{tblcaptaincook4d2024} & 2024 & E & H2 & \ding{51}$^{*}$ & \ding{55} & Sem., Geo. & \ding{51}$^{*}$ & 384 & 5.3K st. & 94.5 \\
\rowcolor{papergray!60}
Ego-Exo4D v2 \cite{egoexo4dv2release} & 2024 & E+X & H+S & \ding{55} & \ding{51}$^{*}$ & Sem., Geo. & \ding{51}$^{*}$ & -- & 5,035 tk. & 1,286.3$^{v}$ \\
ENIGMA-\allowbreak{}51 \cite{tblenigma512024} & 2024 & E & H & \ding{55} & \ding{55} & Sem., Geo., C. & \ding{55} & 51 & 14,036 int. & 22 \\
\rowcolor{papergray!60}
IndustReal \cite{tblindustreal2024} & 2024 & E & H & \ding{51} & \ding{51} & Sem., Geo. & \ding{55} & 84 & 9,273 act. & 5.8 \\
Egocentric-100K \cite{tblegocentric100k2025} & 2025 & E & H & \ding{55} & \ding{55} & -- & \ding{55} & -- & 2,010,759 cl. & 100,405 \\
\rowcolor{papergray!60}
HD-\allowbreak{}EPIC \cite{tblhdepic2025} & 2025 & E & H & \ding{55} & \ding{51} & Sem., Geo. & \ding{55} & 156 & 59,454 act. & 41.3 \\
HO-\allowbreak{}Cap \cite{tblhocap2025} & 2025 & E+X & H1+S8 & \ding{51} & \ding{55} & Sem., Geo. & \ding{51} & 64 & -- & -- \\
\rowcolor{papergray!60}
TASTE-Rob \cite{tbltasterob2025} & 2025 & E & S & \ding{55} & \ding{55} & Sem. & \ding{55} & 100,856 & -- & -- \\
EgoLive \cite{tblegolive2026} & 2026 & E & H2 & \ding{51} & \ding{55} & Sem., Geo. & \ding{51} & -- & 65,866 ep. & 1,680 \\
\rowcolor{papergray!60}
EgoSuite-Open100K \cite{tblegosuiteopen100k2026} & 2026 & E & H(+W) & \ding{55} & \ding{55} & Sem., Geo. & \ding{51}$^{*}$ & -- & -- & 10,000 \\
EgoSurgHands \cite{tblegosurghands2026} & 2026 & E & H & \ding{55} & \ding{51} & Geo. & \ding{51} & 68 & 32,646 fr. & -- \\
\rowcolor{papergray!60}
EgoVerse \cite{tblegoverse2026} & 2026 & E & H & \ding{51}$^{*}$ & \ding{55} & Sem., Geo. & \ding{51} & -- & $\sim$80K ep. & 4,003 \\
Gen-HumanEgo \cite{tblgenhumanego2026} & 2026 & E & Rig6 & \ding{51} & \ding{55} & Sem., Geo. & \ding{51} & -- & 44,632 ep. & 1,847.7 \\
\rowcolor{papergray!60}
HubEgo-100K \cite{tblhubego100k2026} & 2026 & E & H & \ding{55} & \ding{55} & Sem. & \ding{55} & -- & 216,372 ep. & 30,120 \\
Human-1M-100K \cite{tblhuman1m100k2026} & 2026 & E & H(+W) & \ding{55} & \ding{55} & Sem., Geo. & \ding{51} & -- & -- & 100,000 \\
\rowcolor{papergray!60}
HumanNet Ego \cite{tblhumannetego2026} & 2026 & E & Var. & -- & -- & -- & -- & -- & -- & $\sim$200,000 \\
Open-AoE \cite{new25arxiv260714183} & 2026 & E & Phone & \ding{55} & \ding{55} & Sem., Geo. & \ding{51} & -- & -- & $\sim$2,000 \\
\rowcolor{papergray!60}
RekaDaily-10k \cite{tblrekadaily10k2026} & 2026 & E & H/held & \ding{55} & \ding{55} & Sem. & \ding{55} & -- & 6,373,064 cl. & 10,200 \\
RoboCap-10k \cite{tblrobocap10k2026} & 2026 & E & H6 & \ding{55} & \ding{55} & Sem., Geo. & \ding{51} & -- & 1,378,462 ep. & 10,008 \\
\rowcolor{papergray!60}
ZEGO Core \cite{tblzegocore2026} & 2026 & E/O & Var. & \ding{55} & \ding{55} & Sem., Geo. & \ding{55} & 686,914 & 5,117,314 cl. & 39,400.16 \\
{\fontsize{6}{7}\selectfont Gen-HumanWholeBody \cite{tblgenhumanwholebody2026}} & 2026 & E & Rig6 & \ding{55} & \ding{55} & Sem., Geo., C. & \ding{51} & -- & 15,943 ep. & 600 \\
\bottomrule
\addlinespace[2pt]
\multicolumn{11}{@{}p{\linewidth}@{}}{\usebox{\mmVideoNotes}}\\
\end{longtable}
\endgroup

\subsection{Simulation Datasets}
\label{app:simulation}

Simulated demonstrations are generated through a variety of processes, including human teleoperation, motion planning, and policy rollouts. Some approaches expand existing demonstrations by adapting trajectories to new scene configurations or combining them with planned motions. Across these generation methods, observations range from rendered images and proprioceptive signals to explicit robot and object states, while annotations vary from task descriptions to intermediate goals and execution outcomes.

\begingroup
\ifdefined\mmComparisonStyle\mmComparisonStyle\fi
\setlength{\LTpre}{5pt}
\setlength{\LTpost}{3pt}
\setlength{\LTleft}{0pt}
\setlength{\LTright}{0pt}
\linespread{1}\selectfont
\begingroup
\fontsize{6.8}{8}\selectfont
\setlength{\tabcolsep}{1.3pt}
\setlength{\mmPanelWidth}{\dimexpr\linewidth-14\tabcolsep\relax}
\setlength{\extrarowheight}{0.5pt}
\renewcommand{\arraystretch}{1.05}
\begin{longtable}{@{}
>{\raggedright\arraybackslash}p{0.23\mmPanelWidth}
>{\centering\arraybackslash}p{0.045\mmPanelWidth}
>{\centering\arraybackslash}p{0.06\mmPanelWidth}
>{\raggedright\arraybackslash}p{0.18\mmPanelWidth}
>{\raggedright\arraybackslash}p{0.175\mmPanelWidth}
>{\raggedright\arraybackslash}p{0.16\mmPanelWidth}
>{\raggedleft\arraybackslash}p{0.082\mmPanelWidth}
>{\raggedleft\arraybackslash}p{0.068\mmPanelWidth}
@{}}
\caption{%
\textbf{Simulation datasets for mobile manipulation.}
The 45 entries are grouped by robot platform. Each row describes
a dataset or a subset and summarizes which tasks it covers,
what observations and annotations are available, and how the
actions were generated. The last two columns report trajectory
counts and cumulative duration in hours, where available.}
\label{tab:mm-sim}\\
\toprule
\textbf{Dataset} & \textbf{Year} &
\textbf{Tasks} & \textbf{Obs.} &
\textbf{Action source} & \textbf{Labels} &
\textbf{Traj.} & \textbf{Hours} \\
\midrule
\endfirsthead
\multicolumn{8}{@{}l}{\textit{Table \thetable\ (continued)}}\\
\toprule
\textbf{Dataset} & \textbf{Year} &
\textbf{Tasks} & \textbf{Obs.} &
\textbf{Action source} & \textbf{Labels} &
\textbf{Traj.} & \textbf{Hours} \\
\midrule
\endhead
\mmComparisonGroup{8}{Wheeled and planar-base mobile manipulators}
ManiSkill \cite{tblsim210714483} & 2021 & 4 & RGB-D, PC, state & RL & Task/obj. IDs & $\sim$36K & -- \\
\rowcolor{papergray!60}
ManiSkill2 \cite{tblsim230204659}$^{b}$ & 2023 & 20$^{f}$ & RGB-D, PC, state & Plan.+MPC+RL & Task/obj. IDs & 30K+ & -- \\
MimicGen \cite{sec4mandlekar2023mimicgen}$^{b}$ & 2023 & 16 & Img., sim. state & Demo adapt. & Subtask signals & 50K & -- \\
\rowcolor{papergray!60}
RoboCasa \cite{tblsim240602523,sec5nasiriany2026robocasa365} & 2024 & 30 & RGB, prop. & Teleop.+MimicGen & Task text & 100K+ & -- \\
LAMBDA \cite{sec5jaafar2024lambda} & 2025 & 1$^{f}$ & RGB-D, masks, pose & Keyboard teleop. & Task text & 521 & -- \\
\rowcolor{papergray!60}
M$^{3}$Bench \cite{sec5zhang2025m3bench} & 2025 & 2$^{f}$ & Img., geo., state & Traj. opt. & Language & 30K & -- \\
MobileH2R \cite{tblsim250104595} & 2025 & 1$^{f}$ & Body/hand/obj. PC & Motion planning & Handover goal & 100K & -- \\
\rowcolor{papergray!60}
RoboBenchMart \cite{tblsim251110276} & 2025 & 5 & MV RGB, state & Motion planning & Task text & 2,976 & -- \\
AutoMoMa \cite{tblsim260412565,AutoMoMaData26} & 2026 & 5 & Robot/obj. state & Whole-body opt. & Success & 500K & -- \\
\rowcolor{papergray!60}
BEHAVIOR 2026 \cite{tblsimbehavior2026} & 2026 & 100 & RGB-D, prop. & Teleop. & Skill labels & 20,000 & 1,950 \\
EBench \cite{sec5gao2026ebench}$^{b}$ & 2026 & 26 & MV RGB, prop. & Teleop. + planning & Task text & 6,600 & 91.4 \\
\rowcolor{papergray!60}
Genie Sim 3.0 \cite{sec6yin2026geniesim} & 2026 & 200+ & Img., sim. state & Teleop. + planning & Language & -- & 10K+ \\
MIKASA-Robo-MMM \cite{sec5volovikov2026mikasarobommm} & 2026 & 6 & H+W RGB, prop. & Motion planning & Task text & 6,000 & $\sim$147 \\
\rowcolor{papergray!60}
MobileManiDataset \cite{sec5wang2026mobilemanibench} & 2026 & 100+ & RGB-D, sim. state & RL & Language, masks & 300K & -- \\
MolmoBot-Data \cite{new25arxiv260316861}$^{b}$ & 2026 & 8$^{p}$ & RGB, prop. & Expert planner & Visibility & 1.7M & 5,704 \\
\rowcolor{papergray!60}
MoMaGen \cite{new25arxiv251018316} & 2026 & 4 & H+W RGB, prop. & Demo adapt.+plan. & Subtask goals & -- & -- \\
PAMM \cite{sec5song2026pamm,PAMMData26} & 2026 & 1$^{f}$ & MV RGB, prop. & Autopilot+AI/human & Task text, preference & 2,284 & $\sim$159.4 \\
\rowcolor{papergray!60}
RoboCasa-Long \cite{ch3ref19,RCLongData26} & 2026 & 3 & MV img., state & -- & Action/obj. phases & 600$^{\dagger}$ & $\sim$39.0 \\
RoboCasa-Mem \cite{sec5chen2026robocasamem} & 2026 & 9 & MV RGB, state & Plan.+base ctrl. & Task text, success & 1,800 & -- \\
\rowcolor{papergray!60}
RoboCasa365 \cite{sec5nasiriany2026robocasa365}$^{b}$ & 2026 & 316 & MV RGB, prop. & Teleop.+MimicGen & Task text & 500K+ & 2,227$^{\dagger}$ \\
SimAction \cite{sec4baik2026simvla} & 2026 & 35 & Images, state & Skill scripts+plan. & Task text & $\sim$200K & 2,778 \\
\rowcolor{papergray!60}
SimDeploy \cite{sec4baik2026simvla} & 2026 & -- & Visual obs. & Policy rollouts & Policy actions & 22K & 460 \\
WANDA \cite{guo2026wanda,WANDAData26} & 2026 & 5 & H+W RGB, prop. & Demo adapt. & Task text, goals & 16,922 & $\sim$248 \\
\mmComparisonGroup{8}{Humanoids (including floating-base variants)}
BiGym \cite{new25arxiv240707788} & 2025 & 40 & H+W RGB-D, prop. & VR teleop. & Reward, task IDs & 2,000$^{\dagger}$ & -- \\
\rowcolor{papergray!60}
DexMimicGen \cite{tblsim241024185} & 2025 & 3 & Images, state & Demo adapt. & Task IDs & 3,000$^{\dagger}$ & -- \\
Isaac Lab Arena \cite{tblsimisaaclabarena2025} & 2025 & 1 & Images, state & Isaac Lab Mimic & Task text & 50 & -- \\
\rowcolor{papergray!60}
BiGym 2.0 \cite{sec5zhang2026bigym2} & 2026 & 20 & MV RGB, state & VR teleop. & Reward, discount & 1,200 & -- \\
FetchMan (bowl) \cite{ch3v2ref192} & 2026 & 1$^{f}$ & H+W RGB, prop. & Scripted controller & Bowl grasp & 150K & $\sim$650 \\
\rowcolor{papergray!60}
FetchMan (multi-object) \cite{ch3v2ref192} & 2026 & 1$^{f}$ & H+W RGB, prop. & Scripted controller & Object name & 350K & -- \\
G1 Factory \cite{tblsimg1factory2026} & 2026 & 9 & E RGB, state & VR teleop. & Task text & 900 & $\sim$2.22 \\
\rowcolor{papergray!60}
HUMANO \cite{sec5fu2026humano} & 2026 & 100 & E RGB, state & VR teleop.+aug. & Task text & 35K & -- \\
Humanoid World \cite{sec5zuo2026humanoidworld,HumWorldData26} & 2026 & 22 & MV img., prop. & Generated prog. & Task IDs & 2,200 & $\sim$12.9 \\
\rowcolor{papergray!60}
HumanoidArena \cite{sec5wang2026humanoidarena} & 2026 & 7 & E RGB, state & VR teleop. & Task text, IDs & 1,400 & -- \\
HumanoidDojo \cite{sec5guo2026humanoiddojo} & 2026 & 44 & E RGB, state & VR teleop. & Task IDs/stages & 2,200$^{\dagger}$ & -- \\
\rowcolor{papergray!60}
HumanoidMimicGen \cite{tblsim260527724} & 2026 & 9 & E RGB, prop. & Whole-body planning & Task IDs & 9,000$^{\dagger}$ & -- \\
HuScale \cite{tblsim261136260} & 2026 & 6 & Images, state & Skill plans+track. & Task text & 12,000 & -- \\
\rowcolor{papergray!60}
LEGS \cite{tblsim260601458} & 2026 & 3 & E RGB, prop. & Motion primitives & Task text & 600$^{\dagger}$ & -- \\
LocoMan \cite{sec5zhu2026locoman} & 2026 & 121 & E RGB, sim. state & MoCap+VR teleop. & Task text, IDs & 14,510 & 42.37 \\
\rowcolor{papergray!60}
LocoManiLab \cite{sec5wang2026locomanilab} & 2026 & 234 & E RGB, prop. & VR teleop. & Task text & 14,160 & 51.5 \\
NVIDIA GRAIL \cite{tblsim260605160} & 2026 & 4$^{f}$ & Robot/obj. motion & Video retarget+track & Inferred contact & 20K+ & -- \\
\rowcolor{papergray!60}
OASIS \cite{tblsim260608548} & 2026 & 4 & MV img., prop. & VR teleop. & Task text & 200$^{\dagger}$ & -- \\
SIMPLE (rendered) \cite{sec5wei2026simple} & 2026 & 16 & E RGB, robot state & VR teleop.+plan. & Task text & 6,000 & -- \\
\rowcolor{papergray!60}
SuperSONIC \cite{sec5luo2026supersonic} & 2026 & 3$^{f}$ & H+W RGB, prop. & Motion adapt.+plan. & Task text, targets & 3,347,559 & 8,827.9 \\
Zero-HLM \cite{sec5yang2026zerohlm} & 2026 & 3 & E RGB, state & Demo adapt.+track & Task stages & 4,800 & -- \\
\mmComparisonGroup{8}{Mixed (wheeled and bipedal)}
RoboHome \cite{tblsim261137700} & 2026 & 6 & MV render, obj. state & Video-guided prog. & Task predicates & 60K+ & $\sim$750 \\
\bottomrule
\end{longtable}
\endgroup
\par\smallskip
\noindent\begin{minipage}{\linewidth}
\raggedright
\fontsize{6.5}{7.5}\selectfont
\setlength{\parskip}{1pt}
\textsf{\textbf{Key}}\quad -- not reported, $^{\dagger}$ sum of parts, $\sim$ approximate value, $^{b}$ broader-scope total, $^{f}$ task families, $^{p}$ task--robot pairs.\par
\textsf{\textbf{Terms}}\quad PC = point clouds, MV = multi-view, E = egocentric, H+W = head and wrist cameras, prop. = proprioception, Img. = images, obj. = object, adapt. = adaptation, aug. = augmentation, plan. = planning.\par
\textsf{\textbf{Units}}\quad Traj. = trajectories (motion sequences for GRAIL).\par
\textsf{\textbf{Scope}}\quad Year follows the cited publication or release. Observations include replay outputs. BiGym stores actions and renders RGB-D on replay. Labels include derived targets and task specifications. Counts cover the cited simulation release or experimental subset, including fixed-base tasks for ManiSkill2. Counts cover tasks with documented trajectories. RoboCasa includes 25 atomic and five composite tasks. Humanoid World covers the released G1 subset. RoboCasa-Long, PAMM and Humanoid World durations follow released frame counts and recording rates. LocoMan uses the original motion corpus before visual augmentation.\par
\end{minipage}
\endgroup

\begingroup
\graphicspath{{Sections/}}
\section{Policy Action Spaces}
\label{app:policy-action-spaces}
Complementing Sec.~\ref{sec:mm-parameterization}, Tab.~\ref{tab:policy-action-space} breaks down the action interfaces of representative mobile manipulation systems by body part. It covers robot-specific commands, unified action schemas, and learned motion codes. Each row describes a configuration. Systems with multiple interfaces can appear in more than one group.
\par\begingroup\mmComparisonStyle
\noindent\begin{minipage}{\linewidth}
\captionsetup{hypcap=false}\captionof{table}{\textbf{Action interfaces for mobile manipulation.} Per-step dimensions by body part and representation. Colors indicate \colorbox[HTML]{C7DBFE}{joint space}, \colorbox[HTML]{C4F4DF}{task space}, \colorbox[HTML]{DDD6FE}{latent space}, and \colorbox[HTML]{E2E8F0}{other fields}. Bar length shows the dimension as a fraction of the reference maximum for each body part and representation, per side for bilateral actions. Gray fields are unscaled.}
\label{tab:policy-action-space}\par
\normalfont\rmfamily\fontsize{7}{8}\selectfont
\setlength{\unitlength}{\dimexpr\linewidth/560\relax}%
\newcommand{\Bfit}[2]{\adjustbox{max width=#1}{#2}}%
\definecolor{abp}{HTML}{DDD6FE}
\definecolor{abj}{HTML}{C7DBFE}\definecolor{abt}{HTML}{C4F4DF}\definecolor{abo}{HTML}{E2E8F0}
\def\BmaxJointArms{20}%
\def\BmaxJointBase{12}%
\def\BmaxJointHand{32}%
\def\BmaxJointHead{3}%
\def\BmaxJointTorso{6}%
\def\BmaxLatentBody{64}%
\def\BmaxLatentHand{64}%
\def\BmaxTaskArms{15}%
\def\BmaxTaskBase{9}%
\def\BmaxTaskHead{3}%
\def\BmaxTaskOther{5}%
\def\BmaxTaskTorso{9}%
\newcommand{\Bbar}[7]{\put(#1,-#2){{\color{#5}\rule{\dimexpr#3\unitlength*#6/#7\relax}{#4\unitlength}}}}%
\newcommand{\Bcell}[6]{\put(#1,-#2){\makebox(#3,#4)[#5]{\Bfit{\dimexpr#3\unitlength-2\unitlength\relax}{#6}}}}%
\begin{picture}(560,559.5)(0,-559.5)%
\Bbar{0}{1}{560}{1}{black}{1}{1}%
\Bcell{0}{15}{34}{14}{}{\sffamily\bfseries\fontsize{7.5}{8}\selectfont Type}%
\Bcell{35}{15}{145}{14}{l}{\sffamily\bfseries\fontsize{7.5}{8}\selectfont System}%
\Bcell{180}{15}{43}{14}{}{\sffamily\bfseries\fontsize{7.5}{8}\selectfont Dim. {\normalfont\fontsize{7}{8}\selectfont $d/D$}}%
\Bcell{223}{15}{47}{14}{}{\sffamily\bfseries\fontsize{7.5}{8}\selectfont Head\,/\,Neck}%
\Bcell{270}{15}{52}{14}{}{\sffamily\bfseries\fontsize{7.5}{8}\selectfont Arms}%
\Bcell{322}{15}{36}{14}{}{\sffamily\bfseries\fontsize{7.5}{8}\selectfont Torso}%
\Bcell{358}{15}{49}{14}{}{\sffamily\bfseries\fontsize{7.5}{8}\selectfont Base / Legs}%
\Bcell{407}{15}{65}{14}{}{\sffamily\bfseries\fontsize{7.5}{8}\selectfont Gripper / Hand}%
\Bcell{472}{15}{34}{14}{}{\sffamily\bfseries\fontsize{7.5}{8}\selectfont Other}%
\Bcell{506}{15}{54}{14}{}{\sffamily\bfseries\fontsize{7.5}{8}\selectfont Excluded from $d$}%
\Bbar{0}{15.55}{560}{0.55}{black}{1}{1}%
\Bbar{0}{29}{560}{13}{paperline!34}{1}{1}%
\Bcell{3}{29}{550}{13}{l}{\sffamily\bfseries\fontsize{7.5}{8}\selectfont Robot-Specific Action Spaces}%
\Bcell{35}{40.25}{145}{11.25}{l}{RynnBrain 1.1 (S1)~\cite{b260717977}}%
\Bcell{180}{40.25}{43}{11.25}{}{23}%
\Bbar{224}{39.25}{45}{9.25}{abj}{3}{\BmaxJointHead}%
\Bcell{223}{40.25}{47}{11.25}{}{3}%
\Bbar{271}{39.25}{50}{9.25}{abj}{7}{\BmaxJointArms}%
\Bcell{270}{40.25}{52}{11.25}{}{7$\times$2}%
\Bbar{323}{39.25}{34}{9.25}{abj}{4}{\BmaxJointTorso}%
\Bcell{322}{40.25}{36}{11.25}{}{4}%
\Bbar{408}{39.25}{63}{9.25}{abo}{1}{1}%
\Bcell{407}{40.25}{65}{11.25}{}{G 1$\times$2}%
\Bcell{35}{51.5}{145}{11.25}{l}{BSP~\cite{sec42zhang2026bsp}}%
\Bcell{180}{51.5}{43}{11.25}{}{43}%
\Bbar{271}{50.5}{50}{9.25}{abj}{7}{\BmaxJointArms}%
\Bcell{270}{51.5}{52}{11.25}{}{7$\times$2}%
\Bbar{323}{50.5}{34}{9.25}{abj}{3}{\BmaxJointTorso}%
\Bcell{322}{51.5}{36}{11.25}{}{3}%
\Bbar{359}{50.5}{47}{9.25}{abj}{12}{\BmaxJointBase}%
\Bcell{358}{51.5}{49}{11.25}{}{L 12}%
\Bbar{408}{50.5}{63}{9.25}{abj}{7}{\BmaxJointHand}%
\Bcell{407}{51.5}{65}{11.25}{}{H 7$\times$2}%
\Bcell{35}{62.75}{145}{11.25}{l}{RynnBrain 1.1 (Tianji)~\cite{b260717977}}%
\Bcell{180}{62.75}{43}{11.25}{}{54}%
\Bbar{271}{61.75}{50}{9.25}{abj}{7}{\BmaxJointArms}%
\Bcell{270}{62.75}{52}{11.25}{}{7$\times$2}%
\Bbar{408}{61.75}{63}{9.25}{abj}{20}{\BmaxJointHand}%
\Bcell{407}{62.75}{65}{11.25}{}{H 20$\times$2}%
\Bcell{35}{74}{145}{11.25}{l}{PrimeU~\cite{b260632009}}%
\Bcell{180}{74}{43}{11.25}{}{60}%
\Bbar{224}{73}{45}{9.25}{abj}{3}{\BmaxJointHead}%
\Bcell{223}{74}{47}{11.25}{}{3}%
\Bbar{271}{73}{50}{9.25}{abj}{7}{\BmaxJointArms}%
\Bcell{270}{74}{52}{11.25}{}{7$\times$2}%
\Bbar{323}{73}{34}{9.25}{abj}{3}{\BmaxJointTorso}%
\Bcell{322}{74}{36}{11.25}{}{3}%
\Bbar{408}{73}{63}{9.25}{abj}{20}{\BmaxJointHand}%
\Bcell{407}{74}{65}{11.25}{}{H 20$\times$2}%
\Bcell{0}{74}{34}{45}{}{Joint}%
\Bbar{0}{75.5}{560}{0.6}{black!48}{1}{1}%
\Bcell{35}{87.75}{145}{11.25}{l}{RT-1~\cite{sec4brohan2022rt1}}%
\Bcell{180}{87.75}{43}{11.25}{}{11}%
\Bbar{271}{86.75}{50}{9.25}{abt}{6}{\BmaxTaskArms}%
\Bcell{270}{87.75}{52}{11.25}{}{6}%
\Bbar{359}{86.75}{47}{9.25}{abt}{3}{\BmaxTaskBase}%
\Bcell{358}{87.75}{49}{11.25}{}{B 3}%
\Bbar{408}{86.75}{63}{9.25}{abo}{1}{1}%
\Bcell{407}{87.75}{65}{11.25}{}{G 1}%
\Bbar{473}{86.75}{32}{9.25}{abo}{1}{1}%
\Bcell{472}{87.75}{34}{11.25}{}{Mode 1}%
\Bcell{35}{99}{145}{11.25}{l}{Nav2Manip~\cite{liu2026nav2manip}}%
\Bcell{180}{99}{43}{11.25}{}{11}%
\Bbar{271}{98}{50}{9.25}{abt}{6}{\BmaxTaskArms}%
\Bcell{270}{99}{52}{11.25}{}{6}%
\Bbar{323}{98}{34}{9.25}{abt}{1}{\BmaxTaskTorso}%
\Bcell{322}{99}{36}{11.25}{}{1}%
\Bbar{359}{98}{47}{9.25}{abt}{3}{\BmaxTaskBase}%
\Bcell{358}{99}{49}{11.25}{}{B 3}%
\Bbar{408}{98}{63}{9.25}{abo}{1}{1}%
\Bcell{407}{99}{65}{11.25}{}{G 1}%
\Bcell{35}{110.25}{145}{11.25}{l}{PI Human-to-Robot~\cite{abH2R}}%
\Bcell{180}{110.25}{43}{11.25}{}{16}%
\Bbar{271}{109.25}{50}{9.25}{abt}{6}{\BmaxTaskArms}%
\Bcell{270}{110.25}{52}{11.25}{}{6$\times$2}%
\Bbar{359}{109.25}{47}{9.25}{abt}{2}{\BmaxTaskBase}%
\Bcell{358}{110.25}{49}{11.25}{}{B 2}%
\Bbar{408}{109.25}{63}{9.25}{abo}{1}{1}%
\Bcell{407}{110.25}{65}{11.25}{}{G 1$\times$2}%
\Bcell{35}{121.5}{145}{11.25}{l}{WEVO~\cite{b261125251}}%
\Bcell{180}{121.5}{43}{11.25}{}{18}%
\Bbar{271}{120.5}{50}{9.25}{abt}{6}{\BmaxTaskArms}%
\Bcell{270}{121.5}{52}{11.25}{}{6$\times$2}%
\Bbar{323}{120.5}{34}{9.25}{abt}{1}{\BmaxTaskTorso}%
\Bcell{322}{121.5}{36}{11.25}{}{1}%
\Bbar{359}{120.5}{47}{9.25}{abt}{3}{\BmaxTaskBase}%
\Bcell{358}{121.5}{49}{11.25}{}{B 3}%
\Bbar{408}{120.5}{63}{9.25}{abo}{1}{1}%
\Bcell{407}{121.5}{65}{11.25}{}{G 1$\times$2}%
\Bcell{35}{132.75}{145}{11.25}{l}{HoMMI~\cite{xu2026hommi}}%
\Bcell{180}{132.75}{43}{11.25}{}{23}%
\Bbar{224}{131.75}{45}{9.25}{abt}{3}{\BmaxTaskHead}%
\Bcell{223}{132.75}{47}{11.25}{}{3}%
\Bbar{271}{131.75}{50}{9.25}{abt}{9}{\BmaxTaskArms}%
\Bcell{270}{132.75}{52}{11.25}{}{9$\times$2}%
\Bbar{408}{131.75}{63}{9.25}{abo}{1}{1}%
\Bcell{407}{132.75}{65}{11.25}{}{G 1$\times$2}%
\Bcell{35}{144}{145}{11.25}{l}{EgoLoAF~\cite{b261132260}}%
\Bcell{180}{144}{43}{11.25}{}{29}%
\Bbar{271}{143}{50}{9.25}{abt}{9}{\BmaxTaskArms}%
\Bcell{270}{144}{52}{11.25}{}{9$\times$2}%
\Bbar{323}{143}{34}{9.25}{abt}{9}{\BmaxTaskTorso}%
\Bcell{322}{144}{36}{11.25}{}{9}%
\Bbar{408}{143}{63}{9.25}{abo}{1}{1}%
\Bcell{407}{144}{65}{11.25}{}{G 1$\times$2}%
\Bcell{0}{144}{34}{67.5}{}{Task}%
\Bbar{0}{145.5}{560}{0.6}{black!48}{1}{1}%
\Bcell{35}{157.75}{145}{11.25}{l}{SG-VLA~\cite{tu2026sgvla}}%
\Bcell{180}{157.75}{43}{11.25}{}{13}%
\Bbar{271}{156.75}{50}{9.25}{abj}{7}{\BmaxJointArms}%
\Bcell{270}{157.75}{52}{11.25}{}{7}%
\Bbar{323}{156.75}{34}{9.25}{abt}{1}{\BmaxTaskTorso}%
\Bcell{322}{157.75}{36}{11.25}{}{1}%
\Bbar{359}{156.75}{47}{9.25}{abt}{3}{\BmaxTaskBase}%
\Bcell{358}{157.75}{49}{11.25}{}{B 3}%
\Bbar{408}{156.75}{63}{9.25}{abo}{1}{1}%
\Bcell{407}{157.75}{65}{11.25}{}{G 2}%
\Bcell{35}{169}{145}{11.25}{l}{Mobile ALOHA~\cite{fu2025mobilealoha}}%
\Bcell{180}{169}{43}{11.25}{}{16}%
\Bbar{271}{168}{50}{9.25}{abj}{6}{\BmaxJointArms}%
\Bcell{270}{169}{52}{11.25}{}{6$\times$2}%
\Bbar{359}{168}{47}{9.25}{abt}{2}{\BmaxTaskBase}%
\Bcell{358}{169}{49}{11.25}{}{B 2}%
\Bbar{408}{168}{63}{9.25}{abo}{1}{1}%
\Bcell{407}{169}{65}{11.25}{}{G 1$\times$2}%
\Bcell{35}{180.25}{145}{11.25}{l}{$\pi_0$~\cite{black2025pi0}\,/\,PanoVLA~\cite{sec4yang2026panovla}}%
\Bcell{180}{180.25}{43}{11.25}{}{17}%
\Bbar{271}{179.25}{50}{9.25}{abj}{6}{\BmaxJointArms}%
\Bcell{270}{180.25}{52}{11.25}{}{6$\times$2}%
\Bbar{359}{179.25}{47}{9.25}{abt}{3}{\BmaxTaskBase}%
\Bcell{358}{180.25}{49}{11.25}{}{B 3}%
\Bbar{408}{179.25}{63}{9.25}{abo}{1}{1}%
\Bcell{407}{180.25}{65}{11.25}{}{G 1$\times$2}%
\Bcell{35}{191.5}{145}{11.25}{l}{EMMA~\cite{ch3ref18}}%
\Bcell{180}{191.5}{43}{11.25}{}{17}%
\Bbar{271}{190.5}{50}{9.25}{abj}{6}{\BmaxJointArms}%
\Bcell{270}{191.5}{52}{11.25}{}{6$\times$2}%
\Bbar{359}{190.5}{47}{9.25}{abt}{3}{\BmaxTaskBase}%
\Bcell{358}{191.5}{49}{11.25}{}{B 3}%
\Bbar{408}{190.5}{63}{9.25}{abo}{1}{1}%
\Bcell{407}{191.5}{65}{11.25}{}{G 1$\times$2}%
\Bcell{506}{191.5}{54}{11.25}{}{\fontsize{6}{7}\selectfont Phase 1}%
\Bcell{35}{202.75}{145}{11.25}{l}{$\pi_{0.5}$~\cite{pi2025pi05}}%
\Bcell{180}{202.75}{43}{11.25}{}{18}%
\Bbar{271}{201.75}{50}{9.25}{abj}{6}{\BmaxJointArms}%
\Bcell{270}{202.75}{52}{11.25}{}{6$\times$2}%
\Bbar{323}{201.75}{34}{9.25}{abj}{1}{\BmaxJointTorso}%
\Bcell{322}{202.75}{36}{11.25}{}{1}%
\Bbar{359}{201.75}{47}{9.25}{abt}{3}{\BmaxTaskBase}%
\Bcell{358}{202.75}{49}{11.25}{}{B 3}%
\Bbar{408}{201.75}{63}{9.25}{abo}{1}{1}%
\Bcell{407}{202.75}{65}{11.25}{}{G 1$\times$2}%
\put(0,11.25){\begin{picture}(0,0)%
\Bcell{35}{225.25}{145}{11.25}{l}{MobileRUA~\cite{song2026mobilerua}}%
\Bcell{180}{225.25}{43}{11.25}{}{27}%
\Bbar{271}{224.25}{50}{9.25}{abj}{8}{\BmaxJointArms}%
\Bcell{270}{225.25}{52}{11.25}{}{8$\times$2}%
\Bbar{323}{224.25}{34}{9.25}{abj}{4}{\BmaxJointTorso}%
\Bcell{322}{225.25}{36}{11.25}{}{4}%
\Bbar{359}{224.25}{47}{9.25}{abt}{3}{\BmaxTaskBase}%
\Bcell{358}{225.25}{49}{11.25}{}{B 3}%
\Bbar{408}{224.25}{63}{9.25}{abo}{1}{1}%
\Bcell{407}{225.25}{65}{11.25}{}{G 2$\times$2}%
\Bcell{35}{236.5}{145}{11.25}{l}{HAF-VLA~\cite{b261026584}}%
\Bcell{180}{236.5}{43}{11.25}{}{26\,/\,32}%
\Bbar{224}{235.5}{45}{9.25}{abj}{2}{\BmaxJointHead}%
\Bcell{223}{236.5}{47}{11.25}{}{\fontsize{6}{7}\selectfont 2 (1 used)}%
\Bbar{271}{235.5}{50}{9.25}{abj}{7}{\BmaxJointArms}%
\Bcell{270}{236.5}{52}{11.25}{}{7$\times$2}%
\Bbar{323}{235.5}{34}{9.25}{abt}{4}{\BmaxTaskTorso}%
\Bcell{322}{236.5}{36}{11.25}{}{4}%
\Bbar{359}{235.5}{47}{9.25}{abt}{3}{\BmaxTaskBase}%
\Bcell{358}{236.5}{49}{11.25}{}{B 3}%
\Bbar{408}{235.5}{63}{9.25}{abo}{1}{1}%
\Bcell{407}{236.5}{65}{11.25}{}{G 1$\times$2}%
\Bbar{473}{235.5}{32}{9.25}{abo}{1}{1}%
\Bcell{472}{236.5}{34}{11.25}{}{Mode 1}%
\Bcell{506}{236.5}{54}{11.25}{}{\fontsize{6}{7}\selectfont Padding 6}%
\Bcell{35}{247.75}{145}{11.25}{l}{OpenHLM~\cite{b260622174}}%
\Bcell{180}{247.75}{43}{11.25}{}{34}%
\Bbar{271}{246.75}{50}{9.25}{abj}{7}{\BmaxJointArms}%
\Bcell{270}{247.75}{52}{11.25}{}{7$\times$2}%
\Bbar{323}{246.75}{34}{9.25}{abj}{3}{\BmaxJointTorso}%
\Bcell{322}{247.75}{36}{11.25}{}{3}%
\Bbar{359}{246.75}{47}{9.25}{abj}{12}{\BmaxJointBase}%
\Bcell{358}{247.75}{49}{11.25}{}{L 12}%
\Bbar{408}{246.75}{63}{9.25}{abo}{1}{1}%
\Bcell{407}{247.75}{65}{11.25}{}{G 1$\times$2}%
\Bbar{473}{246.75}{32}{9.25}{abt}{3}{\BmaxTaskOther}%
\Bcell{472}{247.75}{34}{11.25}{}{$\omega_{\mathrm{root}}$ 3}%
\Bcell{35}{259}{145}{11.25}{l}{$\Psi_0$~\cite{wei2026psi0}}%
\Bcell{180}{259}{43}{11.25}{}{36}%
\Bbar{271}{258}{50}{9.25}{abj}{7}{\BmaxJointArms}%
\Bcell{270}{259}{52}{11.25}{}{7$\times$2}%
\Bbar{323}{258}{34}{9.25}{abt}{4}{\BmaxTaskTorso}%
\Bcell{322}{259}{36}{11.25}{}{4}%
\Bbar{359}{258}{47}{9.25}{abt}{4}{\BmaxTaskBase}%
\Bcell{358}{259}{49}{11.25}{}{B 4}%
\Bbar{408}{258}{63}{9.25}{abj}{7}{\BmaxJointHand}%
\Bcell{407}{259}{65}{11.25}{}{H 7$\times$2}%
\Bcell{35}{270.25}{145}{11.25}{l}{Xiaomi-Robotics-1~\cite{sec4xiaomi2026robotics1,abXconfig}}%
\Bcell{180}{270.25}{43}{11.25}{}{\href{https://github.com/XiaomiRobotics/Xiaomi-Robotics-1/blob/0dd7aef8dc87296246aae812a1f59ccb708e5546/eval_robocasa365/entry.py}{\textcolor{black}{12\,/\,60}}}%
\Bbar{271}{269.25}{50}{9.25}{abt}{6}{\BmaxTaskArms}%
\Bcell{270}{270.25}{52}{11.25}{}{6}%
\Bbar{323}{269.25}{34}{9.25}{abj}{1}{\BmaxJointTorso}%
\Bcell{322}{270.25}{36}{11.25}{}{1}%
\Bbar{359}{269.25}{47}{9.25}{abt}{3}{\BmaxTaskBase}%
\Bcell{358}{270.25}{49}{11.25}{}{B 3}%
\Bbar{408}{269.25}{63}{9.25}{abo}{1}{1}%
\Bcell{407}{270.25}{65}{11.25}{}{G 1}%
\Bbar{473}{269.25}{32}{9.25}{abo}{1}{1}%
\Bcell{472}{270.25}{34}{11.25}{}{Mode 1}%
\Bcell{506}{270.25}{54}{11.25}{}{\fontsize{6}{7}\selectfont Padding 48}%
\Bcell{35}{281.5}{145}{11.25}{l}{RLDX-1.1~\cite{sec42rldx2026rc365}}%
\Bcell{180}{281.5}{43}{11.25}{}{\href{https://github.com/RLWRLD/RLDX-1/blob/021f77618318b96eab3a7de2665a2e7813a1dfca/rldx/configs/data/robocasa365_config.py}{\textcolor{black}{12\,/\,64}}}%
\Bbar{271}{280.5}{50}{9.25}{abt}{6}{\BmaxTaskArms}%
\Bcell{270}{281.5}{52}{11.25}{}{6}%
\Bbar{323}{280.5}{34}{9.25}{abj}{1}{\BmaxJointTorso}%
\Bcell{322}{281.5}{36}{11.25}{}{1}%
\Bbar{359}{280.5}{47}{9.25}{abt}{3}{\BmaxTaskBase}%
\Bcell{358}{281.5}{49}{11.25}{}{\href{https://github.com/ARISE-Initiative/robosuite/blob/5ce6643f3092639d08f7b0f90ed1c6a84f50552c/robosuite/controllers/config/robots/default_pandaomron.json}{\textcolor{black}{B 3}}}%
\Bbar{408}{280.5}{63}{9.25}{abo}{1}{1}%
\Bcell{407}{281.5}{65}{11.25}{}{G 1}%
\Bbar{473}{280.5}{32}{9.25}{abo}{1}{1}%
\Bcell{472}{281.5}{34}{11.25}{}{Mode 1}%
\Bcell{506}{281.5}{54}{11.25}{}{\fontsize{6}{7}\selectfont Padding 52}%
\Bcell{35}{292.75}{145}{11.25}{l}{Holo-M~\cite{sec4holom2026}}%
\Bcell{180}{292.75}{43}{11.25}{}{48\,/\,96}%
\Bbar{271}{291.75}{50}{9.25}{abj}{7}{\BmaxJointArms}%
\Bcell{270}{292.75}{52}{11.25}{}{7$\times$2}%
\Bbar{323}{291.75}{34}{9.25}{abj}{3}{\BmaxJointTorso}%
\Bcell{322}{292.75}{36}{11.25}{}{3}%
\Bbar{359}{291.75}{47}{9.25}{abj}{12}{\BmaxJointBase}%
\Bcell{358}{292.75}{49}{11.25}{}{L 12}%
\Bbar{408}{291.75}{63}{9.25}{abj}{7}{\BmaxJointHand}%
\Bcell{407}{292.75}{65}{11.25}{}{H 7$\times$2}%
\Bbar{473}{291.75}{32}{9.25}{abt}{5}{\BmaxTaskOther}%
\Bcell{472}{292.75}{34}{11.25}{}{Kin. 5}%
\Bcell{506}{292.75}{54}{11.25}{}{\fontsize{6}{7}\selectfont Aux. EEF 48}%
\Bcell{35}{304}{145}{11.25}{l}{WB-WAM~\cite{ch3v2ref169}}%
\Bcell{180}{304}{43}{11.25}{}{72\,/\,96}%
\Bbar{271}{303}{50}{9.25}{abj}{7}{\BmaxJointArms}%
\Bcell{270}{304}{52}{11.25}{}{7$\times$2}%
\Bbar{323}{303}{34}{9.25}{abj}{3}{\BmaxJointTorso}%
\Bcell{322}{304}{36}{11.25}{}{3}%
\Bbar{359}{303}{47}{9.25}{abj}{12}{\BmaxJointBase}%
\Bcell{358}{304}{49}{11.25}{}{L 12}%
\Bbar{408}{303}{63}{9.25}{abj}{20}{\BmaxJointHand}%
\Bcell{407}{304}{65}{11.25}{}{H 20$\times$2}%
\Bbar{473}{303}{32}{9.25}{abt}{3}{\BmaxTaskOther}%
\Bcell{472}{304}{34}{11.25}{}{Root 3}%
\Bcell{506}{304}{54}{11.25}{}{\fontsize{6}{7}\selectfont Reserved 24}%
\Bcell{35}{315.25}{145}{11.25}{l}{GR00T N1.7~\cite{nvidia2026gr00tn17g1}}%
\Bcell{180}{315.25}{43}{11.25}{}{35\,/\,132}%
\Bbar{271}{314.25}{50}{9.25}{abj}{7}{\BmaxJointArms}%
\Bcell{270}{315.25}{52}{11.25}{}{7$\times$2}%
\Bbar{323}{314.25}{16}{9.25}{abj}{3}{\BmaxJointTorso}%
\Bcell{322}{315.25}{18}{11.25}{}{3}%
\Bbar{341}{314.25}{16}{9.25}{abt}{1}{\BmaxTaskTorso}%
\Bcell{340}{315.25}{18}{11.25}{}{1}%
\Bbar{359}{314.25}{47}{9.25}{abt}{3}{\BmaxTaskBase}%
\Bcell{358}{315.25}{49}{11.25}{}{B 3}%
\Bbar{408}{314.25}{63}{9.25}{abj}{7}{\BmaxJointHand}%
\Bcell{407}{315.25}{65}{11.25}{}{H 7$\times$2}%
\Bcell{506}{315.25}{54}{11.25}{}{\fontsize{6}{7}\selectfont Padding 97}%
\Bcell{0}{315.25}{34}{157.5}{}{Mixed}%
\Bbar{0}{329.75}{560}{13}{paperline!34}{1}{1}%
\Bcell{3}{329.75}{550}{13}{l}{\sffamily\bfseries\fontsize{7.5}{8}\selectfont Unified Action Spaces}%
\Bcell{35}{341}{145}{11.25}{l}{VLAct~\cite{abVLAct}}%
\Bcell{180}{341}{43}{11.25}{}{20}%
\Bbar{271}{340}{24}{9.25}{abj}{6}{\BmaxJointArms}%
\Bcell{270}{341}{26}{11.25}{}{6$\times$2}%
\Bbar{297}{340}{24}{9.25}{abt}{6}{\BmaxTaskArms}%
\Bcell{296}{341}{26}{11.25}{}{6}%
\Bbar{408}{340}{63}{9.25}{abo}{1}{1}%
\Bcell{407}{341}{65}{11.25}{}{G 1$\times$2}%
\Bcell{35}{352.25}{145}{11.25}{l}{WALL-OSS-0.5~\cite{yu2026walloss05}}%
\Bcell{180}{352.25}{43}{11.25}{}{26}%
\Bbar{224}{351.25}{45}{9.25}{abj}{2}{\BmaxJointHead}%
\Bcell{223}{352.25}{47}{11.25}{}{2}%
\Bbar{271}{351.25}{50}{9.25}{abt}{9}{\BmaxTaskArms}%
\Bcell{270}{352.25}{52}{11.25}{}{9$\times$2}%
\Bbar{323}{351.25}{34}{9.25}{abj}{1}{\BmaxJointTorso}%
\Bcell{322}{352.25}{36}{11.25}{}{1}%
\Bbar{359}{351.25}{47}{9.25}{abt}{3}{\BmaxTaskBase}%
\Bcell{358}{352.25}{49}{11.25}{}{B 3}%
\Bbar{408}{351.25}{63}{9.25}{abo}{1}{1}%
\Bcell{407}{352.25}{65}{11.25}{}{G 1$\times$2}%
\Bcell{35}{363.5}{145}{11.25}{l}{Galaxea G0.5~\cite{new25arxiv260811739}}%
\Bcell{180}{363.5}{43}{11.25}{}{27}%
\Bbar{271}{362.5}{50}{9.25}{abo}{1}{1}%
\Bcell{270}{363.5}{52}{11.25}{}{9$\times$2}%
\Bbar{323}{362.5}{83}{9.25}{abo}{1}{1}%
\Bcell{322}{363.5}{85}{11.25}{}{Shared 7}%
\Bbar{408}{362.5}{63}{9.25}{abo}{1}{1}%
\Bcell{407}{363.5}{65}{11.25}{}{G 1$\times$2}%
\Bcell{35}{374.75}{145}{11.25}{l}{EgoCraft~\cite{huang2026egocraft}}%
\Bcell{180}{374.75}{43}{11.25}{}{52}%
\Bbar{271}{373.75}{50}{9.25}{abt}{6}{\BmaxTaskArms}%
\Bcell{270}{374.75}{52}{11.25}{}{6$\times$2}%
\Bbar{408}{373.75}{63}{9.25}{abo}{1}{1}%
\Bcell{407}{374.75}{65}{11.25}{}{EEF 20$\times$2}%
\Bcell{35}{386}{145}{11.25}{l}{UnifoLM-WLA~\cite{unitree2026unifolmwla}}%
\Bcell{180}{386}{43}{11.25}{}{\href{https://github.com/unitreerobotics/unifolm-wla/blob/0a1aa87be8f775c7883fcd27216e3666ac18a8c5/docs/robot_action_state_processing_en.md}{\textcolor{black}{54}}}%
\Bbar{271}{385}{50}{9.25}{abt}{6}{\BmaxTaskArms}%
\Bcell{270}{386}{52}{11.25}{}{6$\times$2}%
\Bbar{323}{385}{16}{9.25}{abj}{6}{\BmaxJointTorso}%
\Bcell{322}{386}{18}{11.25}{}{6}%
\Bbar{341}{385}{16}{9.25}{abt}{1}{\BmaxTaskTorso}%
\Bcell{340}{386}{18}{11.25}{}{1}%
\Bbar{359}{385}{22.5}{9.25}{abt}{9}{\BmaxTaskBase}%
\Bcell{358}{386}{24.5}{11.25}{}{B 9}%
\Bbar{383.5}{385}{22.5}{9.25}{abj}{12}{\BmaxJointBase}%
\Bcell{382.5}{386}{24.5}{11.25}{}{L 12}%
\Bbar{408}{385}{30.5}{9.25}{abo}{1}{1}%
\Bcell{407}{386}{32.5}{11.25}{}{G 1$\times$2}%
\Bbar{440.5}{385}{30.5}{9.25}{abj}{6}{\BmaxJointHand}%
\Bcell{439.5}{386}{32.5}{11.25}{}{H 6$\times$2}%
\Bcell{35}{397.25}{145}{11.25}{l}{LingBot-VLA 2.0~\cite{b260706403}}%
\Bcell{180}{397.25}{43}{11.25}{}{51\,/\,55}%
\Bbar{224}{396.25}{45}{9.25}{abj}{2}{\BmaxJointHead}%
\Bcell{223}{397.25}{47}{11.25}{}{2}%
\Bbar{271}{396.25}{24}{9.25}{abj}{7}{\BmaxJointArms}%
\Bcell{270}{397.25}{26}{11.25}{}{7$\times$2}%
\Bbar{297}{396.25}{24}{9.25}{abt}{7}{\BmaxTaskArms}%
\Bcell{296}{397.25}{26}{11.25}{}{7$\times$2}%
\Bbar{323}{396.25}{34}{9.25}{abj}{4}{\BmaxJointTorso}%
\Bcell{322}{397.25}{36}{11.25}{}{4}%
\Bbar{359}{396.25}{47}{9.25}{abt}{3}{\BmaxTaskBase}%
\Bcell{358}{397.25}{49}{11.25}{}{B 3}%
\Bbar{408}{396.25}{30.5}{9.25}{abo}{1}{1}%
\Bcell{407}{397.25}{32.5}{11.25}{}{G 1$\times$2}%
\Bbar{440.5}{396.25}{30.5}{9.25}{abj}{6}{\BmaxJointHand}%
\Bcell{439.5}{397.25}{32.5}{11.25}{}{H 6$\times$2}%
\Bcell{506}{397.25}{54}{11.25}{}{\fontsize{6}{7}\selectfont Reserved 4}%
\Bcell{35}{408.5}{145}{11.25}{l}{Qwen-RobotManip~\cite{new25arxiv260617846}}%
\Bcell{180}{408.5}{43}{11.25}{}{58\,/\,80}%
\Bbar{271}{407.5}{24}{9.25}{abj}{7}{\BmaxJointArms}%
\Bcell{270}{408.5}{26}{11.25}{}{7$\times$2}%
\Bbar{297}{407.5}{24}{9.25}{abt}{9}{\BmaxTaskArms}%
\Bcell{296}{408.5}{26}{11.25}{}{9$\times$2}%
\Bbar{408}{407.5}{30.5}{9.25}{abo}{1}{1}%
\Bcell{407}{408.5}{32.5}{11.25}{}{G 1$\times$2}%
\Bbar{440.5}{407.5}{30.5}{9.25}{abj}{12}{\BmaxJointHand}%
\Bcell{439.5}{408.5}{32.5}{11.25}{}{H 12$\times$2}%
\Bcell{506}{408.5}{54}{11.25}{}{\fontsize{6}{7}\selectfont Reserved 22}%
\Bcell{35}{419.75}{145}{11.25}{l}{RynnBrain 1.1~\cite{b260717977}}%
\Bcell{180}{419.75}{43}{11.25}{}{81}%
\Bbar{224}{418.75}{45}{9.25}{abj}{3}{\BmaxJointHead}%
\Bcell{223}{419.75}{47}{11.25}{}{3}%
\Bbar{271}{418.75}{24}{9.25}{abj}{7}{\BmaxJointArms}%
\Bcell{270}{419.75}{26}{11.25}{}{7$\times$2}%
\Bbar{297}{418.75}{24}{9.25}{abt}{9}{\BmaxTaskArms}%
\Bcell{296}{419.75}{26}{11.25}{}{9$\times$2}%
\Bbar{323}{418.75}{34}{9.25}{abj}{4}{\BmaxJointTorso}%
\Bcell{322}{419.75}{36}{11.25}{}{4}%
\Bbar{408}{418.75}{30.5}{9.25}{abo}{1}{1}%
\Bcell{407}{419.75}{32.5}{11.25}{}{G 1$\times$2}%
\Bbar{440.5}{418.75}{30.5}{9.25}{abj}{20}{\BmaxJointHand}%
\Bcell{439.5}{419.75}{32.5}{11.25}{}{H 20$\times$2}%
\Bcell{35}{431}{145}{11.25}{l}{UniDex~\cite{abUniDex}}%
\Bcell{180}{431}{43}{11.25}{}{82}%
\Bbar{271}{430}{50}{9.25}{abt}{9}{\BmaxTaskArms}%
\Bcell{270}{431}{52}{11.25}{}{9$\times$2}%
\Bbar{408}{430}{63}{9.25}{abj}{32}{\BmaxJointHand}%
\Bcell{407}{431}{65}{11.25}{}{H 32$\times$2}%
\Bcell{35}{442.25}{145}{11.25}{l}{RDT-1B~\cite{sec42liu2025rdt}}%
\Bcell{180}{442.25}{43}{11.25}{}{\href{https://github.com/thu-ml/RoboticsDiffusionTransformer/blob/c15486674f6e6bc4599642c4f6f15e03ddd3d23c/configs/state_vec.py}{\textcolor{black}{93\,/\,128}}}%
\Bbar{271}{441.25}{24}{9.25}{abj}{20}{\BmaxJointArms}%
\Bcell{270}{442.25}{26}{11.25}{}{20$\times$2}%
\Bbar{297}{441.25}{24}{9.25}{abt}{15}{\BmaxTaskArms}%
\Bcell{296}{442.25}{26}{11.25}{}{15$\times$2}%
\Bbar{359}{441.25}{47}{9.25}{abt}{3}{\BmaxTaskBase}%
\Bcell{358}{442.25}{49}{11.25}{}{B 3}%
\Bbar{408}{441.25}{63}{9.25}{abj}{10}{\BmaxJointHand}%
\Bcell{407}{442.25}{65}{11.25}{}{G 10$\times$2}%
\Bcell{506}{442.25}{54}{11.25}{}{\fontsize{6}{7}\selectfont Reserved 35}%
\Bcell{35}{453.5}{145}{11.25}{l}{Being-H0.5~\cite{b260112993}}%
\Bcell{180}{453.5}{43}{11.25}{}{\href{https://github.com/BeingBeyond/Being-H/blob/0d5a73631a0d53914705d214e0c173d607925e9c/Being-H05/docs/unified_action_space.md}{\textcolor{black}{50\,/\,200}}}%
\Bbar{224}{452.5}{45}{9.25}{abj}{2}{\BmaxJointHead}%
\Bcell{223}{453.5}{47}{11.25}{}{2}%
\Bbar{271}{452.5}{24}{9.25}{abj}{7}{\BmaxJointArms}%
\Bcell{270}{453.5}{26}{11.25}{}{7$\times$2}%
\Bbar{297}{452.5}{24}{9.25}{abt}{6}{\BmaxTaskArms}%
\Bcell{296}{453.5}{26}{11.25}{}{6$\times$2}%
\Bbar{323}{452.5}{34}{9.25}{abj}{3}{\BmaxJointTorso}%
\Bcell{322}{453.5}{36}{11.25}{}{3}%
\Bbar{359}{452.5}{47}{9.25}{abt}{4}{\BmaxTaskBase}%
\Bcell{358}{453.5}{49}{11.25}{}{B 4}%
\Bbar{408}{452.5}{30.5}{9.25}{abo}{1}{1}%
\Bcell{407}{453.5}{32.5}{11.25}{}{G 1$\times$2}%
\Bbar{440.5}{452.5}{30.5}{9.25}{abj}{6}{\BmaxJointHand}%
\Bcell{439.5}{453.5}{32.5}{11.25}{}{H 6$\times$2}%
\Bbar{473}{452.5}{32}{9.25}{abo}{1}{1}%
\Bcell{472}{453.5}{34}{11.25}{}{Mode 1}%
\Bcell{506}{453.5}{54}{11.25}{}{\fontsize{6}{7}\selectfont 150 slots}%
\Bcell{35}{464.75}{145}{11.25}{l}{Kairos3.2~\cite{you2026kairos32}}%
\Bcell{180}{464.75}{43}{11.25}{}{114\,/\,256}%
\Bbar{224}{463.75}{45}{9.25}{abj}{2}{\BmaxJointHead}%
\Bcell{223}{464.75}{47}{11.25}{}{2}%
\Bbar{271}{463.75}{24}{9.25}{abj}{7}{\BmaxJointArms}%
\Bcell{270}{464.75}{26}{11.25}{}{7$\times$2}%
\Bbar{297}{463.75}{24}{9.25}{abt}{9}{\BmaxTaskArms}%
\Bcell{296}{464.75}{26}{11.25}{}{9$\times$2}%
\Bbar{323}{463.75}{16}{9.25}{abj}{5}{\BmaxJointTorso}%
\Bcell{322}{464.75}{18}{11.25}{}{5}%
\Bbar{341}{463.75}{16}{9.25}{abo}{1}{1}%
\Bcell{340}{464.75}{18}{11.25}{}{6}%
\Bbar{359}{463.75}{22.5}{9.25}{abt}{7}{\BmaxTaskBase}%
\Bcell{358}{464.75}{24.5}{11.25}{}{B 7}%
\Bbar{383.5}{463.75}{22.5}{9.25}{abj}{12}{\BmaxJointBase}%
\Bcell{382.5}{464.75}{24.5}{11.25}{}{L 12}%
\Bbar{408}{463.75}{30.5}{9.25}{abo}{1}{1}%
\Bcell{407}{464.75}{32.5}{11.25}{}{G 1$\times$2}%
\Bbar{440.5}{463.75}{30.5}{9.25}{abj}{24}{\BmaxJointHand}%
\Bcell{439.5}{464.75}{32.5}{11.25}{}{H 24$\times$2}%
\Bcell{506}{464.75}{54}{11.25}{}{\fontsize{6}{7}\selectfont 142 slots}%
\Bcell{0}{464.75}{34}{135}{}{Unified}%
\Bbar{0}{479.25}{560}{13}{paperline!34}{1}{1}%
\Bcell{3}{479.25}{550}{13}{l}{\sffamily\bfseries\fontsize{7.5}{8}\selectfont Latent Action Spaces}%
\Bcell{35}{490.5}{145}{11.25}{l}{CoorDex~\cite{sec5li2026coordex}}%
\Bcell{180}{490.5}{43}{11.25}{}{28}%
\Bbar{271}{489.5}{135}{9.25}{abp}{16}{\BmaxLatentBody}%
\Bcell{270}{490.5}{137}{11.25}{}{16}%
\Bbar{408}{489.5}{63}{9.25}{abp}{12}{\BmaxLatentHand}%
\Bcell{407}{490.5}{65}{11.25}{}{R 12}%
\Bcell{35}{501.75}{145}{11.25}{l}{MotionWAM~\cite{encsyncmotionwam}}%
\Bcell{180}{501.75}{43}{11.25}{}{66}%
\Bbar{271}{500.75}{135}{9.25}{abp}{64}{\BmaxLatentBody}%
\Bcell{270}{501.75}{137}{11.25}{}{64}%
\Bbar{408}{500.75}{63}{9.25}{abo}{1}{1}%
\Bcell{407}{501.75}{65}{11.25}{}{G 1$\times$2}%
\Bcell{35}{513}{145}{11.25}{l}{$\omega$-0~\cite{sec4li2026omega0}\,/\,HuGe~\cite{b261034186}}%
\Bcell{180}{513}{43}{11.25}{}{66}%
\Bbar{271}{512}{135}{9.25}{abp}{64}{\BmaxLatentBody}%
\Bcell{270}{513}{137}{11.25}{}{64}%
\Bbar{408}{512}{63}{9.25}{abo}{1}{1}%
\Bcell{407}{513}{65}{11.25}{}{H 1$\times$2}%
\Bcell{35}{524.25}{145}{11.25}{l}{$\lambda_0$~\cite{sec4lambda02026}}%
\Bcell{180}{524.25}{43}{11.25}{}{76}%
\Bbar{271}{523.25}{135}{9.25}{abp}{64}{\BmaxLatentBody}%
\Bcell{270}{524.25}{137}{11.25}{}{64}%
\Bbar{408}{523.25}{63}{9.25}{abj}{6}{\BmaxJointHand}%
\Bcell{407}{524.25}{65}{11.25}{}{H 6$\times$2}%
\Bcell{35}{535.5}{145}{11.25}{l}{SONIC~\cite{ch3v15source2}\,/\,CHAMP~\cite{sec42han2026champ}}%
\Bcell{180}{535.5}{43}{11.25}{}{78}%
\Bbar{271}{534.5}{135}{9.25}{abp}{64}{\BmaxLatentBody}%
\Bcell{270}{535.5}{137}{11.25}{}{64}%
\Bbar{408}{534.5}{63}{9.25}{abj}{7}{\BmaxJointHand}%
\Bcell{407}{535.5}{65}{11.25}{}{H 7$\times$2}%
\Bcell{35}{546.75}{145}{11.25}{l}{$\Sigma_0$~\cite{guan2026sigma0}}%
\Bcell{180}{546.75}{43}{11.25}{}{78\,/\,80}%
\Bbar{271}{545.75}{135}{9.25}{abp}{64}{\BmaxLatentBody}%
\Bcell{270}{546.75}{137}{11.25}{}{64}%
\Bbar{408}{545.75}{63}{9.25}{abj}{7}{\BmaxJointHand}%
\Bcell{407}{546.75}{65}{11.25}{}{H 7$\times$2}%
\Bcell{506}{546.75}{54}{11.25}{}{\fontsize{6}{7}\selectfont Padding 2}%
\Bcell{35}{558}{145}{11.25}{l}{$\Psi_{0.1}$~\cite{b261206431}}%
\Bcell{180}{558}{43}{11.25}{}{80}%
\Bbar{224}{557}{45}{9.25}{abj}{2}{\BmaxJointHead}%
\Bcell{223}{558}{47}{11.25}{}{2}%
\Bbar{271}{557}{135}{9.25}{abp}{64}{\BmaxLatentBody}%
\Bcell{270}{558}{137}{11.25}{}{64}%
\Bbar{408}{557}{63}{9.25}{abj}{7}{\BmaxJointHand}%
\Bcell{407}{558}{65}{11.25}{}{H 7$\times$2}%
\Bcell{35}{569.25}{145}{11.25}{l}{VioLA~\cite{b261012435}}%
\Bcell{180}{569.25}{43}{11.25}{}{128}%
\Bbar{271}{568.25}{135}{9.25}{abp}{64}{\BmaxLatentBody}%
\Bcell{270}{569.25}{137}{11.25}{}{64}%
\Bbar{408}{568.25}{63}{9.25}{abp}{64}{\BmaxLatentHand}%
\Bcell{407}{569.25}{65}{11.25}{}{64}%
\Bcell{0}{569.25}{34}{90}{}{Latent}%
\Bbar{0}{570.25}{560}{1}{black}{1}{1}%
\end{picture}}\end{picture}\par\vspace{4pt}
\normalfont\rmfamily\fontsize{6}{7.3}\selectfont
\begin{tabularx}{\linewidth}{@{}l@{\hspace{6pt}}>{\raggedright\arraybackslash}X@{}}
{\sffamily\bfseries Notation} & B = base, L = legs, G = gripper, H = hand, R = right hand, EEF = end effector, Kin. = kinematics, Aux. = auxiliary. $\times$2 = bilateral.\\
{\sffamily\bfseries Platforms} & BSP and Holo-M use G1. $\pi_0$ uses Fibocom. MobileRUA uses R1 Pro v2, HAF-VLA uses TG2, and $\Psi_0$ uses G1/AMO. Xiaomi-Robotics-1 and RLDX-1.1 use RC365. GR00T N1.7 uses G1 simulation v0.2.\\ {\sffamily\bfseries Dimensions} & $d$ counts robot commands, robot-related schema slots, or pre-decoding policy outputs, respectively. $D$ denotes the full vector width when reported. Dimensions are not directly comparable across groups.\\
{\sffamily\bfseries Encoding} & For example, 7 joint coordinates per arm occupy $7/20=35\%$ of the joint-space arm scale. Bar lengths are comparable only within the same body part and representation.
\end{tabularx}
\end{minipage}\par\endgroup

\endgroup

\begingroup
\setlength{\LTpre}{5pt}
\setlength{\LTpost}{3pt}
\setlength{\LTleft}{\fill}
\setlength{\LTright}{\fill}
\setlength{\LTcapwidth}{\linewidth}
\setlength{\LTchunksize}{100}
\newcommand{\appGroupRule}{%
  \noalign{\nobreak\kern\aboverulesep
    \hrule height\lightrulewidth
    \penalty0\vskip\belowrulesep}}
\newcommand{\appBandRule}{%
  \noalign{\nobreak\kern\aboverulesep
    \hrule height\lightrulewidth
    \kern\belowrulesep\nobreak}}

\section{Benchmark Results and Sources}
\label{app:benchmark-results}

Tab.~\ref{tab:benchmark-results} identifies the method or team behind each point in Fig.~\ref{fig:benchmark-topn}.
For each of the seven settings discussed in Sec.~\ref{sec:comparative-results}, we list the five leading entries in descending order of task success rate (SR).
Bold values mark the highest reported SR for each group within a setting and correspond to the bars in Fig.~\ref{fig:benchmark-topn}.
Only settings~(a), (c), and~(g) include results for both agent-based and non-agent-based systems.
Each SR value links to the original result for the benchmark or task subset specified in the table.
Leaderboard results reflect the standings on \mbox{17 December 2026}.
For BEHAVIOR-1K 2026\textsuperscript{*}, we supplement
these results with the SRs for GPT-Ada (60.8\%) and
GPT-6.3 Astra (40.4\%) subsequently reported by
\href{https://openai.com/index/voyager/\#robotics}{OpenAI Voyager}
on \mbox{21 December 2026}.

\begingroup
\definecolor{bdagent}{HTML}{6E66F0}
\definecolor{bdvla}{HTML}{7AA7FC}
\definecolor{bdwam}{HTML}{F47551}
\definecolor{bdpolicy}{HTML}{F6C85F}
\definecolor{bdhybrid}{HTML}{5ED8A8}
\hypersetup{pdfborder={0 0 0}}
\newcommand{\benchScore}[2]{{\hypersetup{urlcolor=black}\href{#1}{#2}}}
\newcommand{\benchDot}[1]{\tikz[baseline=-0.49ex]{\fill[bd#1] (0,0) circle[radius=2.2pt];}\hspace{3.3pt}}
\newcommand{\benchBand}[4]{%
\rowcolor{IndustryBand}[0pt][0pt]\multicolumn{7}{@{}>{\centering\arraybackslash}p{\linewidth}@{}}{%
\rule[-3.2pt]{0pt}{12pt}\textbf{\textit{#1}}\enspace$\cdot$\enspace\textbf{#2}\enspace$\cdot$\enspace #3\enspace$\cdot$\enspace #4}\\*
\appBandRule}
\fontsize{7.5}{9.6}\selectfont
\renewcommand{\arraystretch}{1.09}
\setlength{\tabcolsep}{2pt}
\newlength{\benchWidth}
\setlength{\benchWidth}{\dimexpr\linewidth-12\tabcolsep\relax}
\begin{longtable}{@{}>{\centering\arraybackslash}p{0.058\benchWidth}
>{\raggedright\arraybackslash}p{0.203\benchWidth}
>{\raggedright\arraybackslash}p{0.184\benchWidth}
>{\raggedright\arraybackslash}p{0.158\benchWidth}
>{\centering\arraybackslash}p{0.077\benchWidth}
>{\raggedright\arraybackslash}p{0.205\benchWidth}
>{\centering\arraybackslash}p{0.115\benchWidth}@{}}
\caption{\textbf{Success rates and sources for the 35 entries in Fig.~\ref{fig:benchmark-topn}.}}
\label{tab:benchmark-results}\\
\toprule
\textbf{Rank} & \textbf{Method / Team} & \textbf{Family} & \textbf{Group} & \textbf{SR (\%)} & \textbf{Control Interface} & \textbf{Source} \\
\midrule
\endfirsthead
\multicolumn{7}{@{}l@{}}{\textit{Table \thetable\ (continued)}}\\
\toprule
\textbf{Rank} & \textbf{Method / Team} & \textbf{Family} & \textbf{Group} & \textbf{SR (\%)} & \textbf{Control Interface} & \textbf{Source} \\
\midrule
\endhead

\benchBand{(a)~Long-Horizon Planning}{BEHAVIOR-1K 2026\textsuperscript{*}}{100 tasks}{Full-task SR}
1 & GPT-Ada & \benchDot{agent}Agent & Agent-based & \benchScore{https://openai.com/index/voyager/\#robotics}{{\bfseries 60.8}}\phantom{0} & \multirow{5}{*}{\shortstack[l]{Robot action vectors\\[1pt]or action chunks}} & \multirow{5}{*}{\shortstack[c]{%
  \href{https://openai.com/index/voyager/\#robotics}{Voyager}\\[2pt]
  \href{https://huggingface.co/spaces/behavior-1k/2026-challenge-leaderboard}{Leaderboard}}} \\*
2 & The North Star & \benchDot{hybrid}Hybrid system & Agent-based & \benchScore{https://huggingface.co/spaces/behavior-1k/2026-challenge-leaderboard}{48.2}\phantom{0} &  &  \\*
3 & IF1001 & \benchDot{wam}WAM & Non-agent-based & \benchScore{https://huggingface.co/spaces/behavior-1k/2026-challenge-leaderboard}{{\bfseries 41.2}}\phantom{0} &  &  \\*
4 & GPT-6.3 Astra & \benchDot{agent}Agent & Agent-based & \benchScore{https://openai.com/index/voyager/\#robotics}{40.4}\phantom{0} &  &  \\*
5 & Cyber & \benchDot{wam}WAM & Non-agent-based & \benchScore{https://huggingface.co/spaces/behavior-1k/2026-challenge-leaderboard}{39.6}\phantom{0} &  &  \\
\appGroupRule

\benchBand{(b)~Active Perception}{RMMBench}{30 composite scenarios $\times$ 3 episodes, no BEV map}{Task SR (proxy)}
1 & GPT-6-Astra & \benchDot{agent}Agent & Agent-based & \benchScore{https://arxiv.org/html/2610.05414v2\#S4.T4}{{\bfseries 40.00}} & \multirow{5}{*}{Discrete skills} & \multirow{5}{*}{\href{https://arxiv.org/html/2610.05414v2\#S4.T4}{Tab.~4}} \\*
2 & Gemini-3-Flash & \benchDot{agent}Agent & Agent-based & \benchScore{https://arxiv.org/html/2610.05414v2\#S4.T4}{21.11} &  &  \\*
3 & Gemini-3-Pro & \benchDot{agent}Agent & Agent-based & \benchScore{https://arxiv.org/html/2610.05414v2\#S4.T4}{17.78} &  &  \\*
4 & Doubao-SEED-2.0-Pro & \benchDot{agent}Agent & Agent-based & \benchScore{https://arxiv.org/html/2610.05414v2\#S4.T4}{11.11} &  &  \\*
5 & Gemini-2.5-Pro & \benchDot{agent}Agent & Agent-based & \benchScore{https://arxiv.org/html/2610.05414v2\#S4.T4}{10.00} &  &  \\
\appGroupRule

\benchBand{(c)~Memory}{RoboCasa-Mem}{9 tasks $\times$ 50 held-out seeds}{Mean task SR}
1 & HMAP & \benchDot{hybrid}Hybrid system & Agent-based & \benchScore{https://sihhangchen.github.io/RoboCasa-Mem/\#results}{{\bfseries 24.2}}\phantom{0} & \multirow{5}{*}{13-D actions at 20 Hz} & \multirow{2}{*}{\href{https://sihhangchen.github.io/RoboCasa-Mem/\#results}{Project page}} \\*
2 & $\pi_{0.5}$ & \benchDot{vla}VLA & Non-agent-based & \benchScore{https://sihhangchen.github.io/RoboCasa-Mem/\#results}{{\bfseries 16.2}}\phantom{0} &  &  \\*
\noalign{\kern\cmidrulewidth\nobreak}
3 & DP & \benchDot{policy}Other learned policy & Non-agent-based & \benchScore{https://arxiv.org/html/2611.06475v1\#S5.T3}{2}\phantom{.00} &  & \multirow{3}{*}{\href{https://arxiv.org/html/2611.06475v1\#S5.T3}{Tab.~3}} \\*
3 & MemER-style & \benchDot{hybrid}Hybrid system & Agent-based & \benchScore{https://arxiv.org/html/2611.06475v1\#S5.T3}{2}\phantom{.00} &  &  \\*
5 & ACT & \benchDot{policy}Other learned policy & Non-agent-based & \benchScore{https://arxiv.org/html/2611.06475v1\#S5.T3}{0}\phantom{.00} &  &  \\
\appGroupRule

\benchBand{(d)~Fine Manipulation}{HumanoidDojo-Dex}{S01--S04, 20 episodes per task, no tactile feedback}{Mean task SR}
1 & XR-1 & \benchDot{vla}VLA & Non-agent-based & \benchScore{https://humanoiddojo.github.io/leaderboard/\#dex}{{\bfseries 31.3}}\phantom{0} & \multirow{5}{*}{\shortstack[l]{SONIC and Wuji\\[1pt]hand actions}} & \multirow{5}{*}{\href{https://humanoiddojo.github.io/leaderboard/\#dex}{Leaderboard}} \\*
2 & $\pi_{0.5}$ & \benchDot{vla}VLA & Non-agent-based & \benchScore{https://humanoiddojo.github.io/leaderboard/\#dex}{27.5}\phantom{0} &  &  \\*
3 & Fast-WAM & \benchDot{wam}WAM & Non-agent-based & \benchScore{https://humanoiddojo.github.io/leaderboard/\#dex}{22.5}\phantom{0} &  &  \\*
4 & $\Psi_{0}$ & \benchDot{vla}VLA & Non-agent-based & \benchScore{https://humanoiddojo.github.io/leaderboard/\#dex}{16.3}\phantom{0} &  &  \\*
5 & Xiaomi-Robotics-1 & \benchDot{vla}VLA & Non-agent-based & \benchScore{https://humanoiddojo.github.io/leaderboard/\#dex}{10.0}\phantom{0} &  &  \\
\appGroupRule

\benchBand{(e)~Whole-Body Coordination}{LocoMan}{Tasks 71--85, 20 configurations per task}{Mean task SR}
1 & WB-WAM & \benchDot{wam}WAM & Non-agent-based & \benchScore{https://zhutengjie.github.io/LocoMan_page/\#benchmark}{{\bfseries 55.67}} & \multirow{5}{*}{\shortstack[l]{SONIC tokens and\\[1pt]hand-closure commands}} & \multirow{5}{*}{\href{https://zhutengjie.github.io/LocoMan_page/\#benchmark}{Tab.~3}} \\*
2 & $\pi_{0.5}$ & \benchDot{vla}VLA & Non-agent-based & \benchScore{https://zhutengjie.github.io/LocoMan_page/\#benchmark}{40.00} &  &  \\*
3 & MotionWAM & \benchDot{wam}WAM & Non-agent-based & \benchScore{https://zhutengjie.github.io/LocoMan_page/\#benchmark}{34.67} &  &  \\*
4 & GR00T N1.7 & \benchDot{vla}VLA & Non-agent-based & \benchScore{https://zhutengjie.github.io/LocoMan_page/\#benchmark}{31.00} &  &  \\*
5 & OpenWAM & \benchDot{wam}WAM & Non-agent-based & \benchScore{https://zhutengjie.github.io/LocoMan_page/\#benchmark}{24.67} &  &  \\
\appGroupRule

\benchBand{(f)~Human--Robot Interaction}{Habitat 3.0 Social Rearrangement}{10 simulated partners, 3 training seeds}{Team SR}
1 & Plan-Pop3 & \benchDot{policy}Other learned policy & Non-agent-based & \benchScore{https://arxiv.org/pdf/2310.13724\#page=22}{{\bfseries 71.79}} & \multirow{5}{*}{Oracle skills} & \multirow{5}{*}{\href{https://arxiv.org/pdf/2310.13724\#page=22}{Tab.~3}} \\*
2 & Plan-Pop4 & \benchDot{policy}Other learned policy & Non-agent-based & \benchScore{https://arxiv.org/pdf/2310.13724\#page=22}{71.32} &  &  \\*
3 & Plan-Pop2 & \benchDot{policy}Other learned policy & Non-agent-based & \benchScore{https://arxiv.org/pdf/2310.13724\#page=22}{70.23} &  &  \\*
4 & Learn-Single & \benchDot{policy}Other learned policy & Non-agent-based & \benchScore{https://arxiv.org/pdf/2310.13724\#page=22}{50.94} &  &  \\*
5 & Plan-Pop1 & \benchDot{policy}Other learned policy & Non-agent-based & \benchScore{https://arxiv.org/pdf/2310.13724\#page=22}{50.44} &  &  \\
\appGroupRule

\benchBand{(g)~Generalization}{EBench Mix}{9 ranked systems, 26 tasks (19 mobile, 7 tabletop) $\times$ 5 episodes}{Mix SR}
1 & GPT-6-Astra (direct) & \benchDot{agent}Agent & Agent-based & \benchScore{https://arxiv.org/html/2610.35832v1\#A2.T4}{{\bfseries 46.2}}\phantom{0} & EEF and base waypoints & \multirow{5}{*}{\href{https://arxiv.org/html/2610.35832v1\#A2.T4}{Tab.~B.4}} \\*
\noalign{\kern\cmidrulewidth\nobreak}
2 & OpenWAM-$\alpha$ & \benchDot{wam}WAM & Non-agent-based & \benchScore{https://arxiv.org/html/2610.35832v1\#A2.T4}{{\bfseries 44.6}}\phantom{0} & \multirow{4}{*}{Policy actions} &  \\*
2 & InternW0-$\Delta$ & \benchDot{wam}WAM & Non-agent-based & \benchScore{https://arxiv.org/html/2610.35832v1\#A2.T4}{{\bfseries 44.6}}\phantom{0} &  &  \\*
4 & $\pi_{0.5}$ & \benchDot{vla}VLA & Non-agent-based & \benchScore{https://arxiv.org/html/2610.35832v1\#A2.T4}{34.6}\phantom{0} &  &  \\*
5 & Qwen-RobotManip & \benchDot{vla}VLA & Non-agent-based & \benchScore{https://arxiv.org/html/2610.35832v1\#A2.T4}{33.8}\phantom{0} &  &  \\
\bottomrule
\end{longtable}
\endgroup %

\newpage
\section{Supplementary Application Catalog}
\label{app:applications}

Complementing Sec.~\ref{sec:Application},
Tab.~\ref{tab:industry_demos} catalogs representative mobile
manipulation demonstrations and deployments across everyday
services, professional operations, and dynamic interaction.
The table summarizes robotic embodiments, demonstrated tasks,
and publicly reported deployment status. The latter describes
the reported context of operation rather than a standardized
assessment of autonomy or coordination capability.

\begingroup
\fontsize{7}{8.5}\selectfont
\setlength{\tabcolsep}{1.7pt}
\newlength{\appCatalogWidth}
\setlength{\appCatalogWidth}{\dimexpr\linewidth-8\tabcolsep\relax}
\renewcommand{\arraystretch}{1.05}
\begin{longtable}{@{}
>{\raggedright\arraybackslash}p{0.17\appCatalogWidth}
>{\raggedright\arraybackslash}p{0.19\appCatalogWidth}
>{\raggedright\arraybackslash}p{0.19\appCatalogWidth}
>{\raggedright\arraybackslash}p{0.35\appCatalogWidth}
>{\raggedright\arraybackslash}p{0.10\appCatalogWidth}@{}}
\caption{\textbf{Representative mobile manipulation demonstrations
across application domains.} Reported deployment status
distinguishes demonstrations in controlled settings (Demo),
trials or pilot operations in real-world operational environments
(Field trial), and systems routinely used in operational
settings (Deployed).}\label{tab:industry_demos}\\

\toprule
\textbf{Application} &
\textbf{Robot / System} &
\textbf{Embodiment} &
\textbf{Demonstrated Task} &
\textbf{Status} \\
\midrule
\endfirsthead
\multicolumn{5}{@{}l@{}}{\textit{Table \thetable\ (continued)}}\\
\toprule
\textbf{Application} &
\textbf{Robot / System} &
\textbf{Embodiment} &
\textbf{Demonstrated Task} &
\textbf{Status} \\
\midrule
\endhead

\rowcolor{IndustryBand}
\multicolumn{5}{c}{\textbf{\textit{Everyday Services}}} \\*
\appBandRule

\multirow{8}{=}{\raggedright Household services}
 & Helix 02~\cite{figure2026helix02}
 & Bipedal humanoid
 & Kitchen cleanup and dish handling
 & Demo \\*
 & ACT-2~\cite{sunday2026act2}
 & Wheeled dual-arm
 & Laundry folding and home cleaning
 & Demo \\*
 & $\pi_{0.5}$~\cite{pi2025pi05}
 & Mobile dual-arm
 & Household tasks in unseen homes
 & Demo \\*
 & Helix 2.5~\cite{figure2026helix25}
 & Bipedal humanoid
 & Tidying, folding, and bed-making
 & Demo \\*
 & Dyna-2.1~\cite{dyna2026dyna21}
 & Wheeled dual-arm
 & Multi-station laundry workflow
 & Demo \\*
 & 4NE1 Wheels~\cite{neura2026wheels}
 & Wheeled dual-arm
 & Laundry sorting and appliance interaction
 & Demo \\*
 & Redwood~\cite{onex2025redwood}
 & Bipedal humanoid
 & Repositioning and braced retrieval
 & Demo \\*
 & Light-O1~\cite{lightorigins2026lighto1}
 & Bipedal humanoid
 & Litter collection and cleaning
 & Demo \\
\appGroupRule

\multirow{4}{=}{\raggedright Retail \& convenience}
 & Galaxea G0.5~\cite{new25arxiv260811739}
 & Mobile dual-arm
 & Shelf picking, bagging, and order handoff
 & Demo \\*
 & Galbot G1~\cite{wic2025galbotVLA}
 & Wheeled dual-arm
 & Order picking, packing, and dispatch
 & Deployed \\*
 & Sanctuary AI~\cite{sanctuary2023marks}
 & Wheeled humanoid
 & Merchandise handling and packing
 & Field trial \\*
 & Genie G2~\cite{agibot2026genieg2store}
 & Wheeled dual-arm
 & Replenishment and store operations
 & Field trial \\
\appGroupRule

\multirow{2}{=}{\raggedright Food \& beverage}
 & Genie G2~\cite{agibot2026genieg2store}
 & Wheeled dual-arm
 & Coffee preparation and hot food service
 & Field trial \\*
 & Sharpa North~\cite{sharpa2026dq}
 & Wheeled humanoid
 & Multi-station ice cream preparation at DQ
 & Deployed \\
\appGroupRule

\rowcolor{IndustryBand}
\multicolumn{5}{c}{\textbf{\textit{Professional Operations}}} \\*
\appBandRule

\multirow{8}{=}{\raggedright Logistics}
 & Stretch~\cite{bostondynamicsStretchRecovery}
 & Wheeled single-arm
 & Trailer unloading and conveyor transfer
 & Deployed \\*
 & Pickle Robot~\cite{pickle2026technology}
 & Mobile manipulator
 & Box unloading from trailers and containers
 & Deployed \\*
 & Autopicker~\cite{brightpickAutopicker}
 & Wheeled manipulator
 & In-aisle order picking
 & Deployed \\*
 & Digit~\cite{agilityDigitNextSteps}
 & Bipedal humanoid
 & Tote transfer between equipment
 & Deployed \\*
 & HMND 01~\cite{humanoid2026siemens}
 & Wheeled humanoid
 & Tote transfer from stacks to conveyor
 & Field trial \\*
 & Reflex Robot~\cite{gxo2024reflex}
 & Wheeled humanoid
 & Tote transfer and product picking
 & Field trial \\*
 & CL-1~\cite{limx2024cl1}
 & Bipedal humanoid
 & Heavy-load lifting and shelf transfer
 & Demo \\*
 & Mind-0~\cite{mindon2026mind0}
 & Mixed platforms
 & Multi-robot transport and stationary sorting
 & Demo \\
\appGroupRule

\multirow{4}{=}{\raggedright Manufacturing}
 & Figure 03~\cite{figure2026bmw}
 & Bipedal humanoid
 & Cart handling and part placement
 & Field trial \\*
 & Atlas~\cite{bostondynamics2026atlasHMGMA}
 & Bipedal humanoid
 & Part sequencing and fixture interaction
 & Field trial \\*
 & Walker S1~\cite{ubtech2024annualreport}
 & Bipedal humanoid
 & Material handling and factory logistics
 & Field trial \\*
 & AEON~\cite{bmw2026aeonleipzig}
 & Wheeled humanoid
 & Material delivery, battery-module assembly
 & Field trial \\
\appGroupRule

\multirow{3}{=}{\raggedright Maintenance}
 & Spot Arm~\cite{baird2023elevators}
 & Quadruped + arm
 & Autonomous door and elevator interaction
 & Demo \\*
 & Stanford--Amazon~\cite{stanfordFiberOpticReplacement}
 & Mobile manipulator
 & Teleoperated optical module replacement
 & Demo \\*
 & H10-W~\cite{agileRobots2025ServerMaintenance}
 & Wheeled dual-arm
 & Autonomous server hard-drive replacement
 & Demo \\
\appGroupRule

\multirow{5}{=}{\raggedright Healthcare}
 & Moxi~\cite{tietze2020robotics}
 & Wheeled single-arm
 & Hospital supplies and facility access
 & Deployed \\*
 & MINA~\cite{nambiappan2022mina}
 & Mobile manipulator
 & Medical supply retrieval and delivery
 & Demo \\*
 & ORB~\cite{qiu2025orb}
 & Mobile manipulator
 & Operating-room supply management
 & Demo \\*
 & AURORA~\cite{bernhard2026rcn}
 & Mobile manipulator
 & Sterile supply opening and handoff
 & Demo \\*
 & TRINA~\cite{li2017trina}
 & Mobile dual-arm
 & Teleoperated nursing assistance
 & Demo \\
\appGroupRule

\multirow{3}{=}{\raggedright Construction \& field}
 & Shimizu robots~\cite{hachijo2024construction}
 & Mobile manipulators
 & Ceiling-board and raised-floor installation
 & Field trial \\*
 & Okibo~\cite{okiboRobotsLearn}
 & Mobile manipulator
 & Wall and ceiling surface treatment
 & Deployed \\*
 & GR-100~\cite{comparetti2025fieldrobots}
 & Wheeled manipulator
 & Greenhouse tomato harvesting
 & Field trial \\
\appGroupRule

\rowcolor{IndustryBand}
\multicolumn{5}{c}{\textbf{\textit{Dynamic Interaction}}} \\*
\appBandRule

\multirow{3}{=}{\raggedright Sports}
 & AGIBOT A3~\cite{agibot2026a3tabletennis}
 & Bipedal humanoid
 & Footwork and racket control
 & Demo \\*
 & SMASH~\cite{kinetix2026smash}
 & Bipedal humanoid
 & Ball interception and whole-body striking
 & Demo \\*
 & LATENT~\cite{zhang2026latent}
 & Bipedal humanoid
 & Court repositioning and tennis strokes
 & Demo \\
\appGroupRule

\multirow{2}{=}{\raggedright Public-space services}
 & Reflect v1.0~\cite{flexion2026reflect}
 & Bipedal humanoid
 & Multi-floor parcel retrieval
 & Demo \\*
 & FlashBot Arm~\cite{pudu2025flashbotarm}
 & Wheeled manipulator
 & Elevator and access-control interaction
 & Demo \\

\bottomrule
\end{longtable}
\endgroup %
\endgroup %

\clearpage
\bibliographystyle{unsrtnat-survey}
\bibliography{ref_unified,Sections/actionrefs}

\end{document}